\pdfoutput=1
\documentclass[10pt,a4paper]{article}

\usepackage[T1]{fontenc}
\usepackage[utf8]{inputenc}
\usepackage{lmodern}
\usepackage[a4paper,textwidth=158mm,textheight=242mm,centering]{geometry}
\usepackage{amsmath,amssymb,amsfonts,mathtools,amsthm}
\usepackage{booktabs,array,tabularx}
\usepackage[stretch=15,shrink=15]{microtype}
\usepackage{algorithm}
\usepackage{algpseudocode}
\usepackage{placeins}
\usepackage{cite}
\usepackage{graphicx}
\usepackage{xcolor}
\usepackage{fancyhdr}
\usepackage[colorlinks=true,linkcolor=blue!55!black,citecolor=blue!55!black,urlcolor=blue!55!black]{hyperref}

\theoremstyle{plain}
\newtheorem{theorem}{Theorem}[section]
\newtheorem{lemma}[theorem]{Lemma}
\newtheorem{proposition}[theorem]{Proposition}
\newtheorem{corollary}[theorem]{Corollary}
\theoremstyle{definition}
\newtheorem{definition}[theorem]{Definition}
\newtheorem{assumption}[theorem]{Assumption}
\theoremstyle{remark}
\newtheorem{remark}[theorem]{Remark}

\DeclareMathOperator{\Var}{Var}

\DeclareMathOperator{\Quantile}{Quantile}
\DeclareMathOperator{\supp}{supp}

\DeclareMathOperator{\Law}{Law}
\DeclareMathOperator{\argmin}{arg\,min}

\newcommand{\R}{\mathbb{R}}
\newcommand{\E}{\mathbb{E}}
\newcommand{\Prob}{\mathbb{P}}
\newcommand{\calA}{\mathcal{A}}
\newcommand{\calC}{\mathcal{C}}
\newcommand{\calD}{\mathcal{D}}
\newcommand{\calJ}{\mathcal{J}}
\newcommand{\calL}{\mathcal{L}}
\newcommand{\calP}{\mathcal{P}}
\newcommand{\calS}{\mathcal{S}}
\newcommand{\calT}{\mathcal{T}}
\newcommand{\rtilde}{\tilde{r}_{\Phi}}
\newcommand{\sigtot}{\hat{s}_{\mathrm{total}}}
\newcommand{\sigale}{\hat{\sigma}_{\mathrm{ale}}}
\newcommand{\sigllla}{\hat{\sigma}_{\mathrm{LLLA}}}
\newcommand{\sigepi}{\hat{\sigma}_{\mathrm{epi}}}
\newcommand{\orcid}[1]{\href{https://orcid.org/#1}{\includegraphics[height=1.55ex]{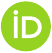}}}

\makeatletter
\renewcommand{\@seccntformat}[1]{\csname the#1\endcsname.\quad}
\makeatother

\hypersetup{
  pdftitle={Resolvent-Preconditioned Conformal Prediction for DeepONet Surrogates of Stochastic Partial Differential Equations under Distribution Shift},
  pdfauthor={Huy Hoang Le, Kim-Anh Nguyen, and Guang Lin},
  pdfkeywords={operator learning, uncertainty quantification, conformal prediction, physics-informed DeepONet, distribution shift, stochastic partial differential equations}
}

\begin{document}
\thispagestyle{plain}

\begin{center}
  {\LARGE\bfseries Resolvent-Preconditioned Conformal Prediction for DeepONet Surrogates of Stochastic Partial Differential Equations under Distribution Shift\par}
  \vspace{1.1em}
  {\large Huy Hoang Le$^{1}$\,\orcid{0009-0009-2138-5468}, Kim-Anh Nguyen$^{2,*}$\,\orcid{0000-0002-0976-1987}, and Guang Lin$^{3,*}$\,\orcid{0000-0003-3408-847X}\par}
  \vspace{0.7em}
  {\small
    $^{1}$R\&D Department, PowerMore Ltd., Da Nang, 550000, Vietnam\\
    $^{2}$Department of Electrical Engineering, University of Science and Technology, the University of Danang, Da Nang, 550000, Vietnam\\
    $^{3}$Department of Mathematics, Purdue University, West Lafayette, IN, 47907, USA\\
    \vspace{0.35em}
    $^*$Authors to whom any correspondence should be addressed.\\
    E-mail: \href{mailto:lhhoang@powermore.vn}{lhhoang@powermore.vn}, \href{mailto:nkanh@dut.udn.vn}{nkanh@dut.udn.vn}, \href{mailto:guanglin@purdue.edu}{guanglin@purdue.edu}
  }
\end{center}
\vspace{0.6em}

\begin{abstract}
\noindent We propose a physics-residual conformal prediction framework for Deep Operator Network (DeepONet) surrogates of stochastic partial differential equations under distribution shift. Data-driven conformal wrappers lose coverage when shifted errors exceed training-range cutoffs, whereas raw residuals amplify high-frequency oscillations and mix forcing with bias. Assuming known forcing metadata, we precondition equation residuals with a constant-coefficient Poisson resolvent via the discrete sine transform, integrating twice spatially to track solution error in energy space without out-of-distribution solution labels at deployment. Pairing this resolvent with a moment-decoupled DeepONet and last-layer Laplace variance separates aleatoric scatter from epistemic error without ensembles, while optional weak-form Galerkin updates refine sparse-sensor predictions. We prove two-sided energy equivalence for elliptic diffusion, bound reconstruction and nonlinear perturbations, and establish finite-width bands, finite-sample marginal validity for unweighted exchangeable calibration, and drift-dependent bounds for similarity-weighted calibration under explicit assumptions. Across elliptic, cubic, two-dimensional, geological (20-seed confidence intervals), and 5-seed parabolic benchmarks, the proposed DeepONet configurations maintain near-nominal to conservative field-level coverage where standard conformal baselines collapse. On one-dimensional linear diffusion, they achieve up to 3.5-fold lower Winkler scores than coverage-compliant baselines. Five-seed ablations also identify limits under extreme sensor aliasing, forcing misspecification, and aggressive posterior contraction.
\end{abstract}

\vspace{0.8em}
\hrule
\vspace{0.8em}

\section{Introduction}
\label{sec:intro}

\noindent Neural operators approximate mappings between infinite-dimensional function spaces, such as the mapping from a spatially varying permeability field to the corresponding pressure solution of a partial differential equation (PDE)~\cite{lu2021deeponet,kovachki2023neuralop}. Prominent architectures include Deep Operator Networks (DeepONets)~\cite{lu2021deeponet,wang2021pideeponet} and Fourier Neural Operators (FNOs)~\cite{li2021fno,kovachki2023neuralop}, alongside recent resolution-independent and physics-guided extensions~\cite{bahmani2025res,le2026dae,le2026pgno}. Unlike spectral convolutions that rely on structured grids~\cite{li2021fno}, DeepONet separates input sensor encoding in a branch network from spatial coordinate evaluation in a trunk network, lending flexibility across heterogeneous domains~\cite{lu2021deeponet,wang2021pideeponet}.

Despite this flexibility, neural operator predictions remain subject to two distinct sources of uncertainty~\cite{psaros2023uq,zou2024neuraluq}. On the physical side, sparse and noisy sensors capture macro-scale permeability, while unresolved micro-scale fluctuations enter stochastic PDEs (SPDEs) as random forcing and create irreducible aleatoric scatter even for an exact solver~\cite{lord2014book,zhang2019quantifying}. On the modeling side, finite training datasets, sensor sparsity, and unfamiliar test inputs introduce reducible epistemic error~\cite{mishra2022estimates,psaros2023uq}. Practical deployments frequently encounter out-of-distribution (OOD) roughness, layering, channels, or heavy-tailed noise outside the in-distribution (ID) training range~\cite{christie2001spe10,moya2025conformalized}. Reliable uncertainty quantification (UQ) should therefore maintain calibrated coverage under shift, keep intervals reasonably narrow, and separate aleatoric scatter from epistemic error~\cite{gneiting2007strictly,psaros2023uq}.

\begin{figure}[t]
  \centering
  \includegraphics[width=\textwidth]{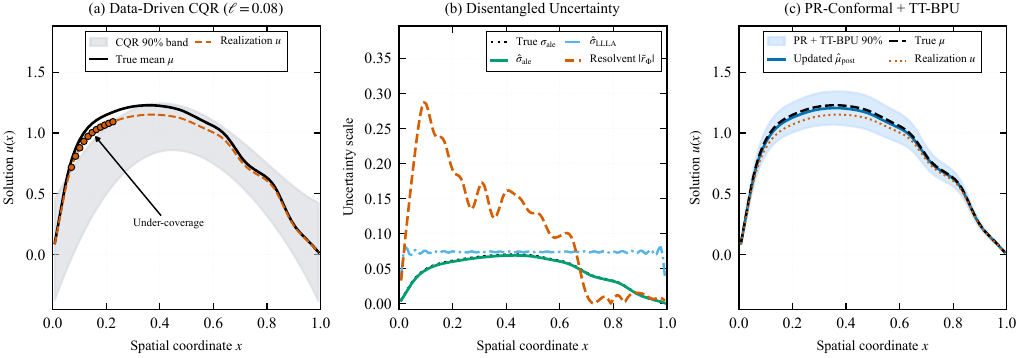}
  \caption{Comparison on a representative rough OOD field. (a) Conformalized-DeepONet over-inflates near boundaries and under-covers. (b) Physics-residual conformal prediction separates physical dispersion from epistemic error. (c) Optional test-time Bayesian physics updates refine mean predictions and bands without OOD labels.}
  \label{fig:overview}
\end{figure}

Conformal prediction (CP) provides distribution-free, finite-sample coverage guarantees under exchangeability~\cite{vovk2022book,lei2018distribution}, yet existing data-driven wrappers degrade under distribution shift~\cite{tibshirani2019covariate,barber2023beyond}. Methods such as Conformalized-\allowbreak DeepONet~\cite{moya2025conformalized}, the Uncertainty Quantification Neural Operator (UQNO)~\cite{ma2024uqno}, and conformalized Kol\-mo\-go\-rov--\allowbreak Arnold networks (KAN)~\cite{mollaali2025kan} calibrate against fixed ID error scales. When OOD inputs produce larger surrogate errors, these fixed scales over-inflate near homogeneous boundaries and lose coverage~\cite{moya2025conformalized,ma2024uqno} (Figure~\ref{fig:overview}(a)). In addition, single-realization quantile regression confounds steep spatial gradients with random forcing noise~\cite{romano2019cqr,ma2024uqno}. Recent physics-informed conformal wrappers~\cite{chin2026picp,gopakumar2025calibrated} incorporate raw PDE residuals into nonconformity scores; however, raw differential residuals amplify oscillatory errors by wavenumber squared and mix random forcing with deterministic bias~\cite{krishnapriyan2021failure,mishra2022estimates}.

Bayesian and ensemble surrogates offer an alternative, including Markov chain Monte Carlo (MCMC) samplers~\cite{lin2023bdeeponet}, variational and randomized-prior operators~\cite{yang2022randomized,lone2026alphavi}, deep ensembles~\cite{lakshminarayanan2017ensembles}, and ensemble Kalman inversion (EKI)~\cite{pensoneault2025eki}. However, these approaches increase training or inference cost substantially and do not provide finite-sample coverage guarantees~\cite{psaros2023uq,moya2025conformalized}. In this paper, we instead exploit the known differential operator and forcing-mode representation available at deployment, treating shifts in permeability, observation models, and forcing-coefficient distributions as distinct sources of uncertainty and score drift~\cite{wang2021pideeponet,lord2014book}. Specifically, we pass label-free PDE residuals through a constant-coefficient reference Poisson solver using the discrete sine transform (DST), mirroring weak energy-dual error estimation~\cite{ainsworth2000book,verfurth2013book}. Integrating twice spatially damps high-frequency oscillations back to solution-error units~\cite{ainsworth2000book,verfurth2013book} (Figure~\ref{fig:overview}(b)).

To separate surrogate error from physical scatter, mean predictions must remain independent of random forcing draws~\cite{xiu2002wiener,lord2014book}. Standard Gaussian likelihood training breaks this separation because its variance head absorbs mean bias~\cite{lakshminarayanan2017ensembles,psaros2023uq}. To prevent this confounding structurally, we train a dual-head DeepONet once on decoupled mean and dispersion PDEs~\cite{xiu2002wiener,babuska2004galerkin,wang2021pideeponet}. At test time, a single-pass last-layer Laplace approximation (LLLA)~\cite{daxberger2021laplace} detects unfamiliar sensor patterns, while iterative spectral-resolvent defect refinement (SR) reduces deterministic surrogate error~\cite{zhang2024hints}. Under noisy sparse sensors, the DeepONet trunk basis~\cite{ainsworth2021galerkin} also supports a weak-form Galerkin Bayesian physics update (BPU; labeled test-time BPU, or TT-BPU, in tables and figures) over branch weights without OOD solution labels or backpropagation (Figure~\ref{fig:overview}(c)).

Dividing prediction errors by these separated uncertainty scales stabilizes functional nonconformity scores under shift~\cite{lei2014bands,diquigiovanni2022jmva,diquigiovanni2025sinica}. Blending localized similarity weights with an effective sample size (ESS) floor~\cite{guan2023localized,barber2023beyond} then produces finite physics-residual (PR) prediction bands. Our main contributions are threefold:
\begin{enumerate}
  \item Resolvent-based error tracking (Sections~\ref{sec:setup}--\ref{sec:resolvent}): contrasting unpreconditioned differential residuals with energy-dual norms, we build a deployable $\mathcal{O}(M\log M)$ DST Poisson resolvent on $M$-node grids with two-sided energy equivalence controlled by ellipticity rather than smoothness, alongside $K$-step contraction, spline observability, and nonlinear/parabolic bounds.
  \item Moment-decoupled conformal UQ (Sections~\ref{sec:arch_ttbpu}--\ref{sec:conformal}): we combine decoupled moment PDEs, single-pass branch LLLA, and physics-residual functional scores with supremum-inverse mass floors to achieve stabilized normalized residual scores, finite widths, finite-sample marginal validity under unweighted exchangeable calibration, and drift-dependent coverage bounds for similarity-weighted calibration.
  \item Optional test-time adaptation and SPDE validation (Sections~\ref{sec:arch_ttbpu} and~\ref{sec:experiments}--\ref{sec:conclusion}): we introduce label-free spectral refinement and weak-form Galerkin updates as optional enhancements, validated across five SPDE testbeds and multi-seed geological profiles to demonstrate calibrated functional uncertainty, aleatoric--epistemic separation, and explicit operating-limit boundaries.
\end{enumerate}

The remainder of this paper is organized as follows. Section~\ref{sec:related} reviews related work in neural operators, Bayesian UQ, and conformal prediction. Section~\ref{sec:setup} formulates the stochastic moment equations and distribution-shift regimes, and Section~\ref{sec:resolvent} develops the resolvent error bounds. Section~\ref{sec:arch_ttbpu} presents the dual-head architecture, LLLA, closure screening, and weak-form BPU, while Section~\ref{sec:conformal} establishes the conformal calibration theory. Finally, Section~\ref{sec:experiments} reports numerical experiments, Section~\ref{sec:discussion} discusses deployment trade-offs and physical limitations, and Section~\ref{sec:conclusion} concludes the paper.

\section{Background and Related Work}
\label{sec:related}

This section reviews operator learning, Bayesian uncertainty quantification for neural operators, conformal prediction, and physics-informed error estimation (Figure~\ref{fig:positioning}).

\subsection{Neural Operators and Bayesian Uncertainty Quantification}

Operator learning maps input parameter fields, such as permeability, to solution functions rather than finite-dimensional vectors. DeepONet~\cite{lu2021deeponet,wang2021pideeponet} pairs branch sensor weights with trunk basis functions, FNO~\cite{li2021fno,kovachki2023neuralop} uses global Fourier convolutions, and recent variants decouple queries from grids or embed physics for stiff and sparse-sensor systems~\cite{bahmani2025res,le2026dae,le2026pgno}. Classical stochastic Galerkin methods split random SPDEs into mean and variance PDEs without sampling~\cite{xiu2002wiener,babuska2004galerkin,lord2014book}, addressing the need~\cite{psaros2023uq,zou2024neuraluq} to separate aleatoric scatter from epistemic error.

To quantify model uncertainty in practice, Bayesian deep learning~\cite{gal2016dropout,lakshminarayanan2017ensembles} for physics-informed neural networks (PINNs) and operator surrogates encompasses sampling, ensembles, and deterministic curvature. Sampling and ensemble approaches include dropout-based stochastic PINNs~\cite{zhang2019quantifying}, Bayesian PINNs~\cite{yang2021bpinns}, replica-exchange Langevin DeepONets~\cite{lin2023bdeeponet}, and randomized-\allowbreak prior ensembles~\cite{yang2022randomized}. Faster approximations use variational DeepONets~\cite{garg2023vbdeeponet,lone2026alphavi}, uncertainty-guided active operator learning~\cite{winovich2026active}, ensemble Kalman inversion~\cite{iglesias2013eki,pensoneault2025eki}, or linearized Laplace curvature~\cite{daxberger2021laplace,magnani2025linearization}. In practice, however, sampling and ensemble methods increase computational cost, Gaussian likelihoods allow mean bias to leak into predicted variance, and without conformal calibration these intervals lack finite-sample coverage guarantees under shift.

\subsection{Distribution-Free and Functional Conformal Operators}

To obtain finite-sample guarantees without parametric assumptions, conformal prediction converts heuristic scores on held-out sets into distribution-free coverage bounds under exchangeability~\cite{vovk2022book,lei2018distribution}. Conformalized quantile regression (CQR)~\cite{romano2019cqr} adapts interval width to heteroscedastic spread, evaluated via proper scoring rules~\cite{gneiting2007strictly}, while functional conformal methods extend these bands to infinite-dimensional outputs and risk control~\cite{lei2014bands,diquigiovanni2022jmva,diquigiovanni2025sinica,angelopoulos2024crc}. Recent operator-learning wrappers, including UQNO~\cite{ma2024uqno}, Conformalized-\allowbreak DeepONet~\cite{moya2025conformalized}, conformalized KAN~\cite{mollaali2025kan}, and related conformalized surrogate frameworks~\cite{gopakumar2026mlst,yu2026cpinn,wang2026mambamoe}, apply this principle to PDE and dynamical-system outputs. In distribution, rescaling Bayesian DeepONet (B-DeepONet)~\cite{lin2023bdeeponet} or probabilistic DeepONet (Prob-DeepONet) spreads preserves marginal coverage $\Prob\{u(x_{\mathrm{test}}) \in \allowbreak \calC(a_{\mathrm{test}}, \allowbreak x_{\mathrm{test}})\} \allowbreak \ge 1 - \alpha$. Under shift, however, fixed ID quantiles encounter an upper coverage ceiling (Proposition~\ref{prop:ceiling}), and single-realization quantiles confound random forcing with spatial gradient errors.

\begin{figure}[t]
  \centering
  \includegraphics[width=\textwidth]{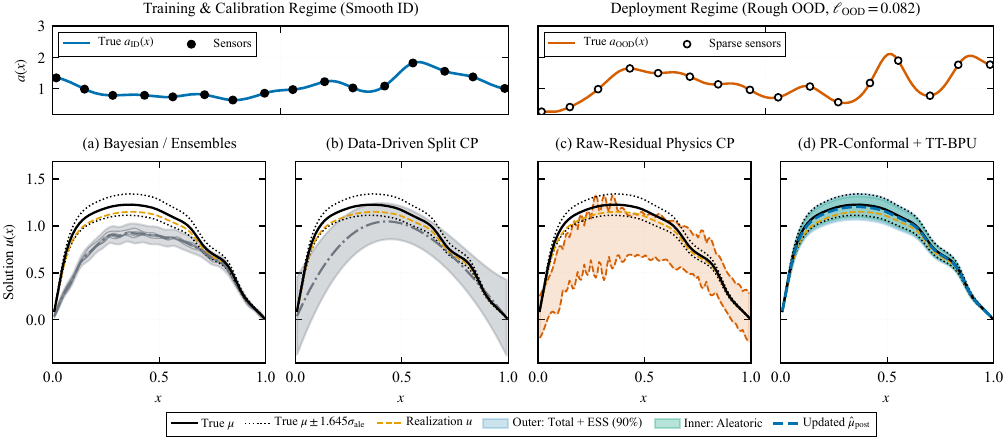}
  \caption{Behavior of operator UQ paradigms under roughness shift without OOD labels. (a)--(b) Uncalibrated ensembles and fixed-scale conformal coverage ceilings. (c)--(d) Raw $k^2$ residual growth versus the proposed PR-Conformal framework with BPU.}
  \label{fig:positioning}
\end{figure}

\subsection{Physics-Informed Conformal Calibration and Error Estimation}

To address this limitation using governing equations, recent physics-informed conformal methods embed PDE residuals into nonconformity scores for adaptive or data-free calibration~\cite{chin2026picp,gopakumar2025calibrated}. Related work also combines causal physical constraints with conformal calibration under shift~\cite{nkou2027nuclear}. Yet raw differential residuals measure force imbalance rather than solution error and amplify oscillatory modes by wavenumber squared, mirroring differential-operator ill-conditioning and stiffness amplification in physics-informed surrogates~\cite{krishnapriyan2021failure,mishra2022estimates,le2026dae} (Lemma~\ref{lem:spectral_amp}). Classical finite-element estimators avoid this spectral amplification via weak energy-dual norms~\cite{ainsworth2000book,verfurth2013book}. Similarly, variational PINNs test weak residuals against polynomial or quadrature bases~\cite{kharazmi2021hpvpinn,berrone2022vpinn}, and reduced-basis neural operators obtain a posteriori bounds via first-order least-squares formulations~\cite{qiu2026rbno}. Whereas data-free residual-space conformalization~\cite{gopakumar2025calibrated} calibrates directly on PDE residuals and prediction-space physics-informed conformal prediction (PI-CP) wrappers normalize errors by unpreconditioned residuals~\cite{chin2026picp}, our framework retains source-labeled tuning and calibration splits while requiring no OOD solution labels at deployment. Specifically, our fast DST Poisson resolvent evaluates a reference energy-dual residual norm directly on $M$-node Cartesian grids in $\mathcal{O}(M \log M)$ time without assembling varying-coefficient finite-element or reduced-basis systems (Theorem~\ref{thm:elliptic_equiv}).

\subsection{Non-Exchangeable Calibration and Test-Time Adaptation}

Even with physics-informed scores, covariate shift violates split conformal exchangeability. Importance reweighting via density ratios~\cite{tibshirani2019covariate} or local neighborhoods~\cite{guan2023localized} requires support overlap, while non-exchangeable conformal theory~\cite{barber2023beyond} bounds coverage loss via weighted total variation. Under disjoint test supports, however, local kernels can concentrate on a single sample and produce infinite prediction intervals, and bounded weights alone remain limited by the ID quantile ceiling of Proposition~\ref{prop:ceiling}. Drawing on hybrid solver--neural refinements~\cite{zhang2024hints} and neural Ritz--Galerkin projections~\cite{ainsworth2021galerkin}, we combine fast DST smoothing, branch LLLA, optional Galerkin BPU, and ESS-floored weights so that prediction bands stay finite without OOD solution labels at deployment (Figure~\ref{fig:positioning}(a)--(d)). Under exchangeability and unweighted calibration, the conformal procedure retains finite-sample marginal validity. For the default similarity-weighted deployment procedure, coverage under non-exchangeable shifts is characterized by the total-variation (TV) and feature-regularity bounds in Theorem~\ref{thm:coverage} and evaluated empirically across the studied regimes. To place these ingredients in context, Table~\ref{tab:method_comparison} summarizes how our framework compares with representative approaches discussed earlier in this section.

\begin{table}[tbp]
  \centering
  \caption{Comparison of representative operator-UQ and PDE error-estimation approaches (typical instantiations, not exhaustive over all family variants).}
  \label{tab:method_comparison}
  \footnotesize
  \setlength{\tabcolsep}{3pt}
  \renewcommand{\arraystretch}{1.02}
  \par\vspace{3pt}
  \begin{tabularx}{\textwidth}{@{}>{\raggedright\arraybackslash}p{0.165\textwidth}>{\raggedright\arraybackslash}p{0.18\textwidth}>{\raggedright\arraybackslash}p{0.165\textwidth}>{\raggedright\arraybackslash}p{0.19\textwidth}>{\raggedright\arraybackslash}X@{}}
    \toprule
    Approach & Error indicator & Noise treatment & Calibration \& data & Shift behavior \\
    \midrule
    Data-driven conformal~\cite{moya2025conformalized,ma2024uqno} & Data-fitted error or quantile & Often confounded in single draws & Source-labeled split (fixed ID scale) & Exceeds ID cutoff ceiling under drift \\
    \addlinespace[1.5pt]
    Residual-space physics UQ~\cite{gopakumar2025calibrated} & PDE residual as nonconformity score & Not split via moment PDEs & Data-free residual-space CP & Residual-space bands; no energy inversion \\
    \addlinespace[1.5pt]
    Residual-weighted PI-CP~\cite{chin2026picp} & Prediction error scaled by PDE residual & Not split via moment PDEs & Source-labeled split calibration & Interval widths can inherit $k^2$ scaling of unpreconditioned residual magnitudes; no energy-norm inversion \\
    \addlinespace[1.5pt]
    Classical finite-element estimators~\cite{ainsworth2000book,verfurth2013book} & Exact or local varying-$\mathbf{A}$ dual & Deterministic control & Deterministic (no conformal step) & Requires finite-element or dual solves \\
    \addlinespace[1.5pt]
    Reduced-basis operators~\cite{qiu2026rbno} & First-order least-squares residual & Deterministic bounds & Deterministic (no conformal step) & Needs offline reduced-basis assembly \\
    \addlinespace[1.5pt]
    PR-Conformal (proposed) & DST-preconditioned energy residual & Decoupled moment + LLLA split & Source-labeled split; OOD-label-free & Energy-norm tracking + shift bounds \\
    \bottomrule
  \end{tabularx}
\end{table}

\section{Problem Formulation and Moment Equations}
\label{sec:setup}

This section formulates the stochastic diffusion and reaction--diffusion problems, derives exact linear moment equations and a perturbative cubic moment closure, and defines the partially observed shift setting.

\subsection{Stochastic PDEs and Exact Linear Moment Decoupling}
\label{sec:lin_moments}

Consider heterogeneous diffusion on a bounded spatial domain $\Omega \subset \R^d$. At deployment time, sparse sensors observe a macro-scale permeability field $a \in \calA \subset L^\infty(\Omega)$, while unresolved micro-scale fluctuations enter the governing law as random forcing $\xi_a(x, t; \omega)$ defined on probability space $(\Omega_{\mathrm{prob}}, \mathcal{F}, \Prob_\omega)$:
\begin{equation}
  \calS\bigl(u(x, t; a, \omega), \, a(x), \, \xi_a(x, t; \omega)\bigr) = 0,
  \label{eq:spde_general}
\end{equation}
for $(x, t) \in \Omega \times [0, T]$ with homogeneous boundary condition $u|_{\partial\Omega} = 0$ unless stated otherwise. Because random forcing varies across realizations $\omega$, a single permeability input $a$ induces a distribution of solutions rather than a deterministic map~\cite{zhang2019quantifying,yang2021bpinns}. To separate physical randomness from surrogate approximation error, we track four spatial fields in the zero-boundary gradient-energy space $H^1_0(\Omega)$.

(i) Noisy realization: a single random PDE solution $u(x, t; a, \omega)$.

(ii) True conditional mean: the average field $\mu(x, t; a) := \E_\omega[u \mid a]$ across forcing draws.

(iii) Certainty-equivalent state: the noise-free PDE solution $\bar{\mu}$ obtained at $\xi_a \equiv 0$.

(iv) Surrogate prediction: the neural operator estimate $\hat{\mu} \in L^2(\Omega_{\mathrm{prob}}; H^1_0(\Omega))$.

For linear PDEs, averaging cancels zero-mean forcing so $\mu = \bar{\mu}$, whereas nonlinearity separates them. Across both regimes, the conditional standard deviation $\sigma_{\mathrm{ale}}^{\mathrm{true}}(x, t; a) := \sqrt{\Var_\omega(u(x, t; a, \omega) \mid a)} > 0$ measures irreducible aleatoric spread, while $\hat{\mu} - \mu$ measures reducible epistemic error.

Rather than estimating $\mu$ and $\sigma_{\mathrm{ale}}^{\mathrm{true}}$ via expensive Monte Carlo solves, stochastic moment equations determine both via deterministic PDEs~\cite{xiu2002wiener,babuska2004galerkin,lord2014book}. Write $\calL_{\mathbf{A}} v := -\nabla \cdot (\mathbf{A}(x)\nabla v)$ with symmetric permeability $\mathbf{A}(x) \in \R^{d \times d}_{\mathrm{sym}}$ ($a(x)I_d$ when isotropic). In the stationary elliptic regime, consider linear flow $\calL_{\mathbf{A}} u = f + \xi$ with zero-mean forcing and covariance $C_\xi(x, y) = \E_\omega[\xi(x)\xi(y)]$. The linear formulation proceeds in three steps.

(i) Mean and covariance PDEs: taking expectations and tensor products of this linear SPDE gives exact decoupled mean and covariance equations:
\begin{equation}
  \calL_{\mathbf{A}} \mu = f(x), \qquad (\calL_{\mathbf{A}} \otimes \calL_{\mathbf{A}}) C_u = C_\xi.
  \label{eq:moment_pdes}
\end{equation}
Here $C_u(x,y;a) := \E_\omega[(u(x)-\mu(x))(u(y)-\mu(y)) \mid a]$ yields variance along its diagonal, $\sigma_{\mathrm{ale}}^{\mathrm{true}}(x; a) = \sqrt{C_u(x, x; a)}$, while $\calL_{\mathbf{A}} \otimes \calL_{\mathbf{A}}$ acts separately on $x$ and $y$.

(ii) Modal decoupling: solving~\eqref{eq:moment_pdes} directly on the $2d$-dimensional domain $\Omega \times \Omega$ is costly. Expanding $\xi$ over $K_f$ uncorrelated unit-variance modes factorizes its covariance:
\begin{equation*}
  \xi(x; \omega) = \sigma_{\mathrm{noise}} \sum_{k=1}^{K_f} \zeta_k(\omega)\phi_k(x),
  \qquad
  C_\xi(x, y) = \sigma_{\mathrm{noise}}^2 \sum_{k=1}^{K_f} \phi_k(x)\phi_k(y).
\end{equation*}
This splits the covariance PDE into $K_f$ independent $d$-dimensional equations $\calL_{\mathbf{A}} m_k = \phi_k$ on $\Omega$. Their root-sum-of-squares gives the exact aleatoric spread:
\begin{equation}
  \sigma_{\mathrm{ale}}^{\mathrm{true}}(x; a) = \sigma_{\mathrm{noise}}\Bigl(\sum_{k=1}^{K_f} m_k(x; a)^2\Bigr)^{1/2}.
  \label{eq:modal_disp}
\end{equation}

(iii) Known-forcing assumption and parabolic extension: throughout the paper, we assume the source $f$, modes $\{\phi_k\}_{k=1}^{K_f}$, and scale $\sigma_{\mathrm{noise}}$ are known during training and inference, auditing misspecification in Section~\ref{sec:stress_suite}. Under the same known-forcing setup, the modal decomposition extends directly to parabolic problems with zero-variance initial data ($m_k(\cdot, 0) = 0$) and time-invariant weights $\zeta_k(\omega)$ modulating $\phi_k(x, t)$. Solving $\partial_t m_k + \calL_{\mathbf{A}} m_k = \phi_k$ recovers the exact spread whenever forcing covariance lies in $\operatorname{span}\{\phi_k\}_{k=1}^{K_f}$ (unlike white-in-time forcing).

\subsection{Perturbative Cubic Moment Closure and Fluctuation Stability}
\label{sec:nl_moments}

When nonlinear reactions enter the PDE, expectation no longer commutes with the differential operator because the average of a product differs from the product of averages. Exact linear decoupling therefore no longer holds, and random fluctuations alter the mean equation in two ways.

(i) Variance-induced mean shift: on cubic reaction--diffusion $\calL_{\mathbf{A}} u + c u^3 = f + \xi$ ($c > 0$), substituting $u = \mu + \delta u$ with zero-mean fluctuation $\delta u$ and variance $\sigma_u^2 := \Var_\omega(u \mid a) = (\sigma_{\mathrm{ale}}^{\mathrm{true}})^2$ introduces an extra closure load $\rho_{\mathrm{clos}}$:
\begin{equation*}
  \E_\omega[u^3 \mid a] = \mu^3 + 3\mu\sigma_u^2 + \E_\omega[(\delta u)^3 \mid a],
  \qquad
  \rho_{\mathrm{clos}} := 3c\mu\sigma_u^2 + c\E_\omega[(\delta u)^3 \mid a].
\end{equation*}
This load shifts the true mean $\mu$ away from the noise-free state $\bar{\mu}$ solving $\calL_{\mathbf{A}} \bar{\mu} + c\bar{\mu}^3 = f$. Expanding around $\bar{\mu}$ yields a second-order closure system for the variance-induced mean bias $\delta\mu_{\mathrm{clos}} := \mu - \bar{\mu}$:
\begin{equation}
  \calL_{\mathbf{A}} \mu + c\mu^3 + \rho_{\mathrm{clos}} = f,
  \qquad
  (\calL_{\mathbf{A}} + 3c\bar{\mu}^2)\delta\mu_{\mathrm{clos}} = -3c\bar{\mu}\sigma_u^2 + \rho_{\mathrm{rem}}.
  \label{eq:nl_closure}
\end{equation}
Here the explicit higher-order remainder is
\begin{equation*}
  \rho_{\mathrm{rem}} := -3c\sigma_u^2\delta\mu_{\mathrm{clos}} - c\bigl(3\bar{\mu}(\delta\mu_{\mathrm{clos}})^2 + (\delta\mu_{\mathrm{clos}})^3\bigr) - c\,\E_\omega\bigl[(\delta u)^3 \mid a\bigr].
\end{equation*}

(ii) Linearized tangent spread: because $\sigma_u$ is unknown without Monte Carlo sampling, we approximate it around $\bar{\mu}$ by the linearized tangent spread $\sigma_{\mathrm{tan}}$ obtained from $(\calL_{\mathbf{A}} + 3c\bar{\mu}^2)m_k = \phi_k$. Lemma~\ref{lem:closure_attenuation} establishes three guarantees behind this approximation. It bounds (i) nonlinear variance and tangent deviation, (ii) mean bias via the dimensionless ratio $\chi_{\mathrm{clos}}^{\mathrm{true}}(a)$ comparing cubic variance strength against elliptic damping, and (iii) dispersion mismatch $\sigma_u - \sigma_{\mathrm{tan}}$ under symmetric tails.

\begin{lemma}[Elliptic Nonlinear Fluctuation Stability and Closure Remainder]
\label{lem:closure_attenuation}
Let $\calL_{\mathbf{A}} u + c u^3 = f + \xi$ ($c \ge 0$) on bounded $\Omega$ with Poincar\'e eigenvalue $\lambda_1(\Omega) > 0$ ($\lambda_1 = \pi^2$ on $(0,1)$ and $2\pi^2$ on $(0,1)^2$), uniform ellipticity $a_{\min} > 0$, and zero-mean uncorrelated forcing $\xi = \sigma_{\mathrm{noise}}\sum_{k=1}^{K_f}\zeta_k\phi_k$ ($\E[\zeta_j\zeta_k] = \delta_{jk}$). Define the true dimensionless solution-dispersion parameter
\begin{equation*}
  \chi_{\mathrm{clos}}^{\mathrm{true}}(a) := \frac{3c\lVert \sigma_u^2(\cdot; a) \rVert_{L^\infty(\Omega)}}{\lambda_1(\Omega)\, a_{\min}}.
\end{equation*}
Three bounds hold.

\textup{(i)} By cubic monotonicity, true nonlinear variance and pathwise deviation from linearized tangent modes $(\calL_{\mathbf{A}} + 3c\bar{\mu}^2)m_k = \phi_k$ ($w_{\mathrm{tan}} = \sigma_{\mathrm{noise}}\sum_{k=1}^{K_f}\zeta_k m_k$) satisfy
\begin{equation*}
\begin{aligned}
  \lVert \sigma_u(\cdot; a) \rVert_{L^2(\Omega)} &\le \frac{\sigma_{\mathrm{noise}}}{\lambda_1(\Omega)\, a_{\min}} \biggl(\sum_{k=1}^{K_f}\lVert \phi_k \rVert_{L^2(\Omega)}^2\biggr)^{1/2}, \\
  \lVert \sigma_u^2 \rVert_{L^\infty(0,1)} &\le \frac{\sigma_{\mathrm{noise}}^2}{4\pi^2 a_{\min}^2} \sum_{k=1}^{K_f}\lVert \phi_k \rVert_{L^2}^2 \quad (d = 1), \\
  \lVert (u - \bar{\mu}) - w_{\mathrm{tan}} \rVert_{H^1_0(\Omega)} &\le \frac{c}{\sqrt{\lambda_1(\Omega)}\,a_{\min}} \lVert 3\bar{\mu}w_{\mathrm{tan}}^2 + w_{\mathrm{tan}}^3 \rVert_{L^2(\Omega)}.
\end{aligned}
\end{equation*}

\textup{(ii)} Mean bias and leading remainder satisfy
\begin{equation}
\begin{aligned}
  \lVert \delta\mu_{\mathrm{clos}} \rVert_{H^1_0(\Omega)} &\le \sqrt{\lambda_1(\Omega)}\,\chi_{\mathrm{clos}}^{\mathrm{true}}(a)\lVert \bar{\mu} \rVert_{L^2(\Omega)} + \frac{c\lVert \E_\omega[(\delta u)^3 \mid a] \rVert_{L^2(\Omega)}}{\sqrt{\lambda_1(\Omega)}\,a_{\min}}, \\
  \lVert 3c\sigma_u^2\delta\mu_{\mathrm{clos}} \rVert_{H^{-1}(\Omega)} &\le \chi_{\mathrm{clos}}^{\mathrm{true}}(a)\,a_{\min}\lVert \delta\mu_{\mathrm{clos}} \rVert_{H^1_0(\Omega)}.
\end{aligned}
  \label{eq:chi_clos_bound}
\end{equation}

\textup{(iii)} Under independent symmetric forcing ($\E[\zeta_k]=\E[\zeta_k^3]=0$ with $\E[\zeta_k^4] \le \kappa_4$ and $\E[\zeta_k^6] \le \kappa_6$ for $\kappa_4 \ge 3$ and $\kappa_6 \ge 15$), let $A_f := \sigma_{\mathrm{tan}}^2\sigma_{\mathrm{noise}}^4\sum_{k=1}^{K_f}m_k^4 \ge \sigma_{\mathrm{noise}}^6\sum_{k=1}^{K_f}m_k^6 =: B_f$ and define the uncentered cubic load $r_{\mathrm{cub}}(\omega) := -c\bigl(3\bar{\mu}w_{\mathrm{tan}}^2 + w_{\mathrm{tan}}^3\bigr)$. Then
\begin{equation*}
\begin{aligned}
  \E_\omega[w_{\mathrm{tan}}^4] &\le 3\sigma_{\mathrm{tan}}^4 + (\kappa_4 - 3)\sigma_{\mathrm{noise}}^4\sum_{k=1}^{K_f}m_k^4, \\
  \E_\omega[w_{\mathrm{tan}}^6] &\le 15\sigma_{\mathrm{tan}}^6 + 15(\kappa_4 - 3)(A_f - B_f) + (\kappa_6 - 15)B_f,
\end{aligned}
\end{equation*}
with equality when $\E[\zeta_k^4]=\kappa_4$ and $\E[\zeta_k^6]=\kappa_6$. Consequently, dispersion mismatch obeys the $L^2(\Omega)$ bound ($d \ge 1$) and the strengthened $L^\infty(0,1)$ bound on $\Omega = (0,1)$ (where $\calL_0 := -\bar{a}_0\Delta$ for any $\bar{a}_0 > 0$, as defined in Section~\ref{sec:resolvent}):
\begin{equation*}
\begin{aligned}
  \lVert \sigma_u(\cdot; a) - \sigma_{\mathrm{tan}}(\cdot; a)\rVert_{L^2(\Omega)} &\le \Delta\sigma_{\mathrm{nl},L^2}(a) := \frac{\bar{a}_0}{\sqrt{\lambda_1(\Omega)}\,a_{\min}(a)} \Bigl(\E_\omega\bigl[\lVert \calL_0^{-1} r_{\mathrm{cub}} \rVert_{H^1_0(\Omega)}^2 \mid a\bigr]\Bigr)^{1/2}, \\
  \lVert \sigma_u(\cdot; a) - \sigma_{\mathrm{tan}}(\cdot; a)\rVert_{L^\infty(0,1)} &\le \Delta\sigma_{\mathrm{nl}}(a) := \frac{\bar{a}_0}{2a_{\min}(a)} \Bigl(\E_\omega\bigl[\lVert \calL_0^{-1} r_{\mathrm{cub}} \rVert_{H^1_0(0,1)}^2 \mid a\bigr]\Bigr)^{1/2} \\
  &\le \frac{1}{2\pi a_{\min}(a)} \Bigl(\E_\omega\bigl[\lVert r_{\mathrm{cub}} \rVert_{L^2(0,1)}^2 \mid a\bigr]\Bigr)^{1/2}.
\end{aligned}
\end{equation*}
\end{lemma}

\begin{proof}[Proof sketch]
Testing the difference equation against $u - \bar{\mu}$ and $u - \bar{\mu} - w_{\mathrm{tan}}$ preserves cubic monotonicity and extracts coercivity $\lambda_1(\Omega)a_{\min}$ without asymptotic linearization. Testing the mean equation against $\delta\mu_{\mathrm{clos}}$ yields~\eqref{eq:chi_clos_bound}. Expanding symmetric moments of $w_{\mathrm{tan}}$ and applying Minkowski's inequality to $u - \bar{\mu} - w_{\mathrm{tan}}$ yields part~(iii) directly without subtraction shifts (Appendix~S1.1).
\end{proof}

Two consequences follow from Lemma~\ref{lem:closure_attenuation}.

(i) Formal leading-order skewness scaling under symmetric forcing: under symmetric independent forcing ($\E[\zeta_k^3] = 0$), odd-moment symmetry eliminates the leading linearized skewness ($\E[w_{\mathrm{tan}}^3 \mid a] = 0$). Within a formal small-$\chi_{\mathrm{clos}}^{\mathrm{true}}(a)$ perturbative expansion $w = w_{\mathrm{tan}} + w_2 + r_w$ (without proving a non-asymptotic remainder bound for $r_w$), symmetry breaks at fourth-moment order $\kappa_4 := \E[\zeta_k^4]$:
\begin{equation*}
\begin{aligned}
  (\calL_{\mathbf{A}} + 3c\bar{\mu}^2)w_2 &= -3c\bar{\mu}w_{\mathrm{tan}}^2, \\
  \E_\omega[(\delta u)^3 \mid a] &= 3\,\E_\omega[w_{\mathrm{tan}}^2(w_2 - \E[w_2]) \mid a] + \mathcal{O}(c^2\sigma_{\mathrm{tan}}^5).
\end{aligned}
\end{equation*}
Formally, this leading-order scaling gives $\lVert \rho_{\mathrm{rem}} \rVert_{H^{-1}(\Omega)} = \mathcal{O}(\kappa_4 \chi_{\mathrm{clos}}^{\mathrm{true}}(a)^2)$ (Appendix~S1.1), whereas the non-asymptotic bounds in Lemma~\ref{lem:closure_attenuation} are proved rigorously without truncating $r_w$.

(ii) Practical operating regime: in practice, elliptic damping keeps $\chi_{\mathrm{clos}}^{\mathrm{true}}(a) \ll 1$ even when raw forcing ratios satisfy $c\sigma_{\mathrm{noise}}^2 / a_{\min} > 1$, so~\eqref{eq:nl_closure} accurately captures mean bias under moderate nonlinearity. Conversely, under extreme forcing ($\chi_{\mathrm{clos}}^{\mathrm{true}}(a) \gtrsim 1$), our conservative gate $\widehat{\chi}_{\mathrm{clos}}^{\mathrm{scr}}(a) < 1$ reverts safely to certainty equivalence (Sections~\ref{sec:closure_scr} and~\ref{sec:stress_suite}), while any remaining closure error enters Propositions~\ref{prop:perturb} and~\ref{prop:score_drift}.

\subsection{Function-Space Distribution Shift under Partial Observability}
\label{sec:shift_def}

Classical covariate shift typically assumes overlapping input supports, allowing bounded density ratios to reweight source samples reliably. Deployed operator learning breaks this overlap whenever rougher permeabilities or sharper channels fall outside the training support altogether. Although the governing differential operator and forcing-mode representation are assumed known at deployment, the conditional solution law need not remain invariant. Permeability and observation-model shifts alter input and sensor regimes, while forcing-shape shifts change $P(u \mid X)$ and enter the score-drift terms analyzed in Section~\ref{sec:conformal}, as formalized in Definition~\ref{def:shift}.

\begin{definition}[Distribution Shift Regimes and Four-Split Observability]
\label{def:shift}
Let $X := (a, \sigma_{\mathrm{noise}}, a_{\mathrm{sens}}, \mathcal{O})$ denote the physical-observation state (with observation model $\mathcal{O}$) and $Q_\zeta$ the forcing-coefficient law under~\eqref{eq:spde_general}. Training data $\calD_{\mathrm{train}}$, tuning data $\calD_{\mathrm{tune}}$, and labeled calibration data $\calD_{\mathrm{cal}} = \allowbreak \{(a_i, u_i)\}_{i=1}^n$ are disjoint independent draws from a joint source law $\calP_{\mathrm{src}}(dX, dQ_\zeta)$ with common source forcing $Q_{\zeta,\mathrm{src}}$. Test queries $(X_{\mathrm{test}}, Q_{\zeta,\mathrm{test}}) \sim \calP_{\mathrm{tgt}}(dX, dQ_\zeta)$ may occupy disjoint support ($\supp(\calP_{\mathrm{tgt}}) \cap \supp(\calP_{\mathrm{src}}) = \emptyset$) and differ in both $X$ and unobserved $Q_{\zeta,\mathrm{tgt}}$. Inference uses only observable components of $X$, while shifts in $Q_\zeta$ enter the score-drift remainders in Section~\ref{sec:conformal} along three axes.

\textup{(i)} Observable covariate shift in physical inputs $(a, \sigma_{\mathrm{noise}})$ under an invariant differential operator.

\textup{(ii)} Observable physical and observation-model shift in sensor maps $a \mapsto a_{\mathrm{sens}}$, sparsity, noise, or corruptions.

\textup{(iii)} Unobserved conditional-distribution shift in unit-variance laws $Q_\zeta$ of coefficients $\zeta_k$, altering $P(u \mid X)$ and entering $W_{1,\infty}(Z_a, Z_{a'})$ and $\varepsilon_{W,\mathrm{piv}}$ in Section~\ref{sec:conformal}.
\end{definition}

To prevent data leakage between design and evaluation, Definition~\ref{def:shift} enforces strict isolation across four disjoint splits.

(i) In training, network parameters are fitted on $(\mathbf{A}, u)$ in $\calD_{\mathrm{train}}$.

(ii) In tuning, hyperparameters are selected and frozen on $(a_{\mathrm{sens}}, u)$ in $\calD_{\mathrm{tune}}$.

(iii) In calibration, conformal cutoffs are calibrated on $(a_{\mathrm{sens}}, u)$ in $\calD_{\mathrm{cal}}$.

(iv) In test-time inference, deployment observes only sparse sensor values $a_{\mathrm{sens}}$ of $a_{\mathrm{test}}$ and known forcing metadata $(f, \{\phi_k\}_{k=1}^{K_f}, \sigma_{\mathrm{noise}})$ with no OOD solution labels $u_{\mathrm{test}}$.

Because discrete sensors miss subgrid fluctuations between measurements, Sections~\ref{sec:resolvent}--\ref{sec:conformal} introduce explicit aliasing safeguards to keep residual estimates reliable.

\section{Resolvent-Preconditioned Error Bounds}
\label{sec:resolvent}

With the moment equations and shift setting established, we next analyze why raw PDE residuals lose reliability under roughness shift and how a fast reference Poisson resolvent restores uniform energy-norm error tracking across linear, nonlinear, aliased, and parabolic regimes.

\subsection{Spectral Amplification and Elliptic Resolvent Equivalence}

To understand why preconditioning is essential before constructing conformal scores, we trace how surrogate accuracy is assessed from the PDE alone in three steps.

(i) High-frequency amplification of raw $L^2$ residuals: for linear diffusion $\calL_{\mathbf{A}}\mu = f$, error $e(\cdot; a) := \hat{\mu}(\cdot; a) - \mu(\cdot; a) \in H^1_0(\Omega)$ defines the raw force residual and its natural dual norm.
\begin{equation*}
  r_{\Phi,\mu}(\cdot; a) := \calL_{\mathbf{A}} \hat{\mu}(\cdot; a) - f = \calL_{\mathbf{A}} e(\cdot; a),
  \qquad
  \lVert r_{\Phi,\mu} \rVert_{H^{-1}(\Omega)} := \sup_{\lVert v \rVert_{H^1_0}=1}\langle r_{\Phi,\mu}, v \rangle.
\end{equation*}
Because $\calL_{\mathbf{A}} = -\nabla \cdot (\mathbf{A}\nabla)$ differentiates twice, it acts as a high-pass filter magnifying wavenumber-$k$ oscillations by $k^2$. Whereas the dual norm $\lVert r_{\Phi,\mu} \rVert_{H^{-1}(\Omega)}$ tracks gradient error $\lVert e \rVert_{H^1_0(\Omega)}$ directly, evaluating $r_{\Phi,\mu}$ in $L^2(\Omega)$ grows rapidly on fine OOD oscillations (Lemma~\ref{lem:spectral_amp}).

\begin{lemma}[Spectral Amplification of Unpreconditioned $L^2$ Residuals]
\label{lem:spectral_amp}
Let $\Omega = (0, 1)$ with constant permeability $a(x) \equiv a_0 > 0$, and suppose surrogate error concentrates on an oscillatory OOD wave $e_k(x) = \varepsilon \sin(k\pi x)$ at $k \asymp \ell_{\mathrm{OOD}}^{-1}$. Evaluating $r_{\Phi,\mu}$ in $L^2(\Omega)$ inflates errors relative to both $L^2(\Omega)$ and $H^1_0(\Omega)$ norms.
\begin{equation}
  \frac{\lVert r_{\Phi,\mu} \rVert_{L^2(\Omega)}}{\lVert e_k \rVert_{L^2(\Omega)}} = a_0 (k\pi)^2 \asymp \ell_{\mathrm{OOD}}^{-2},
  \qquad
  \frac{\lVert r_{\Phi,\mu} \rVert_{L^2(\Omega)}}{\lVert e_k \rVert_{H^1_0(\Omega)}} = a_0 k\pi \asymp \ell_{\mathrm{OOD}}^{-1}.
  \label{eq:spectral_amp}
\end{equation}
\end{lemma}

\begin{proof}[Proof sketch]
Differentiating $\sin(k\pi x)$ twice introduces a factor of $(k\pi)^2$, whereas a single derivative yields $k\pi$ and gives~\eqref{eq:spectral_amp}. Solving the reference Poisson equation then cancels the $(k\pi)^2$ factor, removing both sources of high-frequency amplification (Appendix~S1.1).
\end{proof}

(ii) Constant-coefficient Poisson preconditioning: Lemma~\ref{lem:spectral_amp} shows that a $10\times$ finer correlation length inflates raw $L^2$ residuals $100\times$ at fixed error. To invert this $k^2$ distortion without solving the costly varying-coefficient PDE $\calL_{\mathbf{A}}$, we pass $r_{\Phi,\mu}$ through a constant-coefficient reference Poisson solver $\calL_0 := -\bar{a}_0 \Delta$ on $H^1_0(\Omega)$ ($\bar{a}_0 > 0$ with $\lVert v \rVert_{H^1_0(\Omega)} := \lVert \nabla v \rVert_{L^2(\Omega)}$). Integrating twice spatially restores solution-error units via
\begin{equation}
  \rtilde(\cdot; a) := \calL_0^{-1} r_{\Phi,\mu}(\cdot; a) \in H^1_0(\Omega).
  \label{eq:resolvent_def}
\end{equation}
Under true permeability $0 < a_{\min} I_d \preceq \mathbf{A}(x) \preceq a_{\max} I_d$, Theorem~\ref{thm:elliptic_equiv} proves uniform equivalence with respect to coefficient jumps, spatial gradients, and correlation length for fixed ellipticity bounds, so the resolvent norm tracks true gradient error up to global contrast $a_{\max}/a_{\min}$. Deployed spline reconstruction $\tilde{\mathbf{A}}$ is then analyzed separately in Proposition~\ref{prop:perturb}.

\begin{theorem}[Uniform Elliptic Tensor A Posteriori Resolvent Equivalence]
\label{thm:elliptic_equiv}
Consider symmetric diffusion $\calL_{\mathbf{A}} v := -\nabla \cdot (\mathbf{A}(x)\nabla v)$ with $\mathbf{A} \in L^\infty(\Omega; \R^{d \times d}_{\mathrm{sym}})$ obeying uniform ellipticity almost everywhere on $\Omega$ for all $\boldsymbol{\zeta} \in \R^d$ and inputs in $\supp(\calP_{\mathrm{src}}) \cup \supp(\calP_{\mathrm{tgt}})$:
\begin{equation*}
  0 < a_{\min}|\boldsymbol{\zeta}|^2 \le \boldsymbol{\zeta}^\top \mathbf{A}(x)\boldsymbol{\zeta} \le a_{\max}|\boldsymbol{\zeta}|^2 < \infty.
\end{equation*}
Then for every $\hat{\mu}(\cdot; \mathbf{A}) \in H^1_0(\Omega)$,
\begin{equation}
  \frac{a_{\min}}{\bar{a}_0} \lVert \mu(\cdot; \mathbf{A}) - \hat{\mu}(\cdot; \mathbf{A}) \rVert_{H^1_0(\Omega)} \le \lVert \rtilde(\cdot; \mathbf{A}) \rVert_{H^1_0(\Omega)} \le \frac{a_{\max}}{\bar{a}_0} \lVert \mu(\cdot; \mathbf{A}) - \hat{\mu}(\cdot; \mathbf{A}) \rVert_{H^1_0(\Omega)},
  \label{eq:thm1a}
\end{equation}
where $a_{\min} / \bar{a}_0$ and $a_{\max} / \bar{a}_0$ depend neither on $\nabla \mathbf{A}$ nor on $\ell_{\mathrm{OOD}}$, accommodating jumps and anisotropy.
\end{theorem}

\begin{proof}[Proof sketch]
Integrating both the reference Poisson equation and the true diffusion equation by parts equates gradient energy to physical flux energy. Applying Cauchy--Schwarz bounds the flux above via $a_{\max}$, while elliptic coercivity bounds it below via $a_{\min}$ to yield~\eqref{eq:thm1a} (Appendix~S1.1).
\end{proof}

Although two-sided equivalence follows from elliptic coercivity and continuity, its practical contribution is a permeability-independent $\mathcal{O}(M\log M)$ DST reference solver that supports $K$-step midpoint contraction and feeds directly into functional conformal calibration. An important scope distinction separates ideal theory from deployment: Theorem~\ref{thm:elliptic_equiv} holds for the true permeability operator $\mathbf{A}$, whereas deployed inference observes only sparse sensors and evaluates a spline-reconstructed operator $\tilde{\mathbf{A}}$. Proposition~\ref{prop:perturb} below bridges this gap by explicitly decomposing reconstruction mismatch and nonlinear closure load, while our runtime coarsening indicator and subgrid floors serve as practical safeguards rather than online certificates for unobserved curvature or sensor noise.

(iii) Pointwise control, fast DST inversion, and multi-step tightening: Theorem~\ref{thm:elliptic_equiv} bounds global gradient energy across any geometry. Practical calibration requires three further ingredients established in Corollary~\ref{cor:fast_dst}: (i) pointwise 1D error control, (ii) fast $\mathcal{O}(M\log M)$ discrete inversion via DST, and (iii) $K$-step contraction around $\bar{a}_0^\star = (a_{\min}+a_{\max})/2$ to tighten contrast bounds.

\begin{corollary}[Sobolev, DST, and Contraction Bounds]
\label{cor:fast_dst}
Three properties hold.

\textup{(i)} On one-dimensional $\Omega = (0, 1)$, Cauchy--Schwarz from Dirichlet endpoints gives $|v(x)| \le \sqrt{x(1-x)} \lVert v \rVert_{H^1_0(0,1)}$ and yields
\begin{equation*}
  \lVert \mu - \hat{\mu} \rVert_{L^\infty(0,1)} \le \frac{\bar{a}_0}{2 a_{\min}} \lVert \rtilde \rVert_{H^1_0(0,1)}.
\end{equation*}

\textup{(ii)} On uniform grids of $M$ interior nodes with $h_{\mathrm{grid}} = (M+1)^{-1}$, discrete $\calL_{0,h}$ inverts in $\mathcal{O}(M \log M)$ time via type-I DST with exact eigenvalues $(4\bar{a}_0 / h_{\mathrm{grid}}^2)\allowbreak \sin^2(k\pi h_{\mathrm{grid}}/2)$ for $k=1,\dots,M$, matching $\calL_0^{-1}$ to $\mathcal{O}(h_{\mathrm{grid}}^2)$.

\textup{(iii)} Choosing $\bar{a}_0^\star = (a_{\min} + a_{\max})/2$ under~\eqref{eq:thm1a} yields contraction factor $\kappa = (a_{\max}-a_{\min})/(a_{\max}+a_{\min}) < 1$ for $I - \calL_0^{-1}\calL_{\mathbf{A}}$ in $H^1_0(\Omega)$. Starting from $\rtilde^{(0)} := 0$, applying $K$ defect updates gives
\begin{equation*}
  \rtilde^{(k+1)} = \rtilde^{(k)} + \calL_0^{-1}\bigl(r_{\Phi,\mu} - \calL_{\mathbf{A}} \rtilde^{(k)}\bigr),
  \qquad
  e - \rtilde^{(K)} = \bigl(I - \calL_0^{-1}\calL_{\mathbf{A}}\bigr)^K e,
\end{equation*}
tightening~\eqref{eq:thm1a} in $\mathcal{O}(KM\log M)$ time to
\begin{equation}
  (1 - \kappa^K)\lVert e \rVert_{H^1_0(\Omega)} \le \lVert \rtilde^{(K)} \rVert_{H^1_0(\Omega)} \le (1 + \kappa^K)\lVert e \rVert_{H^1_0(\Omega)}.
  \label{eq:banach_tight}
\end{equation}
\end{corollary}

\begin{proof}[Proof sketch]
Integrating derivatives from homogeneous boundary endpoints controls the worst-point 1D error, while discrete sine waves diagonalize the Dirichlet Laplacian in $\mathcal{O}(M\log M)$ operations. Centering $\bar{a}_0^\star$ between $a_{\min}$ and $a_{\max}$ contracts the error by $\le \kappa < 1$ per sweep, establishing~\eqref{eq:banach_tight} (Appendix~S1.1).
\end{proof}

In practice, $K=3$ sine sweeps convert noisy PDE residuals into tight error estimates across sharp channels. For Neumann or periodic boundary conditions, cosine or Fourier transforms directly replace the DST to preserve $\mathcal{O}(KM\log M)$ preconditioning. Deployments must still address cubic reactions, sensor gaps, and parabolic accumulation, bounded next.

\subsection{Nonlinear Perturbations, Sensor Aliasing, and Parabolic Bounds}

Moving beyond linear elliptic diffusion requires accounting for nonlinear reactions, sparse sensor observations, and time-dependent residual accumulation.

(i) Nonlinear reactions and sparse sensors: two perturbations arise in practice. First, cubic reactions $c u^3$ ($c \ge 0$) add a closure load $\rho_{\mathrm{clos}}$ while $3c\hat{\mu}^2 \ge 0$ stabilizes $\calJ_{\hat{\mu},\mathbf{A}} := \calL_{\mathbf{A}} + 3c\hat{\mu}^2$. Second, sparse sensors provide only spline permeability $\tilde{\mathbf{A}}$ instead of $\mathbf{A}$. Proposition~\ref{prop:perturb} bounds how far these two perturbations separate true error from the computable proxy resolvent.

\begin{proposition}[Sensor Aliasing, Closure Perturbation, and Spline Observability]
\label{prop:perturb}
Suppose the sensor-reconstructed tensor permeability $\tilde{\mathbf{A}} \in \allowbreak L^\infty(\Omega; \allowbreak \R^{d \times d}_{\mathrm{sym}})$ and true tensor $\mathbf{A} \in \allowbreak L^\infty(\Omega; \allowbreak \R^{d \times d}_{\mathrm{sym}})$ satisfy uniform bounds $0 < a_{\min} |\boldsymbol{\zeta}|^2 \le \allowbreak \boldsymbol{\zeta}^\top \mathbf{A}(x)\boldsymbol{\zeta}, \boldsymbol{\zeta}^\top \tilde{\mathbf{A}}(x)\boldsymbol{\zeta} \le \allowbreak a_{\max} |\boldsymbol{\zeta}|^2$ almost everywhere. Consider the cubic SPDE $\calL_{\mathbf{A}} u + c u^3 = f + \xi$ ($c \ge 0$) whose mean $\mu$ solves $\calL_{\mathbf{A}} \mu + c\mu^3 + \rho_{\mathrm{clos}} = f$. Two bounds hold.

\textup{(i)} For any $\hat{\mu} \in H^1_0(\Omega)$ with proxy resolvent
\begin{equation*}
  \tilde{r}_{\Phi,\tilde{\mathbf{A}}} := \calL_0^{-1}\bigl(\calL_{\tilde{\mathbf{A}}}\hat{\mu} + c\hat{\mu}^3 - f\bigr) \in H^1_0(\Omega),
\end{equation*}
epistemic error obeys
\begin{equation}
  \lVert \mu - \hat{\mu} \rVert_{H^1_0(\Omega)} \le \frac{\bar{a}_0}{a_{\min}}\lVert \tilde{r}_{\Phi,\tilde{\mathbf{A}}} \rVert_{H^1_0(\Omega)} + \frac{\lVert \rho_{\mathrm{clos}} \rVert_{H^{-1}(\Omega)}}{a_{\min}} + \frac{\lVert \mathbf{A} - \tilde{\mathbf{A}} \rVert_{L^\infty(\Omega; \R^{d \times d})}}{a_{\min}}\lVert \hat{\mu} \rVert_{H^1_0(\Omega)},
  \label{eq:perturb_bound}
\end{equation}
where $\lVert \mathbf{A} - \tilde{\mathbf{A}} \rVert_{L^\infty(\Omega; \R^{d \times d})} := \operatorname*{ess\,sup}_{x \in \Omega} \lVert \mathbf{A}(x) - \tilde{\mathbf{A}}(x) \rVert_2$ measures the worst-case permeability error.

\textup{(ii)} If $\mathbf{A} \in W^{2,\infty}(\Omega; \R^{d\times d}_{\mathrm{sym}})$ obeys $\lVert D^2 \mathbf{A} \rVert_{L^\infty(\Omega)} \le M_2$ and $S$ tensor-grid sensors with spacing $h_{\mathrm{sens}}$ carry noise $|\varepsilon_{\mathrm{sens}}| \le \delta_{\mathrm{sens}}$, natural cubic spline reconstruction satisfies
\begin{equation*}
  \lVert \mathbf{A} - \tilde{\mathbf{A}} \rVert_{L^\infty} \le \Delta_{\mathrm{sens}} := C_{\mathrm{spl}} h_{\mathrm{sens}}^2 M_2 + C_{\mathrm{stab}}\delta_{\mathrm{sens}},
\end{equation*}
so any deployment within the observability regime $\Delta_{\mathrm{sens}} \le \varepsilon_{\mathrm{obs}} a_{\min}$ confines sensor mismatch in~\eqref{eq:perturb_bound} to $\varepsilon_{\mathrm{obs}}\lVert \hat{\mu} \rVert_{H^1_0(\Omega)}$.
\end{proposition}

\begin{proof}[Proof sketch]
For part~(i), subtracting the cubic mean PDE decomposes the error into proxy residual, sensor mismatch, and closure load, while cubic monotonicity drops the reaction differences. Part~(ii) then bounds sensor mismatch via~\eqref{eq:perturb_bound} (Appendix~S1.1).
\end{proof}

(ii) Practical observability and label-free safeguards: inequality~\eqref{eq:perturb_bound} separates deployed error into three additive sources: computable proxy residual, nonlinear closure load, and sensor interpolation mismatch. Proposition~\ref{prop:perturb}(ii) characterizes a structural regularity regime using unmeasured curvature $M_2$, sensor noise $\delta_{\mathrm{sens}}$, and ellipticity $a_{\min}$, rather than an online certificate. For correlation scale $\ell_{\mathrm{OOD}}$, curvature $M_2 \asymp a_{\max}\ell_{\mathrm{OOD}}^{-2}$ requires $(h_{\mathrm{sens}} / \ell_{\mathrm{OOD}})^2 \ll a_{\min}/a_{\max}$ and low sensor noise, whereas subgrid waves ($h_{\mathrm{sens}} \gtrsim \ell_{\mathrm{OOD}}$) loosen~\eqref{eq:perturb_bound}.

Because $(\mathbf{A}, M_2, \delta_{\mathrm{sens}}, \rho_{\mathrm{clos}})$ are unobservable without labels, we pair~\eqref{eq:perturb_bound} with two label-free runtime safeguards. Specifically, we use the coarsening indicator $\widehat{\delta}_a := \lVert \tilde{a}_S - \tilde{a}_{S/2} \rVert_{L^\infty(\Omega)}$ (a diagnostic rather than an upper bound) and the residual floor $\beta_{\mathrm{alias}} \tilde{r}_{\Phi,\mathrm{prior}}$ (Section~\ref{sec:closure_scr}), auditing the resulting sensor nullspaces in Section~\ref{sec:stress_suite}.

(iii) Parabolic causal heat filtering: for time-dependent parabolic diffusion $\partial_t \mu + \calL_{\mathbf{A}} \mu = f$ with zero initial error $e(\cdot, 0) = 0$, local force imbalances accumulate over time. Replacing the elliptic Poisson solve with a causal heat filter integrates past residuals exponentially in $\mathcal{O}(N_t M \log M)$ time via exact sine-mode updates:
\begin{equation}
  \rtilde(\cdot, t; a) := \int_0^t e^{-(t-s)\calL_0} r_{\Phi,\mu}(\cdot, s; a) \, ds.
  \label{eq:causal_resolvent}
\end{equation}
Theorem~\ref{thm:parabolic_equiv} confirms that~\eqref{eq:causal_resolvent} bounds final-time $L^2$ error and gradient energy uniformly across $\ell_{\mathrm{OOD}}$ at fixed ellipticity bounds whenever $\bar{a}_0 > a_{\max}/2$.

\begin{theorem}[Parabolic Causal Resolvent Bound]
\label{thm:parabolic_equiv}
Assume symmetric tensor permeability $0 < \allowbreak a_{\min} |\boldsymbol{\zeta}|^2 \le \allowbreak \boldsymbol{\zeta}^\top \mathbf{A}(x)\boldsymbol{\zeta} \le \allowbreak a_{\max} |\boldsymbol{\zeta}|^2$ almost everywhere with zero initial error $e(\cdot, 0) = 0$. Choose reference constant $\bar{a}_0 > a_{\max}/2$ so that $\delta := \max(|\bar{a}_0 - a_{\min}|, \allowbreak |a_{\max} - \bar{a}_0|) < \bar{a}_0$ and $\eta_0 := \bar{a}_0 - \delta > 0$. Defining $\tilde{e} := e - \rtilde$, the discrepancy satisfies
\begin{equation*}
  \partial_t \tilde{e} + \calL_0 \tilde{e} = (\calL_0 - \calL_{\mathbf{A}}) e,
\end{equation*}
together with the coercive energy bound
\begin{equation}
  \lVert \tilde{e}(\cdot, t) \rVert_{L^2(\Omega)}^2 + \eta_0 \int_0^t \lVert \tilde{e}(\cdot, s) \rVert_{H^1_0(\Omega)}^2 \, ds \le \frac{\delta^2}{\eta_0} \int_0^t \lVert \rtilde(\cdot, s) \rVert_{H^1_0(\Omega)}^2 \, ds,
  \label{eq:parabolic_bound}
\end{equation}
which bounds both $\lVert e(\cdot, t) \rVert_{L^2(\Omega)}$ and $\int_0^t \lVert e(\cdot, s) \rVert_{H^1_0(\Omega)}^2 \, ds$ via $e = \rtilde + \tilde{e}$ with constants independent of $\ell_{\mathrm{OOD}}$ at fixed ellipticity contrast.
\end{theorem}

\begin{proof}[Proof sketch]
Subtracting the causal filter leaves a damped heat equation driven by $(\calL_0 - \calL_{\mathbf{A}})e$, and Young's inequality separates the diffusive decay term. Choosing $\bar{a}_0 > a_{\max}/2$ keeps damping dominant across $[0, t]$, establishing~\eqref{eq:parabolic_bound} (Appendix~S1.1).
\end{proof}

The choice $\bar{a}_0 > a_{\max}/2$ ensures that causal sine filtering remains stable uniformly with respect to spatial gradients at fixed ellipticity bounds. In particular, the midpoint $\bar{a}_0^\star = (a_{\min} + a_{\max})/2$ satisfies $\bar{a}_0^\star > a_{\max}/2$ whenever $a_{\min} > 0$. Because these resolvent bounds track deterministic mean discrepancy, turning them into calibrated bands next requires an architecture that separates mean error from random forcing dispersion.

\section{Disentangled DeepONet Architecture and Physics Adaptation}
\label{sec:arch_ttbpu}

Guided by these error bounds, we organize the framework into three modular tiers so that core calibration operates independently of optional test-time solvers. Tier~1 (core PR-Conformal) pairs a dual-head moment DeepONet with single-pass branch LLLA and resolvent-preconditioned conformal scores. Tier~2 (optional refinement) adds spectral-resolvent defect steps and screened nonlinear closure, while Tier~3 (optional adaptation) introduces weak-form Galerkin updates (Mean-BPU, Joint-BPU, and Guarded-BPU) for sparse-sensor regimes. Table~\ref{tab:mode_config} maps these tiers to the five deployment configurations evaluated in Algorithm~\ref{alg:pr_conformal} and Section~\ref{sec:experiments}.

\begin{table}[tbp]
  \centering
  \caption{Modular configuration map linking framework tiers to deployment modes.}
  \label{tab:mode_config}
  \footnotesize
  \setlength{\tabcolsep}{4pt}
  \renewcommand{\arraystretch}{1.06}
  \par\vspace{3pt}
  \begin{tabularx}{\textwidth}{@{}lcccc>{\raggedright\arraybackslash}X@{}}
    \toprule
    Mode & Core PR & Spectral ref. & Nonlinear clos. & BPU & Primary role \\
    \midrule
    PR & Yes & No & No & None & Core calibrated baseline \\
    PR-SR & Yes & Yes & Conditional & None & Lower deterministic PDE bias \\
    Mean-BPU & Yes & No & Conditional & Mean only & Stable under jumps or outliers \\
    Joint-BPU & Yes & No & Conditional & Mean + cov. & Narrowest bands under smooth shifts \\
    Guarded-BPU & Yes & No & Conditional & Guarded cov. & Protects against under-coverage \\
    \bottomrule
  \end{tabularx}
\end{table}

\subsection{Dual-Head Moment DeepONet}
\label{sec:dual_head}

\begin{figure}[t]
  \centering
  \includegraphics[width=\textwidth]{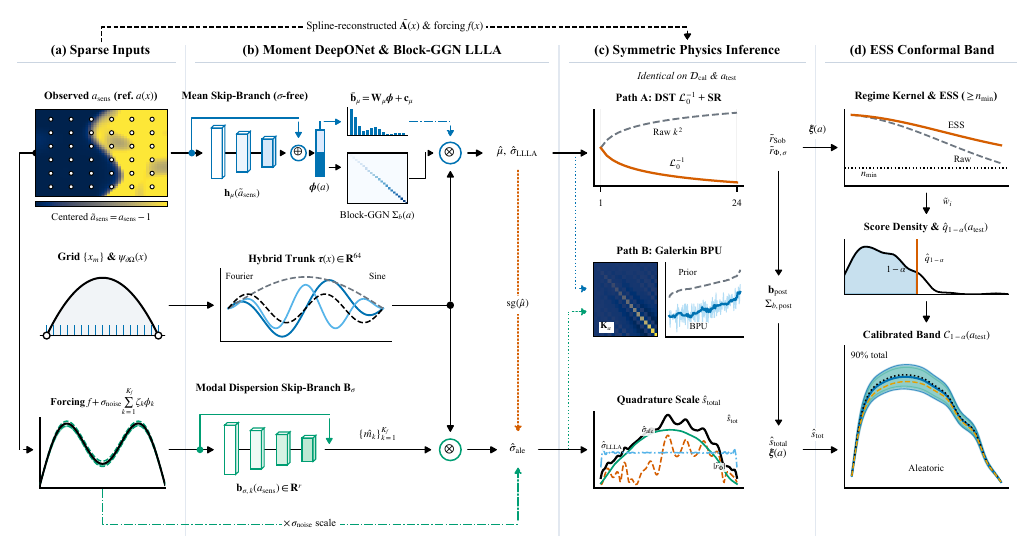}
  \caption{PR-Conformal-DeepONet and test-time BPU pipeline. (a) Observed sensors $a_{\mathrm{sens}}$ (true $a(x)$ for visualization only), boundary envelope, and forcing. (b) Decoupled branches with block generalized Gauss--Newton LLLA. (c) DST resolvents and Galerkin BPU. (d) ESS-floored calibration.}
  \label{fig:architecture}
\end{figure}

Accurate resolvent tracking requires $\hat{\mu} \in H^1_0(\Omega)$ to remain decoupled from random forcing draws $\xi_a(\omega)$. Joint Gaussian log-likelihood training in Prob-DeepONet~\cite{moya2025conformalized} compromises this separation because mean approximation bias can leak into an inflated scale estimate $\hat{\sigma}$. We avoid this confounding both structurally and through moment PDE supervision (Figure~\ref{fig:architecture}).

Over a shared trunk $\boldsymbol{\tau}(x, t) \in \R^r$ ($r = 64$, Appendix~S2) with centered sensors $\tilde{a}_{\mathrm{sens}} := a_{\mathrm{sens}} - 1$, two decoupled branches govern prediction~\cite{lu2021deeponet,moya2025conformalized}.

(i) Mean branch: concatenating hidden activations $\mathbf{h}_\mu(\tilde{a}_{\mathrm{sens}})$ with skip sensors forms $\boldsymbol{\phi}(a) = [\mathbf{h}_\mu(\tilde{a}_{\mathrm{sens}});\, \tilde{a}_{\mathrm{sens}}]$. It outputs $\bar{\mathbf{b}}_\mu = \mathbf{W}_\mu \boldsymbol{\phi}(a) + \mathbf{c}_\mu \in \R^r$ without $\sigma_{\mathrm{noise}}$, keeping linear mean predictions invariant to forcing-scale shifts and isolating $\bar{\mu}(a)$ when $c > 0$.

(ii) Dispersion branch: averaging a multilayer perceptron on $\tilde{a}_{\mathrm{sens}}$ with a linear skip projection from $\boldsymbol{\phi}(a)$ ($0.5$ weight each) yields modal weights $\{\mathbf{b}_{\sigma,k}(a_{\mathrm{sens}})\}_{k=1}^{K_f}$. Inner products with the $64$ boundary-vanishing trunk modes yield modal responses $\hat{m}_k(x, t; a) := \allowbreak \langle \mathbf{b}_{\sigma,k}(a_{\mathrm{sens}}), \boldsymbol{\tau}(x, t) \rangle$ and the decoupled dual-head predictions:
\begin{equation}
  \hat{\mu}(x, t; a) = \langle \bar{\mathbf{b}}_\mu(a_{\mathrm{sens}}), \boldsymbol{\tau}(x, t) \rangle,
  \qquad
  \sigale(x, t; a) = \sigma_{\mathrm{noise}}\Bigl(\sum_{k=1}^{K_f} \hat{m}_k(x, t; a)^2 + \varepsilon_\sigma\Bigr)^{1/2}.
  \label{eq:dual_head}
\end{equation}
Because $\sigma_{\mathrm{noise}}$ is factored out externally with floor $\varepsilon_\sigma > 0$, the modal shape networks remain scale-invariant across forcing shifts.

We train parameter vector $\boldsymbol{\theta}$ once on $\calD_{\mathrm{train}}$ using $\mathbf{A}$, unit $\calL_{0,h}^{-1}$ ($\bar{a}_0 = 1$), and norm $\lVert w \rVert_{L^2_h} := \bigl(M^{-1} \sum_{m=1}^M w_m^2\bigr)^{1/2}$. Loss~\eqref{eq:train_loss} combines three terms: (i) noisy data fit, (ii) resolvent-smoothed mean PDE residual, and (iii) stop-gradient modal dispersion PDE residuals:
\begin{equation}
\begin{aligned}
  \calL_{\mathrm{train}}(\boldsymbol{\theta}) &= w_{\mathrm{data}} \E_{\calD_{\mathrm{train}}}\bigl[\lVert \hat{\mu} - u \rVert_{L^2_h}^2\bigr] + w_{\mathrm{pde}} \E_{\calD_{\mathrm{train}}}\bigl[\bigl\lVert \calL_{0,h}^{-1}\bigl(\calL_{\mathbf{A}}\hat{\mu} + c\hat{\mu}^3 - f\bigr) \bigr\rVert_{L^2_h}^2\bigr] \\
  &\quad + \frac{w_{\mathrm{pde}}}{K_f} \sum_{k=1}^{K_f} \E_{\calD_{\mathrm{train}}}\bigl[\bigl\lVert \calL_{0,h}^{-1}\bigl(\calL_{\mathbf{A}}\hat{m}_k + 3c\,\mathrm{sg}(\hat{\mu})^2\hat{m}_k - \phi_k\bigr) \bigr\rVert_{L^2_h}^2\bigr].
\end{aligned}
  \label{eq:train_loss}
\end{equation}
In~\eqref{eq:train_loss}, $w_{\mathrm{pde}} \gg w_{\mathrm{data}}$ ($w_{\mathrm{pde}}/w_{\mathrm{data}} = 200$) anchors $\hat{\mu}$ near the certainty-equivalent PDE solution, while stopping gradients through $\mathrm{sg}(\hat{\mu})$ prevents dispersion residuals from distorting the mean head. Lemma~\ref{lem:ce_target} proves this weighting shrinks residual noise bias inversely in $w_{\mathrm{pde}}/w_{\mathrm{data}}$.

\begin{lemma}[Certainty-Equivalent Loss Dominance]
\label{lem:ce_target}
Fix an input $a$ with reconstructed permeability $\tilde{\mathbf{A}}$, conditional mean $\mu(a) = \E[u \mid a]$, and certainty-equivalent state $\bar{\mu}_{\tilde{\mathbf{A}}}$ solving $\mathcal{R}(\bar{\mu}_{\tilde{\mathbf{A}}}) = 0$. In the discrete $L^2_h$ norm above, define residual $\mathcal{R}(v)$ and mean-head objective $J_{\mathrm{mean}}(v)$ by
\begin{equation*}
\begin{aligned}
  \mathcal{R}(v) &:= \calL_0^{-1}\bigl(\calL_{\tilde{\mathbf{A}}} v + c v^3 - f\bigr),
  \\ J_{\mathrm{mean}}(v) &:= w_{\mathrm{data}}\E\bigl[\lVert v - u \rVert_{L^2_h}^2 \mid a\bigr] + w_{\mathrm{pde}}\lVert \mathcal{R}(v) \rVert_{L^2_h}^2.
\end{aligned}
\end{equation*}
Let $v^\star$ minimize $J_{\mathrm{mean}}(v)$ and set $\delta v := v^\star - \bar{\mu}_{\tilde{\mathbf{A}}}$.

\textup{(i)} Unconditionally,
\begin{equation}
\begin{aligned}
  \lVert \mathcal{R}(v^\star) \rVert_{L^2_h} &\le \sqrt{\frac{w_{\mathrm{data}}}{w_{\mathrm{pde}}}}\,\lVert \mu(a) - \bar{\mu}_{\tilde{\mathbf{A}}} \rVert_{L^2_h}, \\
  \lVert \delta v \rVert_{L^2_h} &\le 2\lVert \mu(a) - \bar{\mu}_{\tilde{\mathbf{A}}} \rVert_{L^2_h}.
\end{aligned}
  \label{eq:ce_dom}
\end{equation}

\textup{(ii)} Suppose the discrete linearized tangent resolvent $\calT := \calL_0^{-1}\calJ_{\bar{\mu},\tilde{\mathbf{A}}}$ ($\calJ_{\bar{\mu},\tilde{\mathbf{A}}} = \calL_{\tilde{\mathbf{A}}} + 3c\bar{\mu}_{\tilde{\mathbf{A}}}^2$) satisfies $\sigma_{\min}(\calT) > 0$. Then there exists an explicit remainder constant $C_{\mathrm{nl}} < \infty$ vanishing when $c = 0$, obeying
\begin{equation}
  \lVert \delta v \rVert_{L^2_h} \le \frac{\lVert \mu(a) - \bar{\mu}_{\tilde{\mathbf{A}}} \rVert_{L^2_h}}{1 + (w_{\mathrm{pde}}/w_{\mathrm{data}})\sigma_{\min}(\calT)^2} + C_{\mathrm{nl}}\,\lVert \delta v \rVert_{L^2_h}^2,
  \label{eq:ce_local}
\end{equation}
so within the local closure region $\lVert \delta v \rVert_{L^2_h} \le (2 C_{\mathrm{nl}})^{-1}$, the deviation obeys
\begin{equation*}
  \lVert \delta v \rVert_{L^2_h} \le 2\bigl[1 + (w_{\mathrm{pde}}/w_{\mathrm{data}})\sigma_{\min}(\calT)^2\bigr]^{-1}\lVert \mu(a) - \bar{\mu}_{\tilde{\mathbf{A}}} \rVert_{L^2_h}.
\end{equation*}
\end{lemma}

\begin{proof}[Proof sketch]
Zero-mean forcing fluctuations average out of the expected squared error. The training objective then balances mean mismatch against the smoothed PDE residual, yielding~\eqref{eq:ce_dom}. Setting $w_{\mathrm{pde}} \gg w_{\mathrm{data}}$ drives minimizers toward $\bar{\mu}_{\tilde{\mathbf{A}}}$ at rate $w_{\mathrm{data}}/w_{\mathrm{pde}}$ in~\eqref{eq:ce_local} (Appendix~S1.2).
\end{proof}

With $w_{\mathrm{pde}} \gg w_{\mathrm{data}}$, Lemma~\ref{lem:ce_target} drives $\hat{\mu}$ toward $\bar{\mu}_{\tilde{\mathbf{A}}}$ despite noisy targets. Omitting $\sigma_{\mathrm{noise}}$ from the mean branch also isolates $\hat{\mu}$ across forcing shifts prior to closure. To quantify OOD epistemic uncertainty around both heads, we next introduce single-pass curvature and residual refinement.

\subsection{Last-Layer Laplace Variance and Defect Refinement}
\label{sec:llla_sr}

To quantify epistemic uncertainty and sharpen deterministic predictions without MCMC sampling, ensembles, or variational training~\cite{yang2022randomized,lin2023bdeeponet,garg2023vbdeeponet,lone2026alphavi}, we combine single-pass LLLA curvature, multi-step spectral-resolvent refinement, and modal residual scoring. Each component requires only observable inputs and no OOD solution labels.

(i) Last-layer Laplace variance: we estimate parameter uncertainty in one forward pass via last-layer Laplace approximation~\cite{daxberger2021laplace} on branch output weights. Intuitively, LLLA measures how far test branch features $\boldsymbol{\phi}(a)$ depart from the training feature mean $\bar{\boldsymbol{\phi}}_{\mathrm{train}}$ via $\Delta\boldsymbol{\phi}(a) := \boldsymbol{\phi}(a) - \bar{\boldsymbol{\phi}}_{\mathrm{train}}$. With centered features $\tilde{\boldsymbol{\phi}}(a) := (1, \Delta\boldsymbol{\phi}(a)^\top)^\top$ and trunk matrix $\mathbf{T} := [\boldsymbol{\tau}(x_1), \dots, \boldsymbol{\tau}(x_M)]^\top \in \R^{M \times r}$, the output Jacobian is $\mathbf{J}_n = \tilde{\boldsymbol{\phi}}(a_n)^\top \otimes \mathbf{T}$.

Because $\sum_{n=1}^N \Delta\boldsymbol{\phi}(a_n) = \mathbf{0}$, cross-blocks between the intercept and $\Delta\boldsymbol{\phi}$ vanish. To avoid dense matrix inversion, Kronecker-factored approximate curvature (KFAC) generalized Gauss--Newton (GGN) precision with ridge $\tau_0 I_r$ decouples input precision into $N\,\mathrm{blkdiag}(1, \Sigma_h)$ paired with output covariance $\Sigma_{\mathrm{out}} \in \R^{r \times r}$, yielding
\begin{equation}
\begin{aligned}
  \Sigma_{\mathrm{out}} &:= \Bigl(\tau_0 I_r + (\sigma_{\mathrm{obs}}^2 M)^{-1}\mathbf{T}^\top \mathbf{T}\Bigr)^{-1}, \\
  \Sigma_b(a) &= N^{-1}\bigl(1 + \Delta\boldsymbol{\phi}(a)^\top \Sigma_h^{-1}\Delta\boldsymbol{\phi}(a)\bigr)\Sigma_{\mathrm{out}}, \\
  \sigllla^2(x, t; a) &= \boldsymbol{\tau}(x, t)^\top \Sigma_b(a) \, \boldsymbol{\tau}(x, t).
\end{aligned}
  \label{eq:llla_var}
\end{equation}
Here $\Sigma_h^{-1} = \mathrm{blkdiag}(\Sigma_{\mathbf{h}}^{-1}, \Sigma_{\tilde{a}}^{-1})$ applies ridge shrinkage to hidden features and sensors (constants in Appendix~S2). Geometrically, the Mahalanobis term $\Delta\boldsymbol{\phi}(a)^\top \Sigma_h^{-1}\Delta\boldsymbol{\phi}(a)$ inflates $\sigllla$ automatically whenever test sensor patterns depart from the training manifold. Section~\ref{sec:stress_suite} validates this Kronecker factorization against exact unfactored GGN and full-KFAC, while optional spectral-tail monitoring also tracks high-frequency tail energy over leading cosine or Fourier modes.

(ii) Spectral-resolvent defect refinement: using only spline permeability $\tilde{\mathbf{A}}$, we lower deterministic PDE error at test time by applying $J_{\mathrm{SR}}$ under-relaxed updates with $\beta_{\mathrm{SR}} \in (0, 1]$:
\begin{equation*}
  \hat{\mu} \leftarrow \hat{\mu} - \beta_{\mathrm{SR}} \rtilde^{(K)},
  \qquad
  \hat{m}_k \leftarrow \hat{m}_k - \beta_{\mathrm{SR}} \tilde{r}_{\Phi,k}^{(2)}.
\end{equation*}
On linear diffusion centered at $\bar{a}_0^\star = (a_{\min} + a_{\max})/2$, under Corollary~\ref{cor:fast_dst}(iii), the update maps $e \mapsto \bigl[(1 - \beta_{\mathrm{SR}})I + \beta_{\mathrm{SR}}(I - \calL_0^{-1}\calL_{\mathbf{A}})^K\bigr]e$, contracting error in $H^1_0(\Omega)$ to the sensor floor of Proposition~\ref{prop:perturb} while damping sharp-jump overshoot.

(iii) Modal residual scale: recomputing $K$-step resolvents $\tilde{r}_{\Phi,k}^{(K)}$ of $(\calL_{\tilde{\mathbf{A}}} + 3c\hat{\mu}^2)\hat{m}_k - \phi_k$ yields
\begin{equation}
  \tilde{r}_{\Phi,\sigma}(x;a) := \sigma_{\mathrm{noise}}\Bigl(\sum_{k=1}^{K_f}\bigl[\tilde{r}_{\Phi,k}^{(K)}(x; a)\bigr]^2\Bigr)^{1/2}.
  \label{eq:r_sigma}
\end{equation}
While $\tilde{r}_{\Phi,\sigma}$ and $\rtilde^{(K)}$ cover linear residuals, strong cubic reactions also require screening mean bias and aliasing.

\subsection{Conservative Nonlinear Closure and Subgrid Screening}
\label{sec:closure_scr}

Under strong cubic reactions ($c > 0$), safe plug-in closure~\eqref{eq:nl_closure} proceeds in four parts: (i) bounding linearized tangent dispersion, (ii) adding nonlinear and aliasing margins, (iii) gating closure at $\widehat{\chi}_{\mathrm{clos}}^{\mathrm{scr}}(a) < 1$ across 1D and 2D meshes, and (iv) flooring BPU against subgrid aliasing.

(i) Tangent dispersion envelope: we first bound how much surrogate errors inflate linearized dispersion. Using sensor minimum $\tilde{a}_{\min}(a) := \min_e \tilde{a}_e(a) > 0$, one-step mean and modal resolvents yield the pointwise mean error bound $\Delta\hat{\mu}_\infty(a)$ and tangent-sensitivity factor $L_\mu(a)$, which measures how mean error perturbs the reaction coefficient $3c\hat{\mu}^2$:
\begin{equation*}
\begin{aligned}
  \calL_{0,h}\tilde{r}_{\Phi,\mu}^{(1)} &= \calL_{\tilde{\mathbf{A}},h}\hat{\mu} + c\hat{\mu}^3 - f,
  \qquad
  \calL_{0,h}\tilde{r}_{\Phi,k}^{(1)} = \bigl(\calL_{\tilde{\mathbf{A}},h} + 3c\hat{\mu}^2\bigr)\hat{m}_k - \phi_k, \\
  \Delta\hat{\mu}_\infty(a) &:= \frac{\bar{a}_0}{2\tilde{a}_{\min}(a)}\lVert \tilde{r}_{\Phi,\mu}^{(1)}(\cdot; a) \rVert_{H^1_0},
  \qquad
  L_{\mu}(a) := \frac{3c\bigl(2\lVert \hat{\mu} \rVert_{L^\infty} + \Delta\hat{\mu}_\infty(a)\bigr)\Delta\hat{\mu}_\infty(a)}{2\pi \tilde{a}_{\min}(a)}.
\end{aligned}
\end{equation*}
Combining $\hat{\mu}$ with $\Delta\hat{\mu}_\infty(a)$ defines the mean envelope $\hat{\mu}^+(x; a) := \allowbreak |\hat{\mu}(x; a)| + \Delta\hat{\mu}_\infty(a)$ and a rigorous 1D envelope $\hat{\sigma}_{\mathrm{ale}}^+$ on $\sigma_{\mathrm{tan},\tilde{\mathbf{A}}}$:
\begin{equation}
\begin{aligned}
  \hat{\sigma}_{\mathrm{ale},0}^+(x; a) &:= \sigale(x; a) + \frac{\bar{a}_0\,\sigma_{\mathrm{noise}}}{2\tilde{a}_{\min}(a)}\Bigl(\sum_{k=1}^{K_f}\lVert \tilde{r}_{\Phi,k}^{(1)}(\cdot; a) \rVert_{H^1_0}^2\Bigr)^{1/2}, \\
  \hat{\sigma}_{\mathrm{ale}}^+(x; a) &:= \hat{\sigma}_{\mathrm{ale},0}^+(x; a) + L_{\mu}(a)\,\lVert \hat{\sigma}_{\mathrm{ale},0}^+(\cdot; a) \rVert_{L^2}, \\
  \hat{\sigma}_{\mathrm{ale}}^{\mathrm{scr}}(x; a) &:= \hat{\sigma}_{\mathrm{ale}}^+(x; a) + \widehat{\Delta\sigma}_{\mathrm{nl}}(a) + \widehat{\Delta\sigma}_{\mathrm{alias}}(a),
  \qquad
  \widehat{\chi}_{\mathrm{clos}}^{\mathrm{scr}}(a) := \frac{3c\lVert (\hat{\sigma}_{\mathrm{ale}}^{\mathrm{scr}})^2 \rVert_{L^\infty(\Omega)}}{\lambda_1(\Omega)\tilde{a}_{\min}^{\mathrm{scr}}(a)}.
\end{aligned}
  \label{eq:chi_scr}
\end{equation}

(ii) Nonlinear and aliasing safety margins: we next add two computable safety margins to form $\hat{\sigma}_{\mathrm{ale}}^{\mathrm{scr}}$ in~\eqref{eq:chi_scr}: nonlinear moment mismatch $\widehat{\Delta\sigma}_{\mathrm{nl}}(a)$ and subgrid aliasing $\widehat{\Delta\sigma}_{\mathrm{alias}}(a)$. First, propagating modal residuals into $L^2$ and pointwise envelopes ($\tilde{m}_{k,L^2}^+$ and $\tilde{m}_k^+$) bounds higher-order cubic moments:
\begin{equation}
\begin{aligned}
  \tilde{m}_{k,L^2}^+ &:= \sigma_{\mathrm{noise}}\lVert \hat{m}_k \rVert_{L^2} + \frac{\bar{a}_0\sigma_{\mathrm{noise}}}{\pi\tilde{a}_{\min}(a)}\lVert \tilde{r}_{\Phi,k}^{(1)}(\cdot; a) \rVert_{H^1_0(0,1)}, \\
  \tilde{m}_k^+(x; a) &:= \sigma_{\mathrm{noise}}|\hat{m}_k(x; a)| + L_\mu(a)\tilde{m}_{k,L^2}^+ + \frac{\bar{a}_0\sigma_{\mathrm{noise}}}{2\tilde{a}_{\min}(a)}\lVert \tilde{r}_{\Phi,k}^{(1)}(\cdot; a) \rVert_{H^1_0(0,1)}.
\end{aligned}
  \label{eq:modal_envelopes}
\end{equation}
From~\eqref{eq:modal_envelopes}, sums $M_4^+ := \sum_{k=1}^{K_f}(\tilde{m}_k^+)^4$ and $M_6^+ := \sum_{k=1}^{K_f}(\tilde{m}_k^+)^6$ enter Lemma~\ref{lem:closure_attenuation}(iii) at Laplace-distribution moment bounds $(\kappa_4, \kappa_6) = (6, 90)$. Writing $(z)_+ := \max(z, 0)$ yields the moment bounds and uncentered cubic load $g_{\mathrm{cub}}$ below:
\begin{equation*}
\begin{aligned}
  \widehat{E}_{w^4} &:= 3(\hat{\sigma}_{\mathrm{ale}}^+)^4 + (\kappa_4 - 3)_+ M_4^+,
  \qquad
  g_{\mathrm{cub}} := c\bigl(3\hat{\mu}^+\sqrt{\widehat{E}_{w^4}} + \sqrt{\widehat{E}_{w^6}}\bigr), \\
  \widehat{E}_{w^6} &:= 15(\hat{\sigma}_{\mathrm{ale}}^+)^6 + 15(\kappa_4 - 3)_+(\hat{\sigma}_{\mathrm{ale}}^+)^2 M_4^+ + (\kappa_6 - 15\kappa_4 + 30)_+ M_6^+.
\end{aligned}
\end{equation*}
Second, $2\times$ dyadic coarsening ($2^2 - 1 = 3$) gives the Richardson spline-error proxy $\widehat{\delta}_{\mathrm{Rich}}(a) := \widehat{\delta}_a(a)/3$, floored permeability $\tilde{a}_{\min}^{\mathrm{scr}}(a)$, and modal gradient norm $M_{H^1}(a)$:
\begin{equation*}
  \tilde{a}_{\min}^{\mathrm{scr}}(a) := \max\Bigl(\tilde{a}_{\min}(a) - \widehat{\delta}_{\mathrm{Rich}}(a),\, \frac{1}{2}\tilde{a}_{\min}(a)\Bigr),
  \qquad
  M_{H^1}(a) := \sigma_{\mathrm{noise}}\Bigl(\sum_{k=1}^{K_f}\lVert \hat{m}_k \rVert_{H^1_0}^2\Bigr)^{1/2}.
\end{equation*}
Pairing $\widehat{\delta}_{\mathrm{Rich}}$ with $M_{H^1}(a)$ yields both margins in~\eqref{eq:chi_margins}:
\begin{equation}
  \widehat{\Delta\sigma}_{\mathrm{nl}}(a) := \frac{\lVert g_{\mathrm{cub}}(\cdot; a) \rVert_{L^2(0,1)}}{2\pi\tilde{a}_{\min}(a)},
  \qquad
  \widehat{\Delta\sigma}_{\mathrm{alias}}(a) := \frac{\widehat{\delta}_{\mathrm{Rich}}(a)\,M_{H^1}(a)}{2\tilde{a}_{\min}(a)}.
  \label{eq:chi_margins}
\end{equation}

(iii) Criticality gate and 2D fixed-mesh extension: we monitor criticality via the unscreened ratio $\widehat{\chi}_{\mathrm{clos,tan}}^+(a)$ below and activate~\eqref{eq:nl_closure} only when $\widehat{\chi}_{\mathrm{clos}}^{\mathrm{scr}}(a) < 1$ holds in~\eqref{eq:chi_scr}.
\begin{equation*}
  \widehat{\chi}_{\mathrm{clos,tan}}^+(a) := \frac{3c\lVert (\hat{\sigma}_{\mathrm{ale}}^+)^2 \rVert_{L^\infty(\Omega)}}{\lambda_1(\Omega)\,\tilde{a}_{\min}(a)}.
\end{equation*}
On 1D domain $\Omega=(0,1)$ with discrete root $\lambda_{1,h}^{1/2}$ replacing $\pi$ on finite grids (Appendix~S2.2), $\hat{\sigma}_{\mathrm{ale}}^+$ rigorously bounds discrete spline-operator tangent dispersion $\sigma_{\mathrm{tan},\tilde{\mathbf{A}}}$ at $\bar{\mu}_{\tilde{\mathbf{A}}}$. Whenever $\kappa_4 \le 6$ and $\kappa_6 \le 90$, residual bound $\widehat{\Delta\sigma}_{\mathrm{nl}}$ further bounds $\Delta\sigma_{\mathrm{nl}}(\tilde{\mathbf{A}})$.

In two dimensions ($d=2$), continuous $H^1_0((0,1)^2)$ does not embed into $L^\infty((0,1)^2)$. However, every uniform $M_{\mathrm{1D}}\times M_{\mathrm{1D}}$ Dirichlet finite-volume mesh obeys the discrete inequality with Poincar\'e root $\lambda_{1,2\mathrm{D},h}^{1/2}$ (Appendix~S2.2).
\begin{equation*}
  \lVert v \rVert_{\ell^\infty(\Omega_h)} \le C_{\infty,2\mathrm{D}}(h_{\mathrm{grid}})\lVert v \rVert_{H^1_{0,h}(\Omega_h)},
  \qquad
  C_{\infty,2\mathrm{D}}(h_{\mathrm{grid}}) = \mathcal{O}\bigl(\sqrt{|\log h_{\mathrm{grid}}|}\bigr).
\end{equation*}
Replacing $(1/2, \pi^{-1})$ with $(C_{\infty,2\mathrm{D}}(h_{\mathrm{grid}}), \lambda_{1,2\mathrm{D},h}^{-1/2})$ renders both 2D envelopes and gate~\eqref{eq:chi_scr} rigorous fixed-mesh $\ell^\infty(\Omega_h)$ bounds while $L^2$ control remains mesh-free. Meanwhile, $\widehat{\Delta\sigma}_{\mathrm{alias}}$ in~\eqref{eq:chi_margins} remains a heuristic sub-Nyquist proxy, audited directly in Section~\ref{sec:stress_suite}.

(iv) Subgrid aliasing floor under BPU: fitting the spline PDE under test-time BPU can drive interpolated residuals near zero despite hidden subgrid waves. Without OOD solution labels, we apply an aliasing floor to $\rtilde$: fixed flooring applies $\beta = \beta_{\mathrm{alias}}$ uniformly, whereas adaptive flooring $\beta_{\mathrm{alias}}^{\mathrm{adap}}(a)$ activates only when coarsening exceeds the tuning quantile $\bar{\varrho}_{\mathrm{tune}} := \Quantile_{0.75}(\varrho_{\mathrm{coarse}}(\calD_{\mathrm{tune}}))$ (zero tuning-leakage slack $\Delta_{\mathrm{tune}} = 0$, defined in Section~\ref{sec:conformal}; Appendix~S2).
\begin{equation*}
\begin{aligned}
  \rtilde &\leftarrow \bigl(\rtilde^2 + \beta^2 \tilde{r}_{\Phi,\mathrm{prior}}^2\bigr)^{1/2},
  \\ \beta_{\mathrm{alias}}^{\mathrm{adap}}(a) &:= \beta_{\mathrm{alias}}\min\Bigl(1,\, \frac{\max(\varrho_{\mathrm{coarse}}(a)/\bar{\varrho}_{\mathrm{tune}} - 1,\, 0)}{3}\Bigr).
\end{aligned}
\end{equation*}
Although moment supervision, sine resolvents, SR refinement, and ESS calibration transfer directly to grid-based operators such as FNOs under clean observations (Section~\ref{sec:experiments}), the continuous trunk basis $\boldsymbol{\tau}(x)$ of DeepONet additionally enables the weak-form Galerkin adaptation developed next.

\subsection{Linear Galerkin Update and Variance-Collapse Guard}
\label{sec:ttbpu_sub}

Building on this trunk basis, linear test-time adaptation proceeds in three parts: weak-form Galerkin projection, variance-collapse guarding, and contraction guarantees.

(i) Weak-form Galerkin projection: holding the DeepONet trunk basis fixed reduces test-time adaptation to an $r$-dimensional weak problem. Physically, Galerkin projection~\cite{ainsworth2021galerkin} integrates the PDE by parts against smooth trunk modes $\tau_p$, avoiding noisy differentiation of spline permeability $\tilde{\mathbf{A}}$. When $\lVert \rtilde(\cdot; \allowbreak a_{\mathrm{test}}) \rVert_{L^2} \ge \tau_{\mathrm{adapt}}$, it updates branch weights without OOD solution labels or backpropagation ($\tau_{\mathrm{adapt}} = 0$ updates all fields; $\tau_{\mathrm{adapt}} > 0$ gates on ID thresholds in Algorithm~\ref{alg:pr_conformal}).

With precision scale $\sigma_{\mathrm{phys}} > 0$, spacing $h_{\mathrm{grid}}$, and prior dispersion $\mathbf{B}_\sigma := [\mathbf{b}_{\sigma,1}, \dots, \mathbf{b}_{\sigma,K_f}] \in \R^{r \times K_f}$, integrating against $\tilde{\mathbf{A}}$ forms the Galerkin stiffness and load terms
\begin{equation*}
\begin{aligned}
  (\mathbf{K}_a)_{p,q} &:= \int_\Omega \bigl(\tilde{\mathbf{A}}(x)\nabla \tau_p\bigr) \cdot \nabla \tau_q \, dx,
  \\ \mathbf{f}_g &:= \mathbf{T}^\top \mathbf{f} h_{\mathrm{grid}}^d \in \R^r,
  \quad
  \boldsymbol{\Phi}_g := \mathbf{T}^\top \boldsymbol{\Phi}^\top h_{\mathrm{grid}}^d \in \R^{r \times K_f},
\end{aligned}
\end{equation*}
for $\boldsymbol{\Phi} \in \R^{K_f \times M}$. One $r \times r$ solve updates covariance, mean weights, and dispersion weights.
\begin{equation}
\begin{aligned}
  \Sigma_{b,\mathrm{post}} &= \Bigl(\Sigma_b^{-1} + \sigma_{\mathrm{phys}}^{-2} \mathbf{K}_a\Bigr)^{-1}, \\
  \mathbf{b}_{\mathrm{post}} &= \Sigma_{b,\mathrm{post}}\Bigl(\Sigma_b^{-1}\bar{\mathbf{b}}_\mu + \sigma_{\mathrm{phys}}^{-2}\mathbf{f}_g\Bigr), \\
  \mathbf{B}_{\sigma,\mathrm{post}} &= \Sigma_{b,\mathrm{post}}\Bigl(\Sigma_b^{-1}\mathbf{B}_\sigma + \sigma_{\mathrm{phys}}^{-2}\boldsymbol{\Phi}_g\Bigr).
\end{aligned}
  \label{eq:ttbpu}
\end{equation}
Equation~\eqref{eq:ttbpu} combines the learned LLLA prior with the weak-form PDE likelihood in closed form, yielding the exact Gaussian posterior for linear diffusion ($c = 0$, Theorem~\ref{thm:ttbpu}) without OOD solution labels or backpropagation. Substituting $(\mathbf{b}_{\mathrm{post}}, \allowbreak \mathbf{B}_{\sigma,\mathrm{post}}, \allowbreak \Sigma_{b,\mathrm{post}})$ into~\eqref{eq:dual_head}--\eqref{eq:llla_var} yields $(\hat{\mu}_{\mathrm{post}}, \hat{\sigma}_{\mathrm{ale,post}})$ and $\hat{\sigma}_{\mathrm{LLLA,post}}^2(x; a_{\mathrm{test}}) := \boldsymbol{\tau}(x)^\top \Sigma_{b,\mathrm{post}}\boldsymbol{\tau}(x)$. Decoupled variants of~\eqref{eq:ttbpu} give mean-only (fixed $\Sigma_b$) and covariance-only (fixed $\hat{\mu}$) updates.

(ii) Variance-collapse guard and scale matching: to prevent joint updates from under-predicting variance on sharp jumps without OOD solution labels, let $\tilde{r}_{\Phi,\mathrm{prior}}$ denote the prior resolvent and define the aliasing-floored posterior resolvent $\tilde{r}_{\Phi,\mathrm{post}}$:
\begin{equation*}
  \tilde{r}_{\Phi,\mathrm{post}} := \bigl((\rtilde^{\mathrm{raw}})^2 + \beta_{\mathrm{alias}}^2\tilde{r}_{\Phi,\mathrm{prior}}^2\bigr)^{1/2}.
\end{equation*}
Guard~\eqref{eq:bpu_guard} monitors two dimensionless triggers at thresholds $(\tau_{\mathrm{coarse}}, \tau_{\mathrm{shrink}}) = (0.75, 0.35)$: strong coarsening discrepancy $\varrho_{\mathrm{coarse}}(a) > \tau_{\mathrm{coarse}}$ and sharp epistemic contraction $\varrho_{\mathrm{shrink}}(a) < \tau_{\mathrm{shrink}}$.
\begin{equation}
\begin{aligned}
  \varrho_{\mathrm{coarse}}(a) &:= \frac{\widehat{\delta}_a(a)}{\tilde{a}_{\min}(a)},
  \\ \varrho_{\mathrm{shrink}}(a) &:= \frac{\bigl\lVert \bigl(\hat{\sigma}_{\mathrm{LLLA,post}}^2 + \tilde{r}_{\Phi,\mathrm{post}}^2\bigr)^{1/2} \bigr\rVert_{L^2(\Omega)}}{\bigl\lVert \bigl(\hat{\sigma}_{\mathrm{LLLA,prior}}^2 + \tilde{r}_{\Phi,\mathrm{prior}}^2\bigr)^{1/2} \bigr\rVert_{L^2(\Omega)}}.
\end{aligned}
  \label{eq:bpu_guard}
\end{equation}
Whenever $\varrho_{\mathrm{coarse}}(a) > \tau_{\mathrm{coarse}}$ and $\varrho_{\mathrm{shrink}}(a) < \tau_{\mathrm{shrink}}$ hold together on either $\calD_{\mathrm{cal}}$ or $a_{\mathrm{test}}$, guard~\eqref{eq:bpu_guard} restores prior Laplace variance and floors the resolvent while keeping $(\hat{\mu}_{\mathrm{post}}, \hat{\sigma}_{\mathrm{ale,post}})$ intact:
\begin{equation*}
  \sigllla \leftarrow \hat{\sigma}_{\mathrm{LLLA,prior}},
  \qquad
  \rtilde \leftarrow \bigl(\tilde{r}_{\Phi,\mathrm{post}}^2 + \tau_{\mathrm{shrink}}^2 \tilde{r}_{\Phi,\mathrm{prior}}^2\bigr)^{1/2}.
\end{equation*}
To match calibration and test scales during guarding, scale-matched guarding freezes multiplier $\kappa_{\mathrm{guard}} \in (0, 1]$ solely on $\calD_{\mathrm{tune}}$ ($\Delta_{\mathrm{tune}} = 0$),
\begin{equation*}
  \kappa_{\mathrm{guard}} := \min\left(1,\, \frac{\Quantile_{1-\alpha}(S_{\mathrm{tune,prior}})}{\Quantile_{1-\alpha}(S_{\mathrm{tune,post}})}\right),
\end{equation*}
and scales the total uncertainty denominator $\sigtot$ (Section~\ref{sec:conformal}) by $\kappa_{\mathrm{guard}}$ on triggered fields.

(iii) Monotone contraction guarantee: on linear diffusion, Theorem~\ref{thm:ttbpu} guarantees pointwise posterior covariance contraction and monotonic Dirichlet energy reduction.

\begin{theorem}[Monotone Variance and Dirichlet Energy Contraction under Linear Weak-Form BPU]
\label{thm:ttbpu}
Consider the linear diffusion setting ($c = 0$) with $\sigma_{\mathrm{phys}} > 0$, positive definite prior $\Sigma_b \succ 0$, and symmetric positive semidefinite stiffness $\mathbf{K}_a \succeq 0$, and define the physical weak-form Dirichlet energy $\mathcal{E}_a(\mathbf{b}) := \frac{1}{2}\mathbf{b}^\top \mathbf{K}_a \mathbf{b} - \mathbf{b}^\top \mathbf{f}_g$. Then the label-free update~\eqref{eq:ttbpu} satisfies two properties.

\textup{(i)} Posterior covariance shrinks along every weight direction ($\Sigma_{b,\mathrm{post}} \preceq \Sigma_b$ in matrix Loewner order), guaranteeing $\hat{\sigma}_{\mathrm{LLLA,post}}^2(x; a_{\mathrm{test}}) \le \sigllla^2(x; a_{\mathrm{test}})$ everywhere.

\textup{(ii)} The posterior weight vector $\mathbf{b}_{\mathrm{post}}$ uniquely minimizes the quadratic objective
\begin{equation*}
  J(\mathbf{b}) = \sigma_{\mathrm{phys}}^{-2}\mathcal{E}_a(\mathbf{b}) + \frac{1}{2}(\mathbf{b} - \bar{\mathbf{b}}_\mu)^\top \Sigma_b^{-1}(\mathbf{b} - \bar{\mathbf{b}}_\mu),
\end{equation*}
guaranteeing physical Dirichlet energy contraction
\begin{equation}
  \mathcal{E}_a(\mathbf{b}_{\mathrm{post}}) \le \mathcal{E}_a(\bar{\mathbf{b}}_\mu) - \frac{\sigma_{\mathrm{phys}}^2}{2}\lVert \mathbf{b}_{\mathrm{post}} - \bar{\mathbf{b}}_\mu \rVert_{\Sigma_b^{-1}}^2 \le \mathcal{E}_a(\bar{\mathbf{b}}_\mu),
  \label{eq:lin_contr}
\end{equation}
where $\lVert \mathbf{v} \rVert_{\Sigma_b^{-1}}^2 := \mathbf{v}^\top \Sigma_b^{-1}\mathbf{v}$.
\end{theorem}

\begin{proof}[Proof sketch]
Adding the stiffness matrix $\sigma_{\mathrm{phys}}^{-2}\mathbf{K}_a \succeq 0$ strictly increases precision $\Sigma_b^{-1}$, which contracts posterior covariance along every direction. First-order optimality yields a unique minimizer of $J(\mathbf{b})$, so physical Dirichlet energy never increases at $\mathbf{b}_{\mathrm{post}}$, proving~\eqref{eq:lin_contr} (Appendix~S1.2).
\end{proof}

\subsection{Reference-Anchored Nonlinear Galerkin Update}

While Theorem~\ref{thm:ttbpu} resolves linear diffusion in a single solve, cubic reactions ($c u^3$) make stiffness solution-dependent. We structure nonlinear adaptation in three parts.

(i) Regularized nonlinear energy: for any spatial variance $s^2(x) \ge 0$ and state $u_{\mathbf{b}} := \mathbf{T}\mathbf{b}$, define the regularized nonlinear objective $J_{\mathrm{nl}}$ and physical energy $\mathcal{E}_{a,c}$:
\begin{equation}
\begin{aligned}
  J_{\mathrm{nl}}(\mathbf{b}; s^2) &:= \sigma_{\mathrm{phys}}^{-2}\mathcal{E}_{a,c}(\mathbf{b}; s^2) + \frac{1}{2}(\mathbf{b} - \bar{\mathbf{b}}_\mu)^\top \Sigma_b^{-1}(\mathbf{b} - \bar{\mathbf{b}}_\mu), \\
  \mathcal{E}_{a,c}(\mathbf{b}; s^2) &:= \frac{1}{2}\mathbf{b}^\top \mathbf{K}_a \mathbf{b} + \sum_{m=1}^M \Bigl[\frac{c}{4}u_{\mathbf{b}}(x_m)^4 + \frac{3c}{2}s^2(x_m)u_{\mathbf{b}}(x_m)^2 - f(x_m)u_{\mathbf{b}}(x_m)\Bigr]h_{\mathrm{grid}}^d.
\end{aligned}
  \label{eq:nl_energy}
\end{equation}

(ii) Stage~1 (certainty-equivalent solve): solving a certainty-equivalent Newton problem ($s^2 = 0$) updates both mean weights and modal dispersion. Starting from $\mathbf{b}^{(1,0)} := \bar{\mathbf{b}}_\mu$, Stage~1 runs three damped Newton steps on $J_{\mathrm{nl}}(\mathbf{b}; 0)$ to reach certainty-equivalent branch weights $\mathbf{b}_{\mathrm{CE}} := \mathbf{b}^{(1,3)}$ with mean $\hat{\mu}_{\mathrm{CE}} := \mathbf{T}\mathbf{b}_{\mathrm{CE}}$. It then assembles tangent stiffness $\mathbf{K}_{a,\mathrm{CE}}$ and solves the prior-regularized modal system
\begin{equation*}
\begin{aligned}
  \mathbf{K}_{a,\mathrm{CE}} &:= \mathbf{K}_a + 3c\,\mathbf{T}^\top \mathrm{diag}(\hat{\mu}_{\mathrm{CE}}^2)\mathbf{T} h_{\mathrm{grid}}^d \in \R^{r \times r}, \\
  \mathbf{B}_{\sigma,\mathrm{post}} &= \bigl(\Sigma_b^{-1} + \sigma_{\mathrm{phys}}^{-2}\mathbf{K}_{a,\mathrm{CE}}\bigr)^{-1}\bigl(\Sigma_b^{-1}\mathbf{B}_\sigma + \sigma_{\mathrm{phys}}^{-2}\boldsymbol{\Phi}_g\bigr),
\end{aligned}
\end{equation*}
setting $s^2 := \hat{\sigma}_{\mathrm{ale,post}}^2$ and checking $\widehat{\chi}_{\mathrm{clos}}^{\mathrm{scr}}(a)$ on $(\hat{\mu}_{\mathrm{CE}}, \allowbreak \hat{\mathbf{m}}_{\mathrm{post}}, \allowbreak \hat{\sigma}_{\mathrm{ale,post}})$.

(iii) Stage~2 (reference-anchored refinement): within each stage, Armijo updates monotonically decrease the fixed-variance objective $J_{\mathrm{nl}}(\mathbf{b}; s^2)$. Switching from Stage~1 ($s^2 \equiv 0$) to Stage~2 ($s^2 = \hat{\sigma}_{\mathrm{ale,post}}^2$) adds quadratic load $3c s^2$ and shifts the energy landscape. The reference anchor~\eqref{eq:stage2_anchor} ensures without OOD solution labels that Stage~2 never starts worse than $\bar{\mathbf{b}}_\mu$:
\begin{equation}
  \mathbf{b}^{(2,0)} := \begin{cases} \mathbf{b}_{\mathrm{CE}}, & \text{if } J_{\mathrm{nl}}(\mathbf{b}_{\mathrm{CE}}; s^2) \le J_{\mathrm{nl}}(\bar{\mathbf{b}}_\mu; s^2), \\ \bar{\mathbf{b}}_\mu, & \text{otherwise} \end{cases}.
  \label{eq:stage2_anchor}
\end{equation}

On cubic reactions ($c > 0$), Corollary~\ref{cor:nl_ttbpu} separates the exact global minimizer $\mathbf{b}_{\mathrm{post}}^\star$ from the five-step iterate $\mathbf{b}_{\mathrm{post}} := \mathbf{b}^{(2,2)}$ paired with the local tangent covariance $\Sigma_{b,\mathrm{post}}^{\mathrm{nl}} := \mathbf{H}_{\mathrm{nl}}(\mathbf{b}_{\mathrm{post}}; s^2)^{-1}$.

\begin{corollary}[Finite-Step Nonlinear Galerkin BPU]
\label{cor:nl_ttbpu}
Extending Theorem~\ref{thm:ttbpu} to cubic nonlinearity $c > 0$ and any fixed spatial variance profile $s^2(x) \ge 0$ (Stage~1 fixes $s^2 \equiv 0$ from $\mathbf{b}^{(1,0)} = \bar{\mathbf{b}}_\mu$; Stage~2 fixes $s^2 = \hat{\sigma}_{\mathrm{ale,post}}^2$ after the modal solve independent of $\mathbf{b}$ using the reference-anchored initializer $\mathbf{b}^{(2,0)}$ in~\eqref{eq:stage2_anchor}), let $\mathcal{E}_{a,c}$ and $J_{\mathrm{nl}}$ be defined by~\eqref{eq:nl_energy}. Then three properties hold for every Armijo-monotone sequence $\mathbf{b}^{(t)}$ initialized at any $\mathbf{b}^{(0)}$ obeying $J_{\mathrm{nl}}(\mathbf{b}^{(0)}; s^2) \le J_{\mathrm{nl}}(\bar{\mathbf{b}}_\mu; s^2)$.

\textup{(i)} The objective $J_{\mathrm{nl}}$ is strictly convex on $\R^r$ with unique global minimizer $\mathbf{b}_{\mathrm{post}}^\star$ and Hessian
\begin{equation*}
  \mathbf{H}_{\mathrm{nl}}(\mathbf{b}; s^2) = \Sigma_b^{-1} + \sigma_{\mathrm{phys}}^{-2}\bigl(\mathbf{K}_a + 3c\,\mathbf{T}^\top \mathrm{diag}(u_{\mathbf{b}}^2 + s^2)\mathbf{T}h_{\mathrm{grid}}^d\bigr) \succeq \Sigma_b^{-1} \succ 0.
\end{equation*}

\textup{(ii)} At every finite iterate $\mathbf{b}^{(t)} \in \R^r$, without requiring convergence to $\mathbf{b}_{\mathrm{post}}^\star$, local tangent covariance $\Sigma_{b,\mathrm{post}}^{\mathrm{nl}}(\mathbf{b}^{(t)}) := \mathbf{H}_{\mathrm{nl}}(\mathbf{b}^{(t)}; s^2)^{-1}$ contracts pointwise in Loewner order ($\Sigma_{b,\mathrm{post}}^{\mathrm{nl}}(\mathbf{b}^{(t)}) \preceq \Sigma_b$).

\textup{(iii)} Within each fixed-$s^2$ stage, every Armijo-monotone iterate satisfies $J_{\mathrm{nl}}(\mathbf{b}^{(t)}; s^2) \allowbreak \le J_{\mathrm{nl}}(\mathbf{b}^{(0)}; s^2) \allowbreak \le J_{\mathrm{nl}}(\bar{\mathbf{b}}_\mu; s^2)$ and yields non-increasing physical energy relative to $\bar{\mathbf{b}}_\mu$ (strictly decreasing when $\mathbf{b}^{(t)} \neq \bar{\mathbf{b}}_\mu$):
\begin{equation}
  \mathcal{E}_{a,c}(\mathbf{b}^{(t)}; s^2) \le \mathcal{E}_{a,c}(\bar{\mathbf{b}}_\mu; s^2) - \frac{\sigma_{\mathrm{phys}}^2}{2}\lVert \mathbf{b}^{(t)} - \bar{\mathbf{b}}_\mu \rVert_{\Sigma_b^{-1}}^2.
  \label{eq:nl_contr}
\end{equation}
\end{corollary}

\begin{proof}[Proof sketch]
Because $3c(u_{\mathbf{b}}^2 + s^2) \ge 0$ holds pointwise for all $\mathbf{b} \in \R^r$ and $c > 0$, Hessian domination $\mathbf{H}_{\mathrm{nl}}(\mathbf{b}; s^2) \succeq \Sigma_b^{-1}$ contracts tangent covariance at every finite iterate. Anchoring Stage~2 initialization by~\eqref{eq:stage2_anchor} maintains $J_{\mathrm{nl}}(\mathbf{b}^{(2,0)}; s^2) \le J_{\mathrm{nl}}(\bar{\mathbf{b}}_\mu; s^2)$ across the variance update, so Armijo monotonicity preserves~\eqref{eq:nl_contr} throughout (Appendix~S1.2).
\end{proof}

In practice, the solver runs three Stage-1 and two Stage-2 Newton steps with Stage-2 anchor~\eqref{eq:stage2_anchor} and Armijo backtracking ($\eta \leftarrow \eta/2$) whenever sufficient decrease fails:
\begin{equation*}
  J_{\mathrm{nl}}(\mathbf{b} + \eta\mathbf{p}; s^2) > J_{\mathrm{nl}}(\mathbf{b}; s^2) + 10^{-4}\eta\langle \nabla J_{\mathrm{nl}}, \mathbf{p} \rangle.
\end{equation*}
If no accepted step is found within the backtracking budget, the iterate remains unchanged ($\eta = 0$), preserving~\eqref{eq:nl_contr} at every step. On our 1D and 2D cubic benchmarks, the line search descends monotonically without backtracking (Section~\ref{sec:ablations}); stiff-regime step-size tests appear in Appendix~S2.

\begin{remark}[Symmetric Calibration Operator Protocol]
\label{rem:sym_cal}
Each selected deterministic adaptation operator $\calT_{\mathrm{adapt}}$ (PR-SR, Mean-BPU, Joint-BPU, or Guarded-BPU~\eqref{eq:bpu_guard}) is applied symmetrically to $\calD_{\mathrm{cal}}$ and $a_{\mathrm{test}}$, whereas PR leaves the prior unchanged. Freezing $\tau_{\mathrm{adapt}} \ge 0$ and $(\tau_{\mathrm{coarse}}, \tau_{\mathrm{shrink}}) = (0.75, 0.35)$ on $\calD_{\mathrm{tune}}$ preserves split calibration and shift scoring.
\end{remark}

\section{Physics-Residual Conformal Prediction under Shift}
\label{sec:conformal}

Having assembled the separated uncertainty scales and physics-based updates, we next embed them inside a distribution-free conformal calibration framework that avoids fixed-scale coverage ceilings and preserves finite prediction bands under shift.

\subsection{Finite-Quantile Ceiling of Data-Driven Conformal Prediction}

Moment supervision, branch LLLA, and Galerkin updating yield separated uncertainty scales $(\sigale, \sigllla, \rtilde)$, yet raw spread estimates still lack finite-sample coverage guarantees. Standard conformal wrappers normalize calibration errors by training-fitted denominators, so any finite quantile is capped by the largest observed ID score $q_{\max}$. Proposition~\ref{prop:ceiling} formalizes why such fixed-scale denominators suffer a hard coverage ceiling once OOD errors surpass ID magnitudes.

\begin{proposition}[Finite-Quantile Ceiling of Data-Driven Conformal Operators]
\label{prop:ceiling}
Fix any spatial level $\gamma \in [0, 1)$, and consider any functional nonconformity score $S_{\mathrm{DD}}^{(\gamma)}(a, u) := \Quantile_{1-\gamma,\mu_\Omega}\bigl(|u(\cdot) - \hat{\mu}(\cdot; a)| / \hat{\sigma}_{\mathrm{DD}}(\cdot; a)\bigr)$ (reducing to the spatial supremum at $\gamma = 0$). Assume the strictly positive data-driven spread obeys $\hat{\sigma}_{\mathrm{DD}}(x; a_{\mathrm{test}}) \le M_\sigma < \infty$ almost everywhere on $\Omega$ with finite calibration maximum $q_{\max} := \max_{1 \le i \le n} S_{\mathrm{DD}}^{(\gamma)}(a_i, u_i) < \infty$. Conditional on $\calD_{\mathrm{cal}}$, any split or weighted conformal method producing finite intervals satisfies $\hat{q}_{1-\alpha}(a_{\mathrm{test}}) \le q_{\max}$. Consequently, if the target quantile exceedance satisfies
\begin{equation*}
  \Prob_{(a_{\mathrm{test}}, u_{\mathrm{test}})}\Bigl(\Quantile_{1-\gamma,\mu_\Omega}\bigl(|u_{\mathrm{test}}(\cdot) - \hat{\mu}(\cdot; a_{\mathrm{test}})|\bigr) > q_{\max} M_\sigma \,\Big|\, \calD_{\mathrm{cal}}\Bigr) \ge \delta_{\mathrm{OOD}} > \alpha,
\end{equation*}
then conditional $(1-\gamma)$-domain target coverage $\Prob\bigl(\mu_\Omega(\{u_{\mathrm{test}} \in \calC_{1-\alpha}(a_{\mathrm{test}})\}) \ge 1 - \gamma \mid \calD_{\mathrm{cal}}\bigr)$ falls short of $1 - \alpha$ by at least $\delta_{\mathrm{OOD}} - \alpha > 0$.
\end{proposition}

\begin{proof}[Proof sketch]
Any finite cutoff obeys $\hat{q}_{1-\alpha}(a_{\mathrm{test}}) \le q_{\max}$. Under $0 < \hat{\sigma}_{\mathrm{DD}}(\cdot; a_{\mathrm{test}}) \le M_\sigma$, quantile monotonicity gives $\Quantile_{1-\gamma,\mu_\Omega}(|u_{\mathrm{test}} - \hat{\mu}| / \hat{\sigma}_{\mathrm{DD}}) \ge \Quantile_{1-\gamma,\mu_\Omega}(|u_{\mathrm{test}} - \hat{\mu}|) / M_\sigma > q_{\max}$ on the exceedance event, thereby capping $(1-\gamma)$-domain coverage below $1-\alpha$ by $\delta_{\mathrm{OOD}} - \alpha$ (Appendix~S1.3).
\end{proof}

Proposition~\ref{prop:ceiling} clarifies why fixed-scale conformal wrappers lose coverage once distribution shift amplifies surrogate bias. Even with oracle covariate reweighting, if ID errors remain below twice a heuristic spread, calibrated bands remain capped at that multiple when OOD errors grow sixfold. Overcoming this ceiling without OOD solution labels requires a test-time denominator that expands smoothly with physical PDE mismatch.

\subsection{Physics-Residual Uncertainty Scale and Disjoint Tuning}

\begin{figure}[t]
  \centering
  \includegraphics[width=\textwidth]{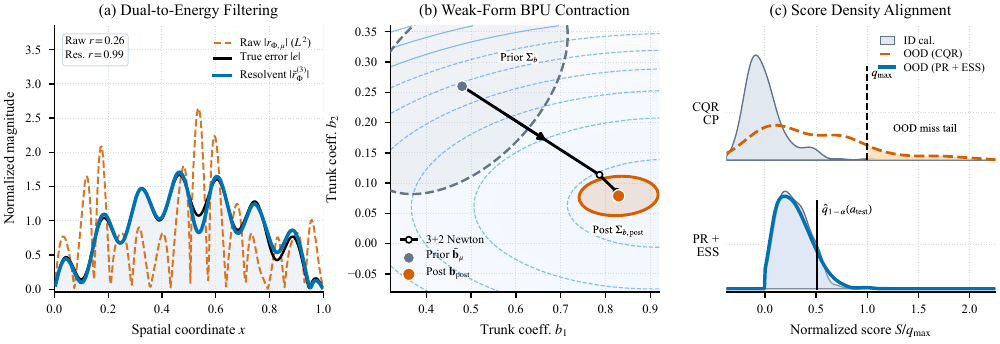}
  \caption{Mechanisms stabilizing OOD bands. (a) Three-step DST resolvents damp $k^2$ amplification (Theorem~\ref{thm:elliptic_equiv}). (b) Five-step Newton BPU contracts covariance (Theorem~\ref{thm:ttbpu}, Corollary~\ref{cor:nl_ttbpu}). (c) Normalized scores and ESS weights align shifted densities (Theorem~\ref{thm:coverage}).}
  \label{fig:mechanism}
\end{figure}

To overcome the ID ceiling of Proposition~\ref{prop:ceiling} without OOD solution labels, we build a physics-adaptive nonconformity score and tune its weights in three steps (Figure~\ref{fig:mechanism} and Algorithm~\ref{alg:pr_conformal}).

(i) Physics-residual denominator: because $\rtilde(x; a)$ can cross zero at interior nodes where error is nonzero, we add a boundary-weighted Sobolev term $\tilde{r}_{\mathrm{Sob}}^2(x; a)$ that vanishes on $\partial\Omega$ while eliminating interior nodal zeros:
\begin{equation*}
  \tilde{r}_{\mathrm{Sob}}^2(x; a) := \rtilde^2(x; a) + c_H \psi_{\partial\Omega}(x)\lVert \rtilde(\cdot; a) \rVert_{H^1_0(\Omega)}^2.
\end{equation*}
Combining~\eqref{eq:dual_head} with novelty $\sigllla$~\eqref{eq:llla_var}, Sobolev term $\tilde{r}_{\mathrm{Sob}}$, and modal term $2\tilde{r}_{\Phi,\sigma}^2$~\eqref{eq:r_sigma} gives the denominator (constants in Appendix~S2):
\begin{equation}
  \sigtot(x, t; a) = \Bigl(\sigale^2(x, t; a) + \gamma_1 \sigllla^2(x, t; a) + \gamma_2 \tilde{r}_{\mathrm{Sob}}^2(x, t; a) + 2\tilde{r}_{\Phi,\sigma}^2(x, t; a) + \varepsilon_0^2\Bigr)^{1/2}.
  \label{eq:stotal}
\end{equation}
Here a small constant $\varepsilon_0 > 0$ avoids zero denominators, and $\sigepi := (\sigtot^2 - \sigale^2)^{1/2}$ aggregates epistemic uncertainty.

(ii) Functional $95\%$ score and grid convergence: in 2D, finite gradient energy does not rule out isolated spikes that would inflate a worst-point ($L^\infty$) score globally. Instead, we score over $1-\gamma = 95\%$ of $\Omega$ ($\gamma = 0.05$) using the uniform space--time quantile and the Markov--Poincar\'e bound ($d \ge 1$):
\begin{equation*}
\begin{aligned}
  \Quantile_{1-\gamma, \mu_\Omega}(Z) &:= \inf\{q \in \R : \mu_\Omega(\{Z \le q\}) \ge 1 - \gamma\}, \\
  \Quantile_{1-\gamma,\mu_\Omega}(|v|) &\le C_P(\Omega)(|\Omega|\gamma)^{-1/2}\lVert v \rVert_{H^1_0(\Omega)}.
\end{aligned}
\end{equation*}
Because this bound keeps the spatial percentile finite for any $d \ge 1$, it yields the well-defined functional conformal score~\cite{diquigiovanni2022jmva,diquigiovanni2025sinica}:
\begin{equation}
\begin{aligned}
  S_i^{(\gamma)} &:= \Quantile_{1-\gamma, \, \mu_\Omega} \Bigl( \frac{|u_i(x,t) - \hat{\mu}(x,t; a_i)|}{\sigtot(x,t; a_i)} \Bigr), \\
  S_{i,M}^{(\gamma)} &:= \Quantile_{1-\gamma, \, \mu_M} \Bigl( \frac{|u_i(x,t) - \hat{\mu}(x,t; a_i)|}{\sigtot(x,t; a_i)} \Bigr),
\end{aligned}
  \label{eq:func_score}
\end{equation}
where $\mu_M := M^{-1}\sum_{m=1}^M \delta_{x_m}$ is the empirical grid measure used at deployment. Intuitively, both scores act as dimensionless safety multipliers reducing to worst-point control at $\gamma = 0$. On an $M$-node grid, $S_{\mathrm{test},M}^{(\gamma)} \le \hat{q}_{1-\alpha}(a_{\mathrm{test}})$ is equivalent to covering $\ge 1-\gamma = 95\%$ of grid nodes, matching empirical coverage~\eqref{eq:emp_cov}. Deployed calibration evaluates $S_{i,M}^{(\gamma)}$, so finite-sample guarantees hold directly for $\mu_M$, while Lemma~\ref{lem:mesh_conv} gives the asymptotic limit $S_{i,M}^{(\gamma)} \to S_i^{(\gamma)}$ as $M \to \infty$ rather than a finite-$M$ continuum bound. In our implementation, empirical $(1-\gamma)$-quantiles are computed via linear interpolation, which is conservative at $M=400$ ($\ge s_{(380)}$) and within one grid rank $M^{-1}$ for $M \in \{48, 128\}$, whereas step-function quantile inversion matches~\eqref{eq:func_score} exactly (Appendix~S2.1).

\begin{lemma}[Continuum Score Convergence]
\label{lem:mesh_conv}
Suppose $u_i$ along with $\hat{\mu}(\cdot; a_i)$ and $\sigtot(\cdot; a_i)$ belong to $C^0(\overline{\Omega})$ with $\sigtot \ge \varepsilon_0 > 0$, and let $S_{i,M}^{(\gamma)}$ denote the discrete score~\eqref{eq:func_score} evaluated on a uniform $M$-point grid. Then $S_{i,M}^{(\gamma)} \to S_i^{(\gamma)}$ as $M \to \infty$ whenever $1 - \gamma$ is a continuity point of the spatial quantile map $p \mapsto \Quantile_{p,\mu_\Omega}(|u_i - \hat{\mu}(\cdot; a_i)| / \sigtot(\cdot; a_i))$.
\end{lemma}

\begin{proof}[Proof sketch]
Because continuous normalized fields on compact $\overline{\Omega}$ turn uniform grid averages into weak limits of Lebesgue measure, law pushforwards inherit convergence for bounded continuous functionals. Empirical $95\%$ percentiles over $M$ nodes therefore converge to the continuum quantile at continuity points of $p \mapsto \Quantile_{p,\mu_\Omega}$ (Appendix~S1.3).
\end{proof}

\begin{algorithm}[t]
\caption{PR-Conformal-DeepONet: Disjoint Tuning, Symmetric Calibration, and Label-Free Inference.}
\label{alg:pr_conformal}
{\sloppy
\begin{algorithmic}[1]
\Require Trained $(\hat{\mu}, \sigale)$, LLLA $\Sigma_b$, resolvent $\calL_0^{-1}$, disjoint splits $(\calD_{\mathrm{tune}}, \calD_{\mathrm{cal}})$, target $(\alpha, \gamma)$, ESS floor $n_{\min}$, mode $\in \{\mathrm{PR}, \mathrm{PR\text{-}SR}, \mathrm{Mean\text{-}BPU}, \mathrm{Joint\text{-}BPU}, \mathrm{Guarded\text{-}BPU}\}$, aliasing floor $\beta_{\mathrm{alias}}$, guard $(\tau_{\mathrm{coarse}}, \tau_{\mathrm{shrink}})$, threshold $\tau_{\mathrm{adapt}} \ge 0$.
\Ensure Calibrated prediction band $\calC_{1-\alpha}(x, t; a_{\mathrm{test}})$~\eqref{eq:band} with separated scales $(\sigale, \sigepi)$.
\Function{Adapt}{$X^{\mathrm{obs}}$} \Comment{Shared operator on $X^{\mathrm{obs}} := (a_{\mathrm{sens}}, \sigma_{\mathrm{noise}}, f, \{\phi_k\}, \mathcal{O})$}
  \State Reconstruct $\tilde{\mathbf{A}}$ from $a_{\mathrm{sens}}$ in $X^{\mathrm{obs}}$ and evaluate prior $(\hat{\mu}, \sigale, \sigllla, \tilde{r}_{\Phi,\mathrm{prior}})$.
  \If{mode is $\mathrm{PR}$}
    \State Keep prior $(\hat{\mu}, \sigale, \sigllla, \tilde{r}_{\Phi,\mathrm{prior}})$ without SR or BPU.
  \ElsIf{mode is $\mathrm{PR\text{-}SR}$}
    \State Apply $J_{\mathrm{SR}}=3$ DST defect steps (plus closure~\eqref{eq:nl_closure} if $c>0$ and $\widehat{\chi}_{\mathrm{clos}}^{\mathrm{scr}}(a) < 1$~\eqref{eq:chi_scr}).
  \ElsIf{$\lVert \tilde{r}_{\Phi,\mathrm{prior}}(a) \rVert_{L^2} \ge \tau_{\mathrm{adapt}}$}
    \State Solve Stage-1 BPU~\eqref{eq:ttbpu} (add Stage-2~\eqref{eq:stage2_anchor} if $c>0$ and $\widehat{\chi}_{\mathrm{clos}}^{\mathrm{scr}}(a) < 1$); update $(\hat{\mu}, \sigale)$ and floor $\tilde{r}_{\Phi,\mathrm{post}}$ by $\beta_{\mathrm{alias}}\tilde{r}_{\Phi,\mathrm{prior}}$.
    \State Update $\Sigma_b \leftarrow \Sigma_{b,\mathrm{post}}$ for $\mathrm{Joint\text{-}BPU}$ / $\mathrm{Guarded\text{-}BPU}$; if $\mathrm{Guarded\text{-}BPU}$ and $(\varrho_{\mathrm{coarse}} > \tau_{\mathrm{coarse}}) \land (\varrho_{\mathrm{shrink}} < \tau_{\mathrm{shrink}})$, apply guard~\eqref{eq:bpu_guard}.
  \EndIf
  \State \Return adapted physical fields $(\hat{\mu}, \sigale, \sigllla, \rtilde)$.
\EndFunction
\State \textbf{Stage 1 (Disjoint tuning on $\calD_{\mathrm{tune}}$):} Determine $\tau_{\mathrm{adapt}} \ge 0$ on $\calD_{\mathrm{tune}}$ ($0$ for ungated adaptation), run \Call{Adapt}{$X^{\mathrm{obs}}$} on $\calD_{\mathrm{tune}}$, tune $(\hat{\gamma}_1, \hat{\gamma}_2, \hat{h})$ via~\eqref{eq:tune_obj}, and freeze feature scales and guard constants ($\Delta_{\mathrm{tune}} = 0$).
\State \textbf{Stage 2 (Symmetric calibration on $\calD_{\mathrm{cal}}$):} For each $(a_i, u_i) \in \calD_{\mathrm{cal}}$, run \Call{Adapt}{$X^{\mathrm{obs}}_i$}, evaluate $\sigtot$~\eqref{eq:stotal}, and store functional grid score $S_{i,M}^{(\gamma)}$~\eqref{eq:func_score} and feature $\boldsymbol{\xi}_i$.
\State \textbf{Stage 3 (Label-free test inference on $X^{\mathrm{obs}}_{\mathrm{test}}$):} Run \Call{Adapt}{$X^{\mathrm{obs}}_{\mathrm{test}}$} (zero OOD labels) to obtain $\sigtot$ and $\boldsymbol{\xi}_{\mathrm{test}}$; compute weights~\eqref{eq:kernel_weights}, bisect $\lambda^\star$ in~\eqref{eq:ess_weights} for effective mass $m_{\mathrm{eff}} \ge n_{\min}$, evaluate $\hat{q}_{1-\alpha}(a_{\mathrm{test}})$, and \Return $\calC_{1-\alpha}(x, t; a_{\mathrm{test}})$~\eqref{eq:band} with $(\sigale, \sigepi)$.
\end{algorithmic}
}
\end{algorithm}

(iii) Disjoint hyperparameter tuning: tuning weights on calibration data implicitly overfits cutoffs, so $(\gamma_1, \gamma_2, h)$ are selected solely on disjoint $\calD_{\mathrm{tune}}$ ($\calD_{\mathrm{tune}} \cap \calD_{\mathrm{cal}} = \emptyset$). To emulate roughness shift without OOD solution labels, we hold out the roughest $25\%$ of $\calD_{\mathrm{tune}}$ ($\calD_{\mathrm{tune,val}}$, defined by $\ell < q_{0.25}$) and optimize score-scale parameters on the smoother $75\%$. Conformal quantiles are subsequently computed exclusively from the independent calibration set $\calD_{\mathrm{cal}}$. When $\ell$ is unknown on empirical data, holding out the top $25\%$ of label-free sensor log-permeability tail energy ($q_{0.75}$) matches this split with zero OOD leakage (Section~\ref{sec:stress_suite}).

A grid search over $\Lambda$ (Appendix~S2) then selects the parameters minimizing the Winkler score $\widehat{\mathrm{Wink}}_\alpha$ (which penalizes both interval width and missed targets) plus any coverage shortfall below $1 - \alpha - \tau_{\mathrm{tol}}$.
\begin{equation}
  (\hat{\gamma}_1, \hat{\gamma}_2, \hat{h}) = \argmin_{(\gamma_1,\gamma_2,h) \in \Lambda} \Bigl[ \widehat{\mathrm{Wink}}_\alpha(\calD_{\mathrm{tune,val}}) + \lambda_{\mathrm{cov}} \max\bigl(0,\, 1 - \alpha - \tau_{\mathrm{tol}} - \widehat{\mathrm{Cov}}_\gamma(\calD_{\mathrm{tune,val}})\bigr) \Bigr].
  \label{eq:tune_obj}
\end{equation}
Under the symmetric adaptation protocol of Remark~\ref{rem:sym_cal}, all tuned weights, normalizers, and $\tau_{\mathrm{adapt}}$ freeze before evaluating $\calD_{\mathrm{cal}}$, giving zero tuning slack ($\Delta_{\mathrm{tune}} = 0$).

\subsection{Regime-Similarity Weights and Finite-Width Bands}

Once scores and scales are frozen, calibrating under a disjoint test regime ($\supp(\calP_{\mathrm{tgt}}) \cap \supp(\calP_{\mathrm{src}}) = \emptyset$ in Definition~\ref{def:shift}) can cause density ratios to degenerate and narrow kernels to concentrate on a single calibration sample. Whenever one test weight exceeds $\alpha$, split conformal prediction outputs an infinite band. We prevent this degeneracy in three steps (floor constants in Appendix~S2).

(i) Label-free regime summary and similarity kernel: to upweight calibration fields in a similar error regime, we evaluate similarity features $\boldsymbol{\xi}(X^{\mathrm{obs}})$ (written $\boldsymbol{\xi}(a)$ for brevity) strictly from observable inputs $X^{\mathrm{obs}} := (a_{\mathrm{sens}}, \sigma_{\mathrm{noise}}, f, \{\phi_k\}, \mathcal{O})$. Using sensor-reconstructed fields $\rtilde = \calL_0^{-1}(\calL_{\tilde{\mathbf{A}}}\hat{\mu} - f)$, log noise-ratio $\eta(a)$ ($\varepsilon_\eta = 10^{-8}$) compares smoothed PDE error to physical scatter, while $r(a) := \log \max(\lVert \rtilde(a) \rVert_{H^1_0(\Omega)}, \varepsilon_r)$ tracks overall PDE mismatch. All similarity features are evaluated from sensor-reconstructed physical fields and model-predicted quantities; the true OOD permeability field is never used to construct calibration weights. Together with the sensor latent code $\mathbf{z}(a) := \boldsymbol{\phi}(a) \in \R^{d_r}$ ($d_r := \dim(\boldsymbol{\phi}(a))$), standardization by $\calD_{\mathrm{tune}}$ scales $(\sigma_\eta, \sigma_r, \sigma_z)$ yields
\begin{equation*}
  \eta(a) := \log\left(\frac{\lVert \rtilde(a) \rVert_{L^2(\Omega)} + \varepsilon_\eta}{\lVert \sigale(a) \rVert_{L^2(\Omega)} + \varepsilon_\eta}\right),
  \qquad
  \boldsymbol{\xi}(a) := \Bigl(\sqrt{1.8}\hat{\eta}(a),\, \sqrt{0.4}\hat{r}(a),\, \sqrt{0.3/d_r}\hat{\mathbf{z}}(a)^\top\Bigr)^\top \in \R^{d_r+2},
\end{equation*}
giving distance $d_\xi(a, a') := \lVert \boldsymbol{\xi}(a) - \boldsymbol{\xi}(a') \rVert_2$ and similarity weights
\begin{equation}
  w_i^{\mathrm{raw}}(a_{\mathrm{test}}) = \exp\Bigl(-\frac{1}{2\hat{h}^2}\lVert \boldsymbol{\xi}(a_i) - \boldsymbol{\xi}(a_{\mathrm{test}}) \rVert_2^2\Bigr).
  \label{eq:kernel_weights}
\end{equation}

(ii) Supremum-mass ESS floor: with normalized kernel weights $\bar{w}_i^{\mathrm{raw}} = w_i^{\mathrm{raw}} / \sum_j w_j^{\mathrm{raw}}$, we mix toward uniform calibration weights via the smallest $\lambda^\star \in [0, 1]$ that controls the worst-case single-point weight:
\begin{equation}
\begin{aligned}
  w_i^{(\lambda^\star)} &= (1 - \lambda^\star)\bar{w}_i^{\mathrm{raw}} + \frac{\lambda^\star}{n},
  \qquad
  w_i^{\mathrm{cal}} = \frac{w_i^{(\lambda^\star)}}{\max_j w_j^{(\lambda^\star)}}, \\
  \tilde{w}_i &= \frac{w_i^{\mathrm{cal}}}{m_{\mathrm{eff}} + 1},
  \qquad
  \tilde{w}_{\mathrm{test}} = \frac{1}{m_{\mathrm{eff}} + 1}.
\end{aligned}
  \label{eq:ess_weights}
\end{equation}
Fast bisection finds the smallest $\lambda^\star$ enforcing the supremum-inverse mass floor $m_{\mathrm{eff}}(w^{(\lambda^\star)}) \ge n_{\min}$ for any split $n \ge n_{\min} > \alpha^{-1} - 1$. Because $\sum_i w_i^2 \le (\max_j w_j)\sum_i w_i = \max_j w_j$, this floor guarantees $\tilde{w}_{\mathrm{test}} = (m_{\mathrm{eff}} + 1)^{-1} < \alpha$ ($n_{\min} = 115$ at $\alpha = 0.10$) and strictly lower-bounds Kish's effective sample size:
\begin{equation*}
  m_{\mathrm{eff}}\bigl(w^{(\lambda^\star)}\bigr) := \bigl(\max_j w_j^{(\lambda^\star)}\bigr)^{-1} \ge n_{\min},
  \qquad
  \mathrm{ESS}_{\mathrm{Kish}}(w) := \Bigl(\sum_{i=1}^n w_i^2\Bigr)^{-1} \ge m_{\mathrm{eff}}(w),
\end{equation*}
ensuring finite weighted quantiles across arbitrary shifts.

(iii) Finite-width prediction band: fix $\mu_{\mathrm{sp}} \in \{\mu_M, \mu_\Omega\}$ with score $S_{i,\mathrm{sp}}^{(\gamma)}$ (evaluating $\mu_{\mathrm{sp}} = \mu_M$ on deployed grids). Scaling $\sigtot$ by the weighted quantile gives the prediction interval:
\begin{equation}
  \calC_{1-\alpha}(x, t; a_{\mathrm{test}}) = \hat{\mu}(x, t; a_{\mathrm{test}}) \pm \hat{q}_{1-\alpha}(a_{\mathrm{test}}) \, \sigtot(x, t; a_{\mathrm{test}}).
  \label{eq:band}
\end{equation}
Here the weighted $(1-\alpha)$-quantile of calibration scores is
\begin{equation*}
  \hat{q}_{1-\alpha}(a_{\mathrm{test}}) = \Quantile_{1-\alpha}\biggl(\sum_{i=1}^n \tilde{w}_i \delta_{S_{i,\mathrm{sp}}^{(\gamma)}} + \tilde{w}_{\mathrm{test}} \delta_{+\infty}\biggr).
\end{equation*}
The point mass $\tilde{w}_{\mathrm{test}}$ at $+\infty$ accounts for the unknown test score, and sorting $S_{(1),\mathrm{sp}}^{(\gamma)} \le \dots \le S_{(n),\mathrm{sp}}^{(\gamma)}$ selects the smallest entry whose cumulative weight reaches $1 - \alpha$. Because $\tilde{w}_{\mathrm{test}} < \alpha$, the quantile $\hat{q}_{1-\alpha}$ remains finite, while $\sigtot(x, t; a_{\mathrm{test}})$ contracts the bands at Dirichlet boundaries and widens them where physical noise or PDE error is large.

\subsection{Normalized Error Decomposition and Score-Drift Coupling}

We derive our shift coverage bound in three steps: splitting the normalized score into physical noise and bias ratios~\eqref{eq:pivotal_field}, linking observable input features to score drift (Proposition~\ref{prop:score_drift}), and converting drift into coverage guarantees (Theorem~\ref{thm:coverage}). All regularity constants enter only the analytical shift bound rather than test-time interval construction.

(i) Normalized error decomposition and bias stability: define standardized physical noise $Z_a(x)$, noise fraction $\vartheta_{\mathrm{ale}}(x; a)$, and normalized bias $b(x; a)$ (dropping $t$ when clear):
\begin{equation*}
  Z_a(x) := \frac{u(x; a, \omega) - \mu(x; a)}{\sigma_{\mathrm{ale}}^{\mathrm{true}}(x; a)},
  \qquad
  \vartheta_{\mathrm{ale}}(x; a) := \frac{\sigma_{\mathrm{ale}}^{\mathrm{true}}(x; a)}{\sigtot(x; a)},
  \qquad
  b(x; a) := \frac{\mu(x; a) - \hat{\mu}(x; a)}{\sigtot(x; a)}.
\end{equation*}
Expanding~\eqref{eq:func_score} yields three components:
\begin{equation}
  W_a(x; \omega) := \frac{|u(x; a, \omega) - \hat{\mu}(x; a)|}{\sigtot(x; a)} = \bigl|\vartheta_{\mathrm{ale}}(x; a)\, Z_a(x; \omega) + b(x; a)\bigr|.
  \label{eq:pivotal_field}
\end{equation}
\begin{proposition}[Explicit-Constant Normalized-Bias Stability Across Deployment Modes]
\label{prop:bias_bound}
Fix $\hat{\gamma}_2 > 0$ and $c_H > 0$, active guard multiplier $\kappa_{\mathrm{eff}}(a) \in \{\kappa_{\mathrm{guard}}, 1\}$, and raw posterior resolvent $\rtilde^{\mathrm{raw}}(\cdot; a) := \tilde{r}_{\Phi,\tilde{\mathbf{A}}}^{(K)}(\hat{\mu}; a)$. Define the ratio $\rho_{H^1}(a) := \lVert \rtilde^{\mathrm{raw}}(\cdot; a) \rVert_{H^1_0(\Omega)} / \lVert \rtilde(\cdot; a) \rVert_{H^1_0(\Omega)}$ inside~\eqref{eq:stotal} ($0/0 := 0$), which equals one for nonzero PR/PR-SR or unfloored residuals. Across all five deployment configurations (PR no-update baseline with $\kappa_{\mathrm{eff}}=1, \rho_{H^1}=1$, alongside the four adaptation modes PR-SR, Mean-BPU, Joint-BPU, and Guarded-BPU), normalized bias obeys two bounds free of $(C_{\mathrm{prof}}, R_{\max}, L_{\mathrm{LLLA}})$ and roughness $\ell_{\mathrm{OOD}}^{-2}$.

\textup{(i)} On $\Omega = (0, 1)$ with $\psi_{\partial\Omega}(x) = x(1-x)$, linear observability ($c = 0$ and $\tilde{\mathbf{A}} = \mathbf{A}$) yields
\begin{equation*}
\begin{aligned}
  \lVert b(\cdot; a) \rVert_{L^\infty(0,1)} &\le \frac{\rho_{H^1}(a)\,\bar{a}_0}{\kappa_{\mathrm{eff}}(a)\sqrt{\hat{\gamma}_2 c_H}\,a_{\min}(a)} \quad (K = 1), \\
  \lVert b(\cdot; a) \rVert_{L^\infty(0,1)} &\le \frac{\rho_{H^1}(a)}{\kappa_{\mathrm{eff}}(a)\bigl(1-\kappa(a)^K\bigr)\sqrt{\hat{\gamma}_2 c_H}} \quad (K \ge 1\text{ at }\bar{a}_0^\star).
\end{aligned}
\end{equation*}
General $(c \ge 0, \tilde{\mathbf{A}})$ at $K = 1$ with $\lVert \rtilde(\cdot; a) \rVert_{H^1_0} > 0$ replace $\rho_{H^1}(a)\bar{a}_0$ by $\rho_{H^1}(a)\bar{a}_0 + \Delta_{\mathrm{rel}}(a)$, where
\begin{equation*}
  \Delta_{\mathrm{rel}}(a) := \frac{\lVert \mathbf{A} - \tilde{\mathbf{A}} \rVert_{L^\infty}\lVert \hat{\mu} \rVert_{H^1_0} + \lVert \rho_{\mathrm{clos}} \rVert_{H^{-1}}}{\lVert \rtilde(\cdot; a) \rVert_{H^1_0}}.
\end{equation*}

\textup{(ii)} On $\Omega = (0, 1)^2$ with $\psi_{\partial\Omega}(x, y) = c_{\mathrm{2D}}x(1-x)y(1-y)$ ($c_{\mathrm{2D}} > 0$) and spatial level $\gamma \in (0, 1)$, spatial quantile $\Quantile_{1-\gamma,\mu_\Omega}(|b(\cdot; a)|)$ obeys the exact same bounds with factor $4(c_{\mathrm{2D}}\gamma)^{-1/2}$ multiplying $[\kappa_{\mathrm{eff}}(a)\sqrt{\hat{\gamma}_2 c_H}]^{-1}$.
\end{proposition}

\begin{proof}[Proof sketch]
The boundary factor $\sqrt{x(1-x)}$ in 1D Corollary~\ref{cor:fast_dst}(i) cancels $\sqrt{\psi_{\partial\Omega}(x)} = \sqrt{x(1-x)}$ inside $\tilde{r}_{\mathrm{Sob}}$ identically, while Theorem~\ref{thm:elliptic_equiv} and Proposition~\ref{prop:perturb} cancel $\lVert \rtilde^{\mathrm{raw}} \rVert_{H^1_0}$ throughout. In 2D, slicewise 1D Hardy and Markov inequalities replace pointwise Sobolev control (Appendix~S1.3).
\end{proof}

(ii) Feature-space score-drift coupling: Proposition~\ref{prop:bias_bound} confirms across all five deployment configurations that neither raw error scale nor $\ell_{\mathrm{OOD}}^{-2}$ roughness can inflate normalized bias once physical mismatch $\Delta_{\mathrm{rel}}$ is controlled. To convert this stability into a shift coverage bound, fix a spatial measure $\mu_{\mathrm{sp}} \in \{\mu_M, \mu_\Omega\}$ ($\mu_{\mathrm{sp}} = \mu_M$ on deployed grids). We separate the physical-observation state $X := (a, \sigma_{\mathrm{noise}}, a_{\mathrm{sens}}, \mathcal{O})$ from the unobserved forcing law $Q_\zeta$ and track $P_X := \Law(S_{\mathrm{sp}}^{(\gamma)} \mid X, Q_\zeta)$ versus $P_{X'} := \Law(S_{\mathrm{sp}}^{(\gamma)} \mid X', Q_\zeta')$. This distinguishes observable covariate shift in $X$ and physical mismatch $\Delta_{\mathrm{rel}}$ from unobserved conditional-distribution shift ($Q_{\zeta,\mathrm{src}} \neq Q_{\zeta,\mathrm{tgt}}$), which $\boldsymbol{\xi}(X)$ need not detect and which enters $W_{1,\infty}$ and $\varepsilon_{W,\mathrm{piv}}$.

Specifically, let $W_{1,\infty}(Z_a, Z_{a'})$ track worst-point noise-shape drift and define the global noise-fraction factor $\bar{\vartheta}_{\mathrm{res}}(a)$ with $\calD_{\mathrm{tune}}$ scales $(\sigma_\eta, \sigma_r)$.
\begin{equation*}
  W_{1,\infty}(Z_a, Z_{a'}) := \inf_{\pi} \E_\pi\bigl[\lVert Z_a - Z_{a'} \rVert_{L^\infty(\Omega)}\bigr],
  \qquad
  \bar{\vartheta}_{\mathrm{res}}(a) := \bigl(1 + \hat{\gamma}_2 e^{2\eta(a)}\bigr)^{-1/2}.
\end{equation*}
Under Assumption~\ref{assump:profile}, Proposition~\ref{prop:score_drift} bounds the Wasserstein-1 (earth-mover) distance $W_1(P_X, P_{X'})$ between score distributions by the observable feature distance $d_\xi(a, a')$ plus an explicit remainder $\varepsilon_{W,\mathrm{piv}}(a, a')$.

\begin{assumption}[Bounded Regime Energy and Spatial-Profile Regularity]
\label{assump:profile}
On $\supp(\calP_{\mathrm{src}}) \cup \supp(\calP_{\mathrm{tgt}})$, assume two conditions.

\textup{(a)} Regime norms and forcing scatter obey $\varepsilon_r \le \lVert \rtilde(a) \rVert_{H^1_0(\Omega)} \le R_{\max} < \infty$, centered branch norm $\lVert \hat{\mathbf{z}}(a) \rVert_2 \le B_z < \infty$, and $\E[\lVert Z_a \rVert_{L^\infty(\Omega)}] \le M_Z < \infty$.

\textup{(b)} There exist a constant $C_{\mathrm{prof}} < \infty$ and remainder $\varepsilon_{W,\mathrm{piv}}(a, a') \ge 0$ (capturing unencoded heterogeneity, aliasing $\mathbf{A} - \tilde{\mathbf{A}}$, closure error, and forcing drift $W_{1,\infty}(Z_a, Z_{a'})$) obeying the bound below:
\begin{equation}
\begin{aligned}
  M_Z \lVert \vartheta_{\mathrm{ale}}(\cdot; a) &- \vartheta_{\mathrm{ale}}(\cdot; a') \rVert_{L^\infty(\Omega)} + \lVert b(\cdot; a) - b(\cdot; a') \rVert_{L^\infty(\Omega)} + \lVert \vartheta_{\mathrm{ale}}(\cdot; a') \rVert_{L^\infty(\Omega)} W_{1,\infty}(Z_a, Z_{a'}) \\
  &\le C_{\mathrm{prof}} \Bigl( M_Z |\bar{\vartheta}_{\mathrm{res}}(a) - \bar{\vartheta}_{\mathrm{res}}(a')| + \bigl|\lVert \rtilde(a) \rVert_{H^1_0(\Omega)} - \lVert \rtilde(a') \rVert_{H^1_0(\Omega)}\bigr| \\
  &\qquad\quad + \lVert \sigllla(\cdot; a) - \sigllla(\cdot; a') \rVert_{L^\infty(\Omega)} \Bigr) + \varepsilon_{W,\mathrm{piv}}(a, a').
\end{aligned}
  \label{eq:assump_profile}
\end{equation}
\end{assumption}

Physically, Assumption~\ref{assump:profile} states that inputs sharing similar global physics summaries exhibit comparable spatial error profiles. Unencoded heterogeneity, sensor aliasing, closure remainders, and forcing-shape drift are absorbed explicitly into $\varepsilon_{W,\mathrm{piv}}$. Proposition~\ref{prop:score_drift} translates condition~\eqref{eq:assump_profile} into Wasserstein $W_1$, total-variation $d_{\mathrm{TV}}$, and kernel feature bounds.

\begin{proposition}[Feature-Space Score-Drift Coupling and Kernel Localization]
\label{prop:score_drift}
Fix $\calD_{\mathrm{train}}$ and $\calD_{\mathrm{tune}}$, and assume $\E[\lVert Z_a \rVert_{L^\infty(\Omega)}] < \infty$ on $\supp(\calP_{\mathrm{src}}) \cup \supp(\calP_{\mathrm{tgt}})$. Three properties hold.

\textup{(i)} Unconditionally for any regime pair $((X, Q_\zeta), (X', Q_\zeta'))$,
\begin{equation}
\begin{aligned}
  W_1(P_X, P_{X'}) &\le \E[\lVert Z_a \rVert_{L^\infty(\Omega)}] \lVert \vartheta_{\mathrm{ale}}(\cdot; a) - \vartheta_{\mathrm{ale}}(\cdot; a') \rVert_{L^\infty(\Omega)} + \lVert b(\cdot; a) - b(\cdot; a') \rVert_{L^\infty(\Omega)} \\
  &\quad + \lVert \vartheta_{\mathrm{ale}}(\cdot; a') \rVert_{L^\infty(\Omega)} W_{1,\infty}(Z_a, Z_{a'}).
\end{aligned}
  \label{eq:w1_drift}
\end{equation}
If additionally $P_X$ and $P_{X'}$ admit Lebesgue densities $f_X$ and $f_{X'}$ of bounded total variation $\max(\lVert f_X \rVert_{\mathrm{TV}}, \lVert f_{X'} \rVert_{\mathrm{TV}}) \le V_f < \infty$ (bounding the peak concentration of the score density), then
\begin{equation}
  d_{\mathrm{TV}}(P_X, P_{X'}) \le \sqrt{V_f \, W_1(P_X, P_{X'})}.
  \label{eq:tv_w1_bridge}
\end{equation}

\textup{(ii)} Over the observable feature metric $d_\xi(a, a')$, the global ratio factor obeys the unconditional bound and Assumption~\ref{assump:profile}(a) yields the resolvent and Laplace bounds below:
\begin{equation*}
\begin{aligned}
  \bigl|\bar{\vartheta}_{\mathrm{res}}(a) - \bar{\vartheta}_{\mathrm{res}}(a')\bigr| &\le \frac{2\sigma_\eta}{3\sqrt{3}\sqrt{1.8}}\, d_\xi(a, a'), \\
  \bigl|\lVert \rtilde(a) \rVert_{H^1_0(\Omega)} - \lVert \rtilde(a') \rVert_{H^1_0(\Omega)}\bigr| &\le \frac{R_{\max}\sigma_r}{\sqrt{0.4}}\, d_\xi(a, a'), \\
  \lVert \sigllla(\cdot; a) - \sigllla(\cdot; a') \rVert_{L^\infty(\Omega)} &\le L_{\mathrm{LLLA}}\, d_\xi(a, a'),
\end{aligned}
\end{equation*}
where the third bound ($L_{\mathrm{LLLA}} < \infty$) holds for prior Laplace modes (PR baseline, PR-SR, and Mean-BPU) and ungated linear Joint-BPU ($\tau_{\mathrm{adapt}} = 0$ and $c = 0$ without guard~\eqref{eq:bpu_guard}), whereas discontinuous threshold switches ($\tau_{\mathrm{adapt}} > 0$, guard~\eqref{eq:bpu_guard}, or gated cubic Stage~2) enter $\varepsilon_{W,\mathrm{piv}}(a, a')$ in Assumption~\ref{assump:profile}(b). Combined with Assumption~\ref{assump:profile}(b),~\eqref{eq:w1_drift} yields
\begin{equation}
  W_1(P_X, P_{X'}) \le L_{W,\xi}\, d_\xi(a, a') + \varepsilon_{W,\mathrm{piv}}(a, a'),
  \label{eq:w1_dxi_bridge}
\end{equation}
with explicit constant
\begin{equation*}
  L_{W,\xi} := C_{\mathrm{prof}}\biggl[\frac{2 M_Z \sigma_\eta}{3\sqrt{3}\sqrt{1.8}} + \frac{R_{\max}\sigma_r}{\sqrt{0.4}} + L_{\mathrm{LLLA}}\biggr].
\end{equation*}

\textup{(iii)} Under Gaussian kernel~\eqref{eq:kernel_weights} and ESS-mixing parameter $\lambda^\star(A) \in [0, 1]$ with $d_i := d_\xi(a_i, a_{\mathrm{test}})$, weighted feature localization obeys the bound below:
\begin{equation}
  \sum_{i=1}^n \tilde{w}_i(A) \, d_\xi(a_i, a_{\mathrm{test}}) \le \bigl(1 - \lambda^\star(A)\bigr) \frac{\sum_{i=1}^n d_i e^{-d_i^2 / (2\hat{h}^2)}}{\sum_{i=1}^n e^{-d_i^2 / (2\hat{h}^2)}} + \frac{\lambda^\star(A)}{n} \sum_{i=1}^n d_i.
  \label{eq:feat_local}
\end{equation}
\end{proposition}

\begin{proof}[Proof sketch]
Shifting an input alters the $95\%$ spatial quantile by at most the worst-point noise fraction and bias drift in~\eqref{eq:w1_drift}, and box-kernel smoothing converts that Wasserstein drift into the total-variation bound~\eqref{eq:tv_w1_bridge}. Standardized features then establish the drift bridge~\eqref{eq:w1_dxi_bridge} and kernel localization~\eqref{eq:feat_local} in $d_\xi(a, a')$ (Appendix~S1.3).
\end{proof}

\subsection{Non-Exchangeable Coverage Bounds and Three-Tier Scope}

Together, Proposition~\ref{prop:score_drift} and the ESS-floored similarity weights yield our main calibration theorem. Because all hyperparameters are fixed on $\calD_{\mathrm{tune}}$, post-selection slack vanishes ($\Delta_{\mathrm{tune}} = 0$). Theorem~\ref{thm:coverage} establishes finite widths, finite-sample marginal validity under exchangeability, and drift-dependent coverage bounds under shift.

\begin{theorem}[Unconditional Finite Width, Exchangeable Recovery, and Drift-Bounded Coverage]
\label{thm:coverage}
Fix $\calD_{\mathrm{train}}$, disjoint $\calD_{\mathrm{tune}}$ ($\calD_{\mathrm{tune}} \cap \calD_{\mathrm{cal}} = \emptyset$), and a spatial evaluation measure $\mu_{\mathrm{sp}} \in \{\mu_M, \mu_\Omega\}$ with score $S_{i,\mathrm{sp}}^{(\gamma)}$ (evaluating $\mu_{\mathrm{sp}} = \mu_M$ on $M$ grid nodes in deployment), alongside mass floor $\alpha^{-1} - 1 < n_{\min} \le n$. Let $X_i := (a_i, \sigma_{\mathrm{noise},i}, a_{\mathrm{sens},i}, \mathcal{O}_i)$ and $X_{\mathrm{test}}$ denote physical-observation states paired with forcing laws $Q_{\zeta,i}$ and $Q_{\zeta,\mathrm{test}}$, forming $A := ((X_1, Q_{\zeta,1}), \dots, (X_n, Q_{\zeta,n}), (X_{\mathrm{test}}, Q_{\zeta,\mathrm{test}}))$. Write $P_{X_i} := \Law(S_{i,\mathrm{sp}}^{(\gamma)} \mid X_i, Q_{\zeta,i})$ and $P_{X_{\mathrm{test}}} := \Law(S_{\mathrm{test},\mathrm{sp}}^{(\gamma)} \mid X_{\mathrm{test}}, Q_{\zeta,\mathrm{test}})$ with realizations $(u_1, \dots, u_n, u_{\mathrm{test}})$ independent given $A$. Weights $\tilde{w}_i(A) := w_i^{\mathrm{cal}}(A)/(m_{\mathrm{eff}}(A) + 1)$ and $\tilde{w}_{\mathrm{test}}(A) := (m_{\mathrm{eff}}(A) + 1)^{-1}$ for $m_{\mathrm{eff}}(A) \ge n_{\min}$ depend solely on observable inputs $(a_{\mathrm{sens}}, \sigma_{\mathrm{noise}}, f, \{\phi_k\}, \mathcal{O})$, while unobserved $Q_\zeta$ shifts enter $W_{1,\infty}$ and $\varepsilon_{W,\mathrm{piv}}$. Three properties hold with zero tuning slack ($\Delta_{\mathrm{tune}} = 0$).

\textup{(i)} Unconditionally for every test input $a_{\mathrm{test}} \in \calA$, the mixed weights satisfy $\mathrm{ESS}_{\mathrm{Kish}}(w^{(\lambda^\star)}) \ge m_{\mathrm{eff}}(A) \ge n_{\min}$ and $\tilde{w}_{\mathrm{test}}(A) < \alpha$, ensuring finite width $\hat{q}_{1-\alpha}(a_{\mathrm{test}}) \le \max_{1 \le i \le n} S_{i,\mathrm{sp}}^{(\gamma)} < \infty$.

\textup{(ii-a)} Under invariant distribution $\calP_{\mathrm{tgt}} = \calP_{\mathrm{src}}$ with unweighted calibration ($w_i^{\mathrm{cal}} \equiv 1$), $(S_{1,\mathrm{sp}}^{(\gamma)}, \dots, \allowbreak S_{n,\mathrm{sp}}^{(\gamma)}, \allowbreak S_{\mathrm{test},\mathrm{sp}}^{(\gamma)})$ are marginally exchangeable conditional on $(\calD_{\mathrm{train}}, \calD_{\mathrm{tune}})$, yielding finite-sample marginal validity with respect to $\mu_{\mathrm{sp}}$ ($\mu_M$ on deployed grids):
\begin{equation*}
  \Prob\Bigl(\mu_{\mathrm{sp}}\bigl(\{u_{\mathrm{test}} \in \calC_{1-\alpha}(a_{\mathrm{test}})\}\bigr) \ge 1 - \gamma \,\Big|\, \calD_{\mathrm{train}}, \calD_{\mathrm{tune}}\Bigr) \ge 1 - \alpha.
\end{equation*}

\textup{(ii-b)} Under non-exchangeable conditional score-law shifts, Barber et al.~\cite{barber2023beyond} yield the conditional total-variation bound
\begin{equation}
\begin{aligned}
  &\Prob\Bigl(\mu_{\mathrm{sp}}\bigl(\{(x,t) : u_{\mathrm{test}}(x,t) \in \calC_{1-\alpha}(x,t; a_{\mathrm{test}})\}\bigr) \ge 1 - \gamma \,\Big|\, \calD_{\mathrm{train}}, \calD_{\mathrm{tune}}\Bigr) \\
  &\qquad \ge (1 - \alpha) - \E_A\Bigl[\sum_{i=1}^n \tilde{w}_i(A)\, d_{\mathrm{TV}}\bigl(\Law(S_{\mathrm{sp}}^{(\gamma)} \mid A),\, \Law((S_{\mathrm{sp}}^{(\gamma)})^i \mid A)\bigr)\Bigr] \\
  &\qquad \ge (1 - \alpha) - 2\,\E_A\Bigl[\sum_{i=1}^n \tilde{w}_i(A) \, d_{\mathrm{TV}}(P_{X_i},\, P_{X_{\mathrm{test}}})\Bigr],
\end{aligned}
  \label{eq:tv_bound}
\end{equation}
where $(S_{\mathrm{sp}}^{(\gamma)})^i$ swaps calibration score $i$ with the test score $S_{\mathrm{test},\mathrm{sp}}^{(\gamma)}$ at index $n+1$. Because unobserved forcing-law shifts $Q_{\zeta,i} \neq Q_{\zeta,\mathrm{test}}$ enter $\bar{\varepsilon}_{W,\mathrm{piv}} := \allowbreak \E_A\bigl[\sum_{i=1}^n \tilde{w}_i(A)\allowbreak \varepsilon_{W,\mathrm{piv}}(a_i, a_{\mathrm{test}})\bigr]$ via $W_{1,\infty}(Z_{a_i}, Z_{a_{\mathrm{test}}})$, imposing Assumption~\ref{assump:profile} alongside Proposition~\ref{prop:score_drift}(i)--(ii) yields the H\"older feature bound below:
\begin{equation}
\begin{aligned}
  &\Prob\Bigl(\mu_{\mathrm{sp}}\bigl(\{u_{\mathrm{test}} \in \calC_{1-\alpha}(a_{\mathrm{test}})\}\bigr) \ge 1 - \gamma \,\Big|\, \calD_{\mathrm{train}}, \calD_{\mathrm{tune}}\Bigr) \\
  &\qquad \ge (1 - \alpha) - 2\sqrt{V_f}\Bigl(\bar{\varepsilon}_{W,\mathrm{piv}} + L_{W,\xi}\,\E_A\Bigl[\sum_{i=1}^n \tilde{w}_i(A) d_\xi(a_i, a_{\mathrm{test}})\Bigr]\Bigr)^{1/2}.
\end{aligned}
  \label{eq:holder_cov}
\end{equation}
\end{theorem}

\begin{proof}[Proof sketch]
Freezing hyperparameters on $\calD_{\mathrm{tune}}$ preserves independent calibration ($\Delta_{\mathrm{tune}} = 0$). Enforcing the floor $m_{\mathrm{eff}} \ge n_{\min}$ guarantees finite widths, while split exchangeability under unweighted calibration gives finite-sample marginal validity on in-distribution queries. Inserting Proposition~\ref{prop:score_drift} into weighted non-exchangeable bounds~\cite{barber2023beyond} then yields~\eqref{eq:holder_cov} (Appendix~S1.3).
\end{proof}

Theorem~\ref{thm:coverage} organizes our calibration guarantees into three clear tiers.

(i) Tier~1 (unconditional finite width): enforcing $m_{\mathrm{eff}}(A) \ge n_{\min}$ guarantees finite prediction intervals for every query across all five deployment modes, with disjoint tuning ensuring $\Delta_{\mathrm{tune}} = 0$. Finite width alone, however, does not guarantee $1-\alpha$ coverage under distribution shift.

(ii) Tier~2 (exchangeable marginal validity): under unweighted calibration ($w_i^{\mathrm{cal}} \equiv 1$), split exchangeability guarantees finite-sample marginal validity at level $1-\alpha$ on in-distribution queries for every mode with respect to the evaluated measure $\mu_{\mathrm{sp}}$ ($\mu_M$ on deployed grids; continuum limit as $M \to \infty$ via Lemma~\ref{lem:mesh_conv}).

(iii) Tier~3 (non-exchangeable shift bounds): bound~\eqref{eq:tv_bound} holds across all five deployment modes, while bound~\eqref{eq:holder_cov} holds for the prior-LLLA modes (PR, PR-SR, and Mean-BPU) and ungated linear Joint-BPU (absorbing switches into $\varepsilon_{W,\mathrm{piv}}$).

Because~\eqref{eq:holder_cov} depends on unobserved constants $(C_{\mathrm{prof}}, V_f, M_Z, \varepsilon_{W,\mathrm{piv}})$, it serves primarily to explain how resolvent stabilization and kernel localization reduce coverage loss under shift. Under disjoint supports without OOD solution labels at deployment, any non-vacuous distribution-free OOD bound requires such shift-regularity constants. We therefore pair Tier~3 with the explicit-constant bias bound of Proposition~\ref{prop:bias_bound} and empirical conditional-drift checks in Section~\ref{sec:ablations}.

\section{Numerical Experiments}
\label{sec:experiments}

In this section, we evaluate the coverage, uncertainty separation, computational efficiency, and operating limits of our framework. Sections~\ref{sec:exp_setup}--\ref{sec:ablations} present the experimental protocol, main coverage benchmarks, disentanglement diagnostics, and component ablations. Section~\ref{sec:exp_b4_eff} evaluates two-dimensional anisotropic contrast and CPU runtime, while Sections~\ref{sec:stress_suite}--\ref{sec:spe10_bpu} examine physical failure modes and geological permeability generalization.

\begin{figure}[t]
  \centering
  \includegraphics[width=\textwidth]{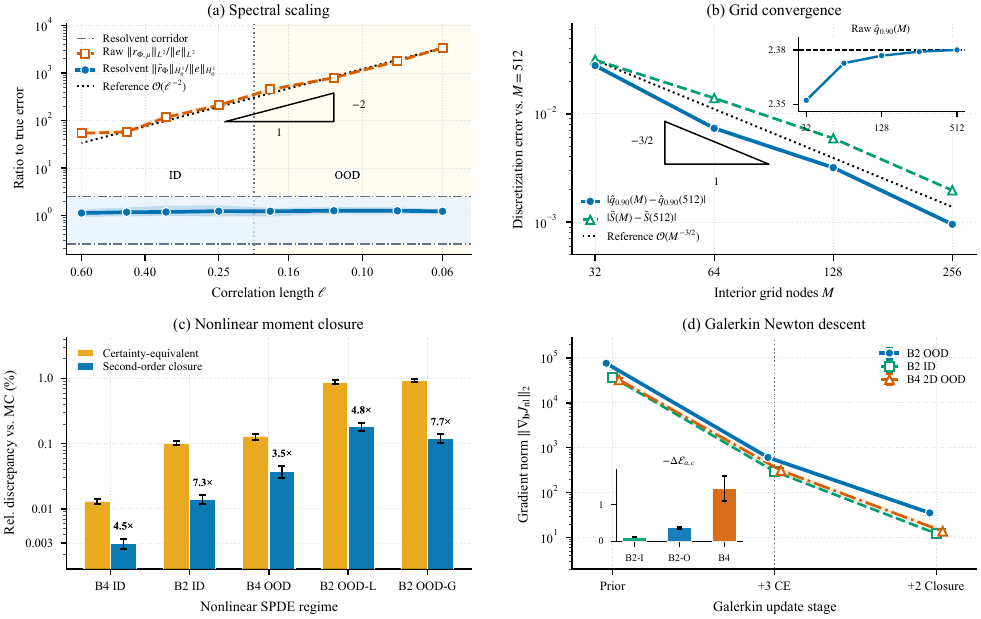}
  \caption{Theoretical scaling and optimization checks (Section~\ref{sec:exp_setup}). (a) Raw $L^2$ amplification vs.\ bounded resolvents (Theorem~\ref{thm:elliptic_equiv}). (b) Mesh convergence of quantiles (Lemma~\ref{lem:mesh_conv}). (c) Second-order closure bias reduction. (d) Monotone Newton energy descent (Corollary~\ref{cor:nl_ttbpu}).}
  \label{fig:theory_verify}
\end{figure}

\subsection{Experimental Setup, Benchmarks, and Baselines}
\label{sec:exp_setup}

All experiments enforce zero OOD label leakage at target coverage $1 - \alpha = 90\%$ ($\alpha = 0.10$), spatial fraction $1 - \gamma = 95\%$ ($\gamma = 0.05$), and floor $n_{\min} = 115$ ($90$ for parabolic runs). Empirical grid coverage matching~\eqref{eq:tv_bound} for $\mu_{\mathrm{sp}} = \mu_M$ counts the fraction of test fields covered across $\ge 95\%$ of grid nodes~\cite{diquigiovanni2022jmva,diquigiovanni2025sinica}.
\begin{equation}
  \widehat{\mathrm{Cov}}_{\gamma,\alpha} := \frac{1}{n_{\mathrm{test}}} \sum_{j=1}^{n_{\mathrm{test}}} \mathbf{1}\Bigl\{ \frac{1}{M}\sum_{m=1}^M \mathbf{1}\bigl\{ u_j(x_m) \in \calC_{1-\alpha}(x_m; a_j) \bigr\} \ge 1 - \gamma \Bigr\}.
  \label{eq:emp_cov}
\end{equation}
Values below $90\%$ indicate under-coverage, whereas values near $100\%$ with wide bands reflect overly conservative intervals. We pair~\eqref{eq:emp_cov} with the Winkler score (width plus $2/\alpha = 20$ miss penalty) and Gaussian continuous ranked probability score (CRPS)~\cite{gneiting2007strictly} (Appendix~S2). We also evaluate Spearman rank correlation $\rho_s$ and area under the receiver operating characteristic curve (AUROC).

We evaluate these metrics across five SPDE testbeds under progressive shift. Testbed~0 verifies spectral amplification (Lemma~\ref{lem:spectral_amp}), elliptic equivalence (Theorem~\ref{thm:elliptic_equiv}), and continuum convergence (Lemma~\ref{lem:mesh_conv}) across refined grids (Figure~\ref{fig:theory_verify}(a)--(b)). Benchmarks~B1 (1D linear) and~B2 (1D cubic) shift permeability correlation lengths and forcing amplitudes. Both~B2 and~B4 additionally shift forcing laws from Gaussian source training ($\zeta_k \sim \mathcal{N}(0, 1)$ with $\kappa_4 = 3$) to unit-variance Laplace OOD deployment ($\zeta_k \sim \mathrm{Laplace}(0, 1/\sqrt{2})$ with $\kappa_4 = 6$ and $\kappa_6 = 90$), directly testing forcing-shape shift (Definition~\ref{def:shift}(iii)) at the moment-bound boundary. In 2D, Benchmark~B3 shifts clean $8\times 8$ diffusion fields. Benchmark~B4 adds high-contrast anisotropic channels, cubic reaction, Laplace forcing, and $2\%$ noisy sparse sensors swept down to $4\times 4$ at contractive $\bar{a}_0^\star = 2.05$ (Corollary~\ref{cor:fast_dst}(iii), Theorem~\ref{thm:parabolic_equiv}). Full parameters, splits, and solver checks appear in Appendix~S2.

On shared training, tuning, and calibration splits, all twenty-one baselines receive identical test-time $\sigma_{\mathrm{noise}}$ conditioning, either scaling unit dispersion by $\sigma_{\mathrm{noise}}$ or concatenating $\sigma_{\mathrm{noise}}$ into branch or grid channels. Uncalibrated comparators include Monte Carlo Dropout~\cite{gal2016dropout}, Deep Ensemble~\cite{lakshminarayanan2017ensembles}, and EKI-\allowbreak DeepONet~\cite{pensoneault2025eki}. Conformalized Bayesian and ensemble wrappers include Conformal EKI-DeepONet, Conformal Ensemble, Weighted Conformal Ensemble, and DeepONet wrappers using randomized priors~\cite{yang2022randomized}, $\alpha$-variational inference~\cite{lone2026alphavi}, Bayesian replica-exchange stochastic gradient Langevin dynamics (reSGLD)~\cite{lin2023bdeeponet}, and Laplace approximation~\cite{magnani2025linearization}.

Data-driven conformal wrappers include UQNO~\cite{ma2024uqno}, Weighted UQNO, Conformalized-\allowbreak DeepONet~\cite{moya2025conformalized}, Weighted CQR-DeepONet, Conformalized-KAN~\cite{mollaali2025kan}, Conformal Operator UQ, and Weighted Covariate Conformal~\cite{tibshirani2019covariate}. Physics-informed wrappers add Physics-Informed CQR, Raw-\allowbreak Residual Physics Conformal, Weighted Raw-\allowbreak Residual Conformal, and PR-Conformal-FNO (moment loss and sine resolvent without LLLA or BPU; Appendix~S2). In the tables below, PR-Conformal-DeepONet (or PR-Conformal) denotes mode PR-SR, PR-Conformal~+~TT-BPU denotes Joint-BPU, and core mode PR (without SR or BPU) is isolated in Tables~\ref{tab:ablation}(a) and~\ref{tab:oracle_dual}(b).

\subsection{Spectral Stability, Mesh Convergence, and Coverage under Shift}
\label{sec:exp_main}

\begin{table}[tbp]
  \centering
  \caption{Functional coverage (target $90\%$ over $95\%$ of $\Omega$) and Winkler score on B1--B3 (5 seeds, $\Delta_{\mathrm{tune}}=0$; PR-Conformal-DeepONet = PR-SR, TT-BPU = Joint-BPU). The lowest Winkler score with mean coverage $\ge 90\%$ is bold.}
  \label{tab:main_coverage}
  \scriptsize
  \setlength{\tabcolsep}{3pt}
  \renewcommand{\arraystretch}{1.02}
  \par\vspace{4pt}
  \par{\raggedright\textbf{(a) Benchmark B1 (1D linear Gaussian SPDE)}\par\vspace{2pt}}
  \begin{tabularx}{\textwidth}{@{}>{\raggedright\arraybackslash}Xcccc@{}}
    \toprule
    \relax & \multicolumn{2}{c}{B1: 1D ID} & \multicolumn{2}{c}{B1: 1D OOD} \\
    \cmidrule(lr){2-3} \cmidrule(lr){4-5}
    Method & Cov (\%) & Wink $\downarrow$ & Cov (\%) & Wink $\downarrow$ \\
    \midrule
    \multicolumn{5}{@{}l@{}}{\textit{Uncalibrated UQ baselines}} \\
    \relax Monte Carlo Dropout DeepONet & $24.1 \pm 2.1$ & $0.443 \pm 0.021$ & $9.7 \pm 3.0$ & $0.774 \pm 0.042$ \\
    \relax Deep Ensemble ($5\times$) & $16.5 \pm 2.9$ & $0.426 \pm 0.025$ & $11.6 \pm 2.9$ & $0.738 \pm 0.042$ \\
    \relax EKI-DeepONet~\cite{pensoneault2025eki} & $11.7 \pm 1.0$ & $0.430 \pm 0.017$ & $3.7 \pm 1.0$ & $0.781 \pm 0.055$ \\
    \midrule
    \multicolumn{5}{@{}l@{}}{\textit{Conformalized Bayesian and ensemble operators}} \\
    \relax Conformal EKI-DeepONet & $90.2 \pm 2.4$ & $0.787 \pm 0.033$ & $81.5 \pm 2.6$ & $0.829 \pm 0.034$ \\
    \relax Conformal Ens.\ ($5\times$) & $89.7 \pm 2.8$ & $0.736 \pm 0.021$ & $84.7 \pm 2.4$ & $0.812 \pm 0.027$ \\
    \relax Weighted Conf.\ Ens.\ ($5\times$) & $89.8 \pm 2.3$ & $0.737 \pm 0.018$ & $85.6 \pm 3.0$ & $0.814 \pm 0.023$ \\
    \relax Rand.-Prior DeepONet + CP~\cite{yang2022randomized} & $89.9 \pm 2.8$ & $0.702 \pm 0.032$ & $85.5 \pm 2.3$ & $0.783 \pm 0.030$ \\
    \relax $\alpha$-VI DeepONet + CP~\cite{lone2026alphavi} & $89.5 \pm 2.8$ & $0.526 \pm 0.015$ & $82.6 \pm 1.7$ & $0.652 \pm 0.018$ \\
    \relax B-DeepONet (reSGLD) + CP~\cite{lin2023bdeeponet} & $90.9 \pm 0.7$ & $0.680 \pm 0.041$ & $82.0 \pm 2.3$ & $0.749 \pm 0.051$ \\
    \relax Laplace-DeepONet + CP~\cite{magnani2025linearization} & $91.7 \pm 1.8$ & $0.538 \pm 0.012$ & $92.1 \pm 1.8$ & $0.778 \pm 0.022$ \\
    \midrule
    \multicolumn{5}{@{}l@{}}{\textit{Conformalized quantile and spectral operators}} \\
    \relax UQNO (FNO)~\cite{ma2024uqno} & $90.0 \pm 1.8$ & $0.703 \pm 0.047$ & $80.1 \pm 3.7$ & $0.834 \pm 0.041$ \\
    \relax Weighted UQNO (FNO) & $91.0 \pm 1.4$ & $0.690 \pm 0.048$ & $80.8 \pm 3.1$ & $0.811 \pm 0.042$ \\
    \relax Conf.-DeepONet~\cite{moya2025conformalized} & $88.3 \pm 1.2$ & $0.552 \pm 0.048$ & $78.2 \pm 5.3$ & $0.612 \pm 0.027$ \\
    \relax Weighted CQR-DeepONet & $88.3 \pm 0.7$ & $0.550 \pm 0.048$ & $78.0 \pm 5.8$ & $0.610 \pm 0.026$ \\
    \relax PI-CQR (Quantile + Raw) & $86.8 \pm 2.2$ & $0.630 \pm 0.089$ & $80.5 \pm 7.9$ & $0.717 \pm 0.068$ \\
    \relax Conformalized-KAN~\cite{mollaali2025kan} & $90.1 \pm 2.7$ & $0.571 \pm 0.009$ & $75.3 \pm 3.3$ & $0.652 \pm 0.028$ \\
    \relax Conformal Op.\ UQ & $90.6 \pm 3.0$ & $0.913 \pm 0.042$ & $81.9 \pm 2.5$ & $0.950 \pm 0.043$ \\
    \midrule
    \multicolumn{5}{@{}l@{}}{\textit{Covariate-weighted and raw-residual conformal baselines}} \\
    \relax Weighted CP~\cite{tibshirani2019covariate} & $92.0 \pm 2.0$ & $0.535 \pm 0.024$ & $93.1 \pm 1.4$ & $0.774 \pm 0.038$ \\
    \relax PI-CP (Raw) & $90.2 \pm 1.5$ & $0.477 \pm 0.013$ & $79.4 \pm 1.6$ & $0.606 \pm 0.020$ \\
    \relax Weighted PI-CP (Raw) & $89.8 \pm 1.2$ & $0.468 \pm 0.010$ & $80.7 \pm 1.4$ & $0.606 \pm 0.020$ \\
    \midrule
    \multicolumn{5}{@{}l@{}}{\textit{Proposed resolvent-preconditioned methods}} \\
    PR-Conformal-FNO & $90.8 \pm 2.6$ & $0.230 \pm 0.009$ & $91.6 \pm 2.0$ & $0.257 \pm 0.009$ \\
    PR-Conformal-DeepONet & $90.4 \pm 2.4$ & $0.221 \pm 0.007$ & $92.1 \pm 1.5$ & $0.258 \pm 0.009$ \\
    PR-Conformal + TT-BPU & $91.6 \pm 2.7$ & $\mathbf{0.211} \pm 0.009$ & $92.5 \pm 2.2$ & $\mathbf{0.221} \pm 0.008$ \\
    \bottomrule
  \end{tabularx}
  \par\vspace{5pt}
  \par{\raggedright\textbf{(b) Benchmarks B2 (1D cubic Laplace OOD) and B3 (2D elliptic diffusion OOD)}\par\vspace{2pt}}
  \begin{tabularx}{\textwidth}{@{}>{\raggedright\arraybackslash}Xcccc@{}}
    \toprule
    \relax & \multicolumn{2}{c}{B2: Laplace OOD} & \multicolumn{2}{c}{B3: 2D OOD} \\
    \cmidrule(lr){2-3} \cmidrule(lr){4-5}
    Method & Cov (\%) & Wink $\downarrow$ & Cov (\%) & Wink $\downarrow$ \\
    \midrule
    \multicolumn{5}{@{}l@{}}{\textit{Uncalibrated UQ baselines}} \\
    \relax Monte Carlo Dropout DeepONet & $43.6 \pm 1.6$ & $0.608 \pm 0.032$ & $86.6 \pm 1.6$ & $0.077 \pm 0.004$ \\
    \relax Deep Ensemble ($5\times$) & $42.7 \pm 2.5$ & $0.596 \pm 0.035$ & $72.0 \pm 3.8$ & $0.058 \pm 0.002$ \\
    \relax EKI-DeepONet~\cite{pensoneault2025eki} & $32.5 \pm 1.2$ & $0.613 \pm 0.034$ & $17.6 \pm 3.1$ & $0.069 \pm 0.003$ \\
    \midrule
    \multicolumn{5}{@{}l@{}}{\textit{Conformalized Bayesian and ensemble operators}} \\
    \relax Conformal EKI-DeepONet & $99.5 \pm 0.3$ & $1.719 \pm 0.107$ & $72.9 \pm 2.1$ & $0.079 \pm 0.003$ \\
    \relax Conformal Ens.\ ($5\times$) & $99.5 \pm 0.3$ & $1.578 \pm 0.052$ & $91.6 \pm 0.9$ & $0.065 \pm 0.002$ \\
    \relax Weighted Conf.\ Ens.\ ($5\times$) & $99.6 \pm 0.2$ & $1.564 \pm 0.051$ & $92.0 \pm 1.1$ & $0.066 \pm 0.002$ \\
    \relax Rand.-Prior DeepONet + CP~\cite{yang2022randomized} & $99.5 \pm 0.4$ & $1.503 \pm 0.065$ & $91.6 \pm 1.3$ & $0.067 \pm 0.002$ \\
    \relax $\alpha$-VI DeepONet + CP~\cite{lone2026alphavi} & $79.8 \pm 3.6$ & $0.675 \pm 0.036$ & $91.5 \pm 1.7$ & $0.102 \pm 0.005$ \\
    \relax B-DeepONet (reSGLD) + CP~\cite{lin2023bdeeponet} & $98.4 \pm 0.7$ & $1.214 \pm 0.058$ & $87.2 \pm 2.4$ & $0.174 \pm 0.016$ \\
    \relax Laplace-DeepONet + CP~\cite{magnani2025linearization} & $97.2 \pm 1.2$ & $0.960 \pm 0.039$ & $93.8 \pm 2.5$ & $0.090 \pm 0.001$ \\
    \midrule
    \multicolumn{5}{@{}l@{}}{\textit{Conformalized quantile and spectral operators}} \\
    \relax UQNO (FNO)~\cite{ma2024uqno} & $57.7 \pm 8.5$ & $0.810 \pm 0.054$ & $81.8 \pm 4.1$ & $0.158 \pm 0.010$ \\
    \relax Weighted UQNO (FNO) & $57.6 \pm 8.2$ & $0.806 \pm 0.057$ & $81.9 \pm 4.7$ & $0.158 \pm 0.010$ \\
    \relax Conf.-DeepONet~\cite{moya2025conformalized} & $54.0 \pm 6.8$ & $0.787 \pm 0.063$ & $85.8 \pm 3.7$ & $0.350 \pm 0.014$ \\
    \relax Weighted CQR-DeepONet & $54.1 \pm 6.6$ & $0.787 \pm 0.063$ & $85.6 \pm 3.7$ & $0.349 \pm 0.014$ \\
    \relax PI-CQR (Quantile + Raw) & $60.0 \pm 5.9$ & $0.889 \pm 0.053$ & $87.6 \pm 4.2$ & $0.550 \pm 0.030$ \\
    \relax Conformalized-KAN~\cite{mollaali2025kan} & $58.8 \pm 6.2$ & $0.750 \pm 0.050$ & $67.6 \pm 3.7$ & $0.318 \pm 0.017$ \\
    \relax Conformal Op.\ UQ & $99.8 \pm 0.2$ & $2.161 \pm 0.078$ & $72.2 \pm 1.7$ & $0.086 \pm 0.004$ \\
    \midrule
    \multicolumn{5}{@{}l@{}}{\textit{Covariate-weighted and raw-residual conformal baselines}} \\
    \relax Weighted CP~\cite{tibshirani2019covariate} & $97.4 \pm 1.2$ & $0.970 \pm 0.031$ & $94.1 \pm 2.3$ & $0.091 \pm 0.001$ \\
    \relax PI-CP (Raw) & $61.2 \pm 3.2$ & $0.681 \pm 0.041$ & $89.4 \pm 2.6$ & $0.105 \pm 0.004$ \\
    \relax Weighted PI-CP (Raw) & $62.3 \pm 3.3$ & $0.679 \pm 0.039$ & $89.4 \pm 2.6$ & $0.105 \pm 0.004$ \\
    \midrule
    \multicolumn{5}{@{}l@{}}{\textit{Proposed resolvent-preconditioned methods}} \\
    PR-Conformal-FNO & $91.1 \pm 1.6$ & $0.539 \pm 0.028$ & $89.9 \pm 2.5$ & $0.063 \pm 0.002$ \\
    PR-Conformal-DeepONet & $91.6 \pm 2.5$ & $0.528 \pm 0.029$ & $92.3 \pm 1.2$ & $0.062 \pm 0.003$ \\
    PR-Conformal + TT-BPU & $90.7 \pm 2.5$ & $\mathbf{0.521} \pm 0.027$ & $90.0 \pm 2.1$ & $\mathbf{0.058} \pm 0.003$ \\
    \bottomrule
  \end{tabularx}
\end{table}

\begin{figure}[tbp]
  \centering
  \includegraphics[width=\textwidth]{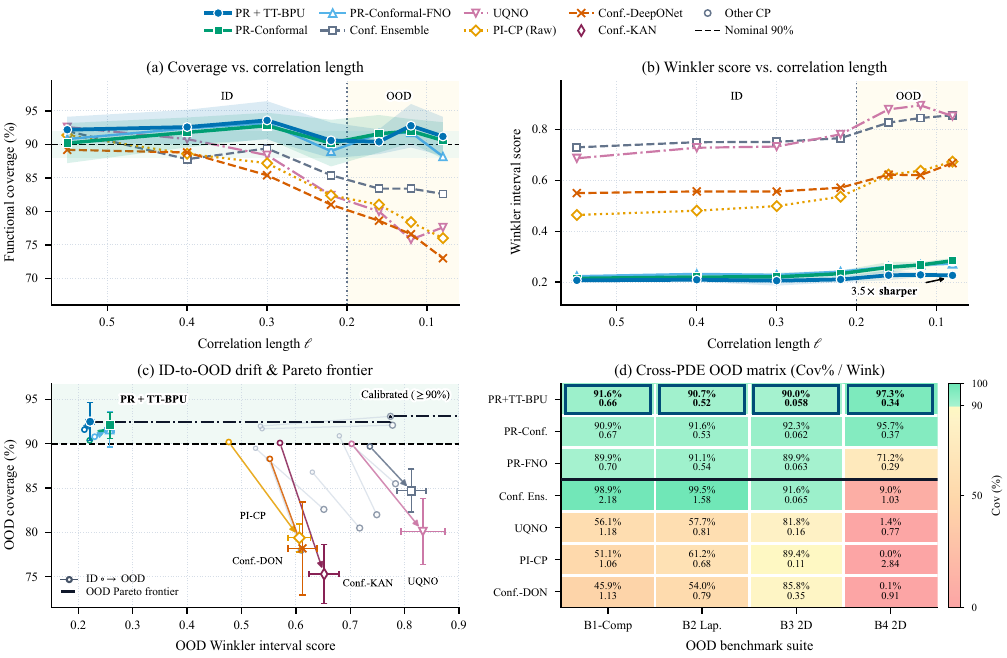}
  \caption{Five-seed coverage and sharpness under shift (mean $\pm$ std). (a)--(b) B1 roughness sweep into $\ell \le 0.20$. (c) B1 ID-to-OOD Pareto frontier. (d) Cross-PDE OOD coverage (\%, green $\ge 90\%$) and Winkler-score matrix (best calibrated boxed).}
  \label{fig:coverage_shift}
\end{figure}

Before comparing all twenty-one baselines, Figure~\ref{fig:theory_verify} examines the scaling and optimization properties underlying our framework. As predicted by Lemma~\ref{lem:spectral_amp}, raw residuals amplify roughness by more than $10^3\times$, whereas resolvent ratios remain bounded within the Theorem~\ref{thm:elliptic_equiv} equivalence bounds (Figure~\ref{fig:theory_verify}(a)). Under mesh refinement, functional conformal quantiles converge smoothly (Lemma~\ref{lem:mesh_conv}, Figure~\ref{fig:theory_verify}(b)). On cubic SPDEs, second-order closure reduces mean bias relative to antithetic Monte Carlo, while five Newton Galerkin steps contract gradients monotonically without raising discrete energy (Figure~\ref{fig:theory_verify}(c)--(d)).

Having verified these scaling and optimization properties, we next compare all methods across linear, cubic, and 2D shifts in Table~\ref{tab:main_coverage} and Figure~\ref{fig:coverage_shift}. Uncalibrated dropout, deep ensemble, and EKI fall below $90\%$ coverage even on in-distribution queries. Data-driven conformal wrappers preserve ID coverage, yet degrade rapidly once OOD errors exceed their fixed quantile cutoff (Proposition~\ref{prop:ceiling}). Raw residuals similarly suffer from $k^2$ amplification, while covariate-weighted and conservative Bayesian wrappers recover coverage only by roughly tripling band width (Figure~\ref{fig:coverage_shift}(c)). By contrast, PR-Conformal-FNO, PR-Conformal-DeepONet, and joint BPU maintain near-nominal coverage across Benchmarks~B1--B3 while keeping mean prediction error low (Table~\ref{tab:main_coverage}, Figure~\ref{fig:coverage_shift}(d)). On shifted linear diffusion, joint BPU cuts Winkler scores more than threefold relative to the strongest coverage-compliant baselines (Table~\ref{tab:main_coverage}(a)). Energy-norm residual scaling thus sharpens intervals without sacrificing validity. Under the noisy sparse-sensor B4 compound shift, the DeepONet-based variants stay well calibrated, whereas PR-Conformal-FNO drops below nominal coverage because global convolutions spread local sensor corruption (Section~\ref{sec:exp_b4_eff}).

To test stability across random splits, we run $20$-seed validation across $8{,}000$ 1D and $6{,}400$ 2D test fields per regime (Appendix~S2.3). Hierarchical $95\%$ confidence intervals (CIs) in Table~\ref{tab:twenty_seed_ci} use a two-stage cluster bootstrap with $4{,}000$ replicates, resampling the $20$ random seeds with replacement and then resampling test fields within each selected seed. Across Benchmarks~B1 and~B2, both PR-Conformal and Joint-BPU stay tightly centered near the $90\%$ nominal target. On 2D Benchmark~B3, Joint-BPU sharpens prediction bands relative to PR-Conformal, though its mean coverage dips slightly below the nominal target (Table~\ref{tab:twenty_seed_ci}), illustrating the intrinsic trade-off between posterior contraction and marginal validity under structural shifts.

\begin{table}[tbp]
  \centering
  \caption{Twenty-seed hierarchical $95\%$ bootstrap CIs for functional coverage ($20$ random seeds; $8{,}000$ 1D and $6{,}400$ 2D fields/regime; target $90\%$; PR-Conformal = PR-SR).}
  \label{tab:twenty_seed_ci}
  \footnotesize
  \setlength{\tabcolsep}{5pt}
  \renewcommand{\arraystretch}{1.06}
  \par\vspace{3pt}
  \begin{tabularx}{\textwidth}{@{}>{\raggedright\arraybackslash}Xccc@{}}
    \toprule
    Benchmark regime & Test fields (20 seeds) & PR-Conformal 95\% CI & Joint-BPU 95\% CI \\
    \midrule
    B1 ID ($\ell \in [0.3, 0.6]$) & $8{,}000$ (1D) & $[89.3,\, 91.6]\%$ & $[90.1,\, 92.4]\%$ \\
    B1 OOD-Comp ($\ell \in [0.08, 0.2]$) & $8{,}000$ (1D) & $[90.0,\, 92.0]\%$ & $[90.7,\, 92.9]\%$ \\
    B2 Cubic Laplace OOD & $8{,}000$ (1D) & $[89.1,\, 91.2]\%$ & $[89.4,\, 91.4]\%$ \\
    B3 2D Diffusion OOD & $6{,}400$ (2D) & $[90.9,\, 93.3]\%$ & $[88.0,\, 90.8]\%$ \\
    B4 2D Darcy--Reaction OOD & $6{,}400$ (2D) & $[96.2,\, 97.7]\%$ & $[95.0,\, 96.6]\%$ \\
    \bottomrule
  \end{tabularx}
\end{table}

\subsection{Uncertainty Disentanglement and Out-of-Distribution Detection}
\label{sec:exp_disentangle}

\begin{table}[tb]
  \centering
  \caption{Uncertainty disentanglement, purely epistemic OOD AUROC (without input-spectrum features), and CRPS on Benchmark~B1 (mean $\pm$ std, 5 seeds $42$--$46$). The best value per column is bold.}
  \label{tab:disentangle}
  \footnotesize
  \setlength{\tabcolsep}{3pt}
  \renewcommand{\arraystretch}{1.05}
  \par\vspace{3pt}
  \begin{tabularx}{\textwidth}{@{}>{\raggedright\arraybackslash}Xcccc@{}}
    \toprule
    Method & $\rho_s(s_{\mathrm{epi}}, \mathrm{err}) \uparrow$ & $\rho_s(\sigale, \sigma_{\mathrm{true}}) \uparrow$ & OOD AUROC $\uparrow$ & OOD CRPS $\downarrow$ \\
    \midrule
    \multicolumn{5}{@{}l@{}}{\textit{Quantile and raw-residual baselines}} \\
    UQNO (FNO)~\cite{ma2024uqno} & $0.040 \pm 0.186$ & $0.037 \pm 0.091$ & $0.492 \pm 0.063$ & $0.0934 \pm 0.0080$ \\
    Conf.-DeepONet~\cite{moya2025conformalized} & $0.261 \pm 0.041$ & $-0.414 \pm 0.055$ & $0.492 \pm 0.021$ & $0.0712 \pm 0.0034$ \\
    Conf.-KAN~\cite{mollaali2025kan} & $0.397 \pm 0.117$ & $-0.091 \pm 0.044$ & $0.608 \pm 0.044$ & $0.0791 \pm 0.0038$ \\
    PI-CP (Raw Residual) & $0.801 \pm 0.017$ & --- & $0.872 \pm 0.014$ & $0.0672 \pm 0.0022$ \\
    \midrule
    \multicolumn{5}{@{}l@{}}{\textit{Bayesian and ensemble baselines}} \\
    EKI-DeepONet~\cite{pensoneault2025eki} & $0.656 \pm 0.042$ & $0.991 \pm 0.001$ & $0.705 \pm 0.025$ & $0.0660 \pm 0.0031$ \\
    Deep Ensemble ($5\times$) & $0.777 \pm 0.018$ & $0.992 \pm 0.000$ & $0.858 \pm 0.018$ & $0.0650 \pm 0.0022$ \\
    Rand.-Prior DeepONet + CP~\cite{yang2022randomized} & $0.784 \pm 0.019$ & $0.992 \pm 0.000$ & $0.863 \pm 0.008$ & $0.0743 \pm 0.0020$ \\
    $\alpha$-VI DeepONet + CP~\cite{lone2026alphavi} & $0.617 \pm 0.025$ & $0.990 \pm 0.001$ & $0.677 \pm 0.021$ & $0.0743 \pm 0.0020$ \\
    B-DeepONet + CP~\cite{lin2023bdeeponet} & $0.633 \pm 0.047$ & $0.965 \pm 0.005$ & $0.693 \pm 0.016$ & $0.0792 \pm 0.0049$ \\
    \midrule
    \multicolumn{5}{@{}l@{}}{\textit{Proposed methods}} \\
    PR-Conformal-DeepONet & $\mathbf{0.980} \pm 0.002$ & $0.999 \pm 0.000$ & $\mathbf{0.891} \pm 0.013$ & $0.0376 \pm 0.0005$ \\
    PR-Conformal + TT-BPU & $\mathbf{0.980} \pm 0.002$ & $\mathbf{1.000} \pm 0.000$ & $\mathbf{0.891} \pm 0.013$ & $\mathbf{0.0296} \pm 0.0004$ \\
    \bottomrule
  \end{tabularx}
\end{table}

\begin{figure}[tb]
  \centering
  \includegraphics[width=\textwidth]{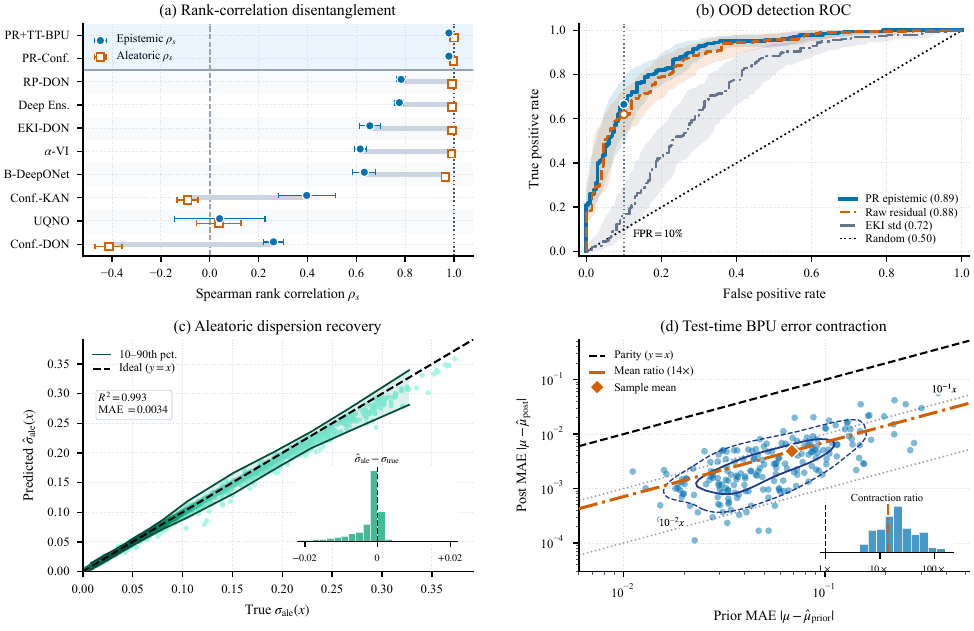}
  \caption{Disentanglement, OOD detection, and BPU contraction on B1. (a) Five-seed epistemic and aleatoric Spearman correlations. (b) Purely epistemic receiver operating characteristic curves ($95\%$ CIs). (c) Recovered $\sigale$ vs.\ true dispersion. (d) Prior-to-post BPU error contraction.}
  \label{fig:disentangle_ttbpu}
\end{figure}

Beyond marginal coverage, Table~\ref{tab:disentangle} and Figure~\ref{fig:disentangle_ttbpu} examine whether each model separates physical noise from surrogate bias. Single-trajectory quantile wrappers exhibit near-zero aleatoric rank correlation even with exact test-time $\sigma_{\mathrm{noise}}$, because pinball loss confounds spatial gradients with random scatter. By contrast, our decoupled dispersion equations recover the true physical spread nearly exactly, while resolvent residuals closely track true surrogate error (Table~\ref{tab:disentangle}, Figure~\ref{fig:disentangle_ttbpu}(a),(c)). This structural separation substantially lowers Gaussian CRPS relative to baselines, and Joint-BPU contracts OOD mean error by an order of magnitude without solution labels (Figure~\ref{fig:disentangle_ttbpu}(d)).

This separated epistemic signal also supports reliable OOD detection without input-spectrum features (Table~\ref{tab:disentangle}, Figure~\ref{fig:disentangle_ttbpu}(b)). Equally weighting standardized $\lVert \sigllla \rVert_{L^2(\Omega)}$ and $\lVert \rtilde \rVert_{H^1_0(\Omega)}$ achieves the highest OOD detection AUROC among purely epistemic comparators and improves low-false-positive sensitivity over raw residuals. Raw residuals flag roughness primarily through $k^2$ high-pass sensitivity, which weakens error tracking and degrades OOD calibration; optional input-tail monitoring further strengthens detection (Appendix~S2.1).

\subsection{Component Ablations, Empirical Score Drift, and Nonlinear Closure}
\label{sec:ablations}

\begin{table}[tbp]
  \centering
  \caption{Ablations, score drift, and subgrid floor sweep (target $90\%$ at $1-\gamma=95\%$, 5 random seeds). Best per column in Panels~(a) and~(b1) is bold.}
  \label{tab:ablation}
  \footnotesize
  \setlength{\tabcolsep}{3pt}
  \renewcommand{\arraystretch}{1.04}
  \par\vspace{4pt}
  \par{\raggedright\textbf{(a) Component ablation on Benchmark B1}\par\vspace{2pt}}
  \begin{tabularx}{\textwidth}{@{}>{\raggedright\arraybackslash}Xccccc@{}}
    \toprule
    \relax & ID & \multicolumn{2}{c}{OOD-Corr} & \multicolumn{2}{c}{OOD-Comp} \\
    \cmidrule(lr){2-2} \cmidrule(lr){3-4} \cmidrule(lr){5-6}
    Variant & Cov (\%) & Cov (\%) & Wink $\downarrow$ & Cov (\%) & Wink $\downarrow$ \\
    \midrule
    \multicolumn{6}{@{}l@{}}{\textit{Score components}} \\
    $\sigale$ only & $90.5 \pm 3.4$ & $82.0 \pm 2.8$ & $0.947 \pm 0.047$ & $99.5 \pm 0.8$ & $2.782 \pm 0.160$ \\
    $\sigale + \sigllla$ & $90.9 \pm 2.9$ & $91.0 \pm 2.4$ & $0.788 \pm 0.022$ & $98.3 \pm 1.5$ & $1.748 \pm 0.085$ \\
    $\sigale + \sigllla + r_{\Phi,\mu}$ (Raw) & $90.6 \pm 2.2$ & $95.8 \pm 1.5$ & $1.184 \pm 0.058$ & $91.9 \pm 3.1$ & $1.301 \pm 0.093$ \\
    PR ($\sigale + \sigllla + \rtilde$, no SR) & $90.8 \pm 0.7$ & $91.1 \pm 2.4$ & $0.385 \pm 0.008$ & $88.6 \pm 1.6$ & $0.778 \pm 0.048$ \\
    \midrule
    \multicolumn{6}{@{}l@{}}{\textit{Calibration kernel}} \\
    SR + Unweighted ($h \to \infty$) & $89.9 \pm 2.4$ & $91.0 \pm 2.1$ & $0.258 \pm 0.007$ & $91.4 \pm 1.8$ & $0.676 \pm 0.032$ \\
    SR + Raw Kernel ($n_{\min}=1$) & $91.3 \pm 2.5$ & $93.7 \pm 2.2$ & $0.261 \pm 0.007$ & $90.8 \pm 2.2$ & $0.668 \pm 0.029$ \\
    \midrule
    \multicolumn{6}{@{}l@{}}{\textit{Full framework and test-time adaptation}} \\
    PR-Conformal (PR-SR, $\mathcal{O}(M\log M)$) & $90.4 \pm 2.4$ & $92.1 \pm 1.5$ & $0.258 \pm 0.009$ & $90.9 \pm 1.8$ & $0.674 \pm 0.035$ \\
    PR-Conformal + TT-BPU (Joint-BPU, $\mathcal{O}(r^3)$) & $91.6 \pm 2.7$ & $92.5 \pm 2.2$ & $\mathbf{0.221} \pm 0.008$ & $91.6 \pm 2.6$ & $\mathbf{0.655} \pm 0.022$ \\
    \bottomrule
  \end{tabularx}
  \par\vspace{5pt}
  \par{\raggedright\textbf{(b1) Marginal vs.\ conditional score drift}\par\vspace{2pt}}
  \begin{tabularx}{\textwidth}{@{}>{\raggedright\arraybackslash}Xcccc@{}}
    \toprule
    Score Variant & B1 $d_{\mathrm{KS}}^{\mathrm{marg}} \downarrow$ & B1 $\widehat{\Delta}_{\mathrm{KS}}^{\mathrm{cond}} \downarrow$ & B1 $\widehat{\Delta}_{W_1}^{\mathrm{cond}} \downarrow$ & B4 $\widehat{\Delta}_{\mathrm{KS}}^{\mathrm{cond}} \downarrow$ \\
    \midrule
    Conf.-DeepONet & $0.493$ & $0.538$ & $7.411$ & $0.997$ \\
    UQNO (FNO) & $0.469$ & $0.684$ & $1.024$ & $0.976$ \\
    PI-CP (Raw) & $0.419$ & $0.529$ & $1.389$ & $0.997$ \\
    PR-Conformal (Unweighted) & $0.080$ & $0.209$ & $0.196$ & $\mathbf{0.421}$ \\
    PR-Conformal (ESS) & $\mathbf{0.071}$ & $0.195$ & $0.179$ & $\mathbf{0.421}$ \\
    PR-Conformal + TT-BPU (ESS) & $0.074$ & $\mathbf{0.152}$ & $\mathbf{0.136}$ & $0.520$ \\
    \bottomrule
  \end{tabularx}
  \par\vspace{5pt}
  \par{\raggedright\textbf{(b2) Subgrid safety-floor sensitivity ($\beta_{\mathrm{alias}}$; ${}^\dagger$default setting)}\par\vspace{2pt}}
  \begin{tabularx}{\textwidth}{@{}>{\centering\arraybackslash}X>{\centering\arraybackslash}X>{\centering\arraybackslash}X>{\centering\arraybackslash}X>{\centering\arraybackslash}X@{}}
    \toprule
    \multicolumn{3}{c}{1D (B1, B2)} & \multicolumn{2}{c}{2D (B4)} \\
    \cmidrule(lr){1-3} \cmidrule(lr){4-5}
    $\beta_{\mathrm{1D}}$ & B1 Cov (\%) & B2 Cov (\%) & $\beta_{\mathrm{2D}}$ & B4 Cov (\%) / Wink $\downarrow$ \\
    \midrule
    $0.000$ & $91.8\%$ & $90.8\%$ & $0.00$ & $89.1\%$ / $0.228$ \\
    $0.035$ & $92.0\%$ & $91.0\%$ & $0.10$ & $93.6\%$ / $0.253$ \\
    $0.070^\dagger$ & $92.5\%$ & $90.7\%$ & $0.20$ & $96.6\%$ / $0.311$ \\
    $0.140$ & $92.0\%$ & $90.4\%$ & $0.25^\dagger$ & $97.3\%$ / $0.342$ \\
    $0.250$ & $91.7\%$ & $90.2\%$ & $0.30$ & $97.2\%$ / $0.372$ \\
    --- & --- & --- & $0.40$ & $97.8\%$ / $0.443$ \\
    \bottomrule
  \end{tabularx}
\end{table}

To identify which components explain these gains, Table~\ref{tab:ablation}(a) isolates each module on Benchmark~B1. Using $\sigale$ alone leads to severe OOD under-coverage, whereas LLLA alone yields overly wide intervals. Consistent with Lemma~\ref{lem:spectral_amp}, raw PDE residuals amplify quadratically under differentiation and severely inflate OOD-Corr Winkler scores. Replacing raw residuals with DST Poisson resolvents within an otherwise identical conformal pipeline lowers OOD-Corr Winkler scores more than threefold while restoring near-nominal coverage, isolating the benefit of energy-norm preconditioning. Under compound shift, resolvent-only coverage dips slightly below nominal, clarifying why spectral refinement and ESS-floored calibration are needed for full calibration, while joint BPU produces the narrowest intervals.

To verify how closely the constant-coefficient DST resolvent approximates an exact coefficient-aware energy-dual norm, Table~\ref{tab:oracle_dual} compares raw $L^2$ residuals, single-step and multi-step DST resolvents, sparse solves $\calL_{\tilde{\mathbf{A}}}^{-1} r_{\tilde{\mathbf{A}}}$, and an oracle $\mathbf{A}$-weighted energy-dual norm $\lVert r \rVert_{H^{-1}_{\mathbf{A}}} := \sqrt{\langle r, \calL_{\mathbf{A}}^{-1} r \rangle}$. Here true $\mathbf{A}$ and $\lVert r \rVert_{H^{-1}_{\mathbf{A}}}$ serve strictly as a retrospective evaluation reference and never enter training, tuning, or deployable test-time scores. Across $2\times$ to $50\times$ contrast and rough correlation lengths (Panel~(a)), multi-step DST maintains bounded error-ratio spreads and achieves oracle-comparable error tracking. On five-seed Benchmark~B1 without SR or BPU (Panel~(b)), three-step DST closely matches the $H^1_0$ rank tracking and OOD-Corr sharpness of the exact oracle without variable-coefficient linear assembly. Deployable spline solves $\calL_{\tilde{\mathbf{A}}}^{-1} r_{\tilde{\mathbf{A}}}$ also match the oracle within a maximum relative discrepancy of $2.3\times 10^{-4}$ across $\rho_s$ and Winkler-score metrics, because $S=64$ clean cubic-spline sensors on $M=128$ grids satisfy Proposition~\ref{prop:perturb}(ii) observability.

Extending this comparison to two dimensions (Table~\ref{tab:oracle_dual}(c)), we evaluate three regimes sharing the same broadband error-field generator. Under both $4:1$ anisotropy and rough B4-like channels, three-step isotropic DST tracks the variable-coefficient tensor oracle closely with overlapping $95\%$ bootstrap CIs, while avoiding the wide spreads of raw $L^2$ residuals. On $64\times 64$ two-dimensional grids, three-step DST runs roughly $18\times$ faster per field than sparse direct solves.

\begin{table}[tbp]
  \centering
  \caption{Retrospective comparison against the oracle energy-dual norm $\lVert r \rVert_{H^{-1}_{\mathbf{A}}}$ (evaluation reference only; true $\mathbf{A}$ never enters deployment): (a) 1D contrast sweep ($100$ fields/cell); (b) five-seed B1 isolation without SR/BPU (best deployable $\rho_s$ bold); (c) 2D $32\times 32$ anisotropic regimes ($50$ fields/regime).}
  \label{tab:oracle_dual}
  \footnotesize
  \setlength{\tabcolsep}{3.5pt}
  \renewcommand{\arraystretch}{1.04}
  \par\vspace{4pt}
  \par{\raggedright\textbf{(a) Controlled 1D contrast and correlation-length sweep (ratio spread $\downarrow$; $\rho_s$ vs.\ $\lVert e \rVert_{H^1_0} \uparrow$)}\par\vspace{2pt}}
  \begin{tabularx}{\textwidth}{@{}>{\raggedright\arraybackslash}Xccccc@{}}
    \toprule
    Contrast & $\ell$ & Raw $L^2$ & DST ($K=1$) & DST ($K=3$ / $5^\dagger$) & Oracle $H^{-1}_{\mathbf{A}}$ \\
    \midrule
    $2\times$ $[0.75, 1.50]$ & $0.45$ & $3.7$ ($0.742$) & $1.47$ ($0.899$) & $1.03$ ($0.999$) & $1.22$ ($0.971$) \\
    $10\times$ $[0.25, 2.50]$ & $0.45$ & $3.0$ ($0.646$) & $2.88$ ($0.715$) & $1.64$ ($0.889$) & $1.81$ ($0.861$) \\
    $10\times$ $[0.25, 2.50]$ & $0.15$ & $3.0$ ($0.781$) & $2.24$ ($0.896$) & $1.60$ ($0.956$) & $1.65$ ($0.948$) \\
    $50\times$ $[0.10, 5.00]^\dagger$ & $0.45$ & $4.7$ ($0.623$) & $2.87$ ($0.696$) & $1.68$ ($0.896$) & $1.89$ ($0.848$) \\
    $50\times$ $[0.10, 5.00]^\dagger$ & $0.15$ & $3.7$ ($0.818$) & $2.75$ ($0.870$) & $1.59$ ($0.956$) & $1.81$ ($0.929$) \\
    $50\times$ $[0.10, 5.00]^\dagger$ & $0.06$ & $2.2$ ($0.970$) & $1.43$ ($0.981$) & $1.31$ ($0.993$) & $1.29$ ($0.991$) \\
    \bottomrule
  \end{tabularx}
  \par\vspace{5pt}
  \par{\raggedright\textbf{(b) Five-seed Benchmark B1 surrogate isolation without SR or BPU}\par\vspace{2pt}}
  {\setlength{\tabcolsep}{2pt}
  \begin{tabularx}{\textwidth}{@{}>{\raggedright\arraybackslash}Xcccc@{}}
    \toprule
    Error indicator & $\rho_s$ ($\lVert e \rVert_{H^1_0}$) $\uparrow$ & $\rho_s$ ($\lVert e \rVert_{L^2}$) $\uparrow$ & OOD-Corr Cov / Wink $\downarrow$ & OOD-Comp Cov / Wink $\downarrow$ \\
    \midrule
    Raw $L^2$ residual & $0.801 \pm 0.017$ & $0.508 \pm 0.037$ & $95.8 \pm 1.5$ / $1.184$ & $91.9 \pm 3.1$ / $1.300$ \\
    DST resolvent ($K=1$) & $0.897 \pm 0.010$ & $0.641 \pm 0.030$ & $89.3 \pm 1.7$ / $0.530$ & $92.8 \pm 2.0$ / $1.026$ \\
    DST resolvent ($K=3$) & $\mathbf{0.980} \pm 0.002$ & $\mathbf{0.775} \pm 0.019$ & $91.1 \pm 2.4$ / $0.385$ & $88.6 \pm 1.6$ / $0.778$ \\
    Spline solve $\calL_{\tilde{\mathbf{A}}}^{-1} r_{\tilde{\mathbf{A}}}$ & $0.972 \pm 0.002$ & $0.752 \pm 0.019$ & $94.3 \pm 1.4$ / $0.370$ & $89.2 \pm 1.9$ / $0.745$ \\
    \midrule
    Oracle $H^{-1}_{\mathbf{A}}$ (true $\mathbf{A}$) & $0.972 \pm 0.002$ & $0.752 \pm 0.019$ & $94.3 \pm 1.4$ / $0.370$ & $89.3 \pm 1.9$ / $0.745$ \\
    \bottomrule
  \end{tabularx}}
  \par\vspace{5pt}
  \par{\raggedright\textbf{(c) Controlled 2D anisotropic regimes ($32\times 32$; ratio spread $\downarrow$; $\rho_s$ with $95\%$ CI vs.\ $\lVert e \rVert_{H^1_0} \uparrow$)}\par\vspace{2pt}}
  \begin{tabularx}{\textwidth}{@{}>{\raggedright\arraybackslash}Xccccc@{}}
    \toprule
    2D regime & $\ell$ & Raw $L^2$ & DST ($K=1$) & DST ($K=3$) & Oracle $H^{-1}_{\mathbf{A}}$ \\
    \midrule
    Moderate isotropic ($a_y/a_x=1.00$) & $0.25$ & $2.61$ ($0.505$) & $1.21$ ($0.985$) & $1.02$ ($0.999$) & $1.10$ ($0.995$) \\
    \quad\textit{Bootstrap $95\%$ CI for $\rho_s$} & & $[0.250, 0.715]$ & $[0.957, 0.993]$ & $[0.995, 1.000]$ & $[0.981, 0.998]$ \\
    \addlinespace[2pt]
    High anisotropy ($a_y/a_x=0.25$) & $0.20$ & $2.33$ ($0.532$) & $1.27$ ($0.975$) & $1.10$ ($0.994$) & $1.12$ ($0.994$) \\
    \quad\textit{Bootstrap $95\%$ CI for $\rho_s$} & & $[0.266, 0.724]$ & $[0.941, 0.987]$ & $[0.981, 0.998]$ & $[0.980, 0.997]$ \\
    \addlinespace[2pt]
    Rough channels ($a_y/a_x=0.50$) & $0.12$ & $3.44$ ($0.528$) & $2.09$ ($0.789$) & $1.37$ ($0.951$) & $1.48$ ($0.923$) \\
    \quad\textit{Bootstrap $95\%$ CI for $\rho_s$} & & $[0.267, 0.726]$ & $[0.599, 0.905]$ & $[0.890, 0.976]$ & $[0.824, 0.966]$ \\
    \bottomrule
  \end{tabularx}
\end{table}

Complementing these ablations, Panels~(b1)--(b2) of Table~\ref{tab:ablation} verify statistical stability and subgrid safety. Normalized resolvent scores reduce both marginal and conditional Kolmogorov--Smirnov and Wasserstein-$1$ ($W_1$) drift relative to baselines (Proposition~\ref{prop:score_drift}), keeping total-variation bounds informative under shift (Table~\ref{tab:ablation}(b1)). In addition, $\widehat{\delta}_a$ tracks discretization error without labels, and subgrid floors stabilize coarse 2D grids (Table~\ref{tab:ablation}(b2)). Second-order closure lowers Monte Carlo bias (Figure~\ref{fig:theory_verify}(c)), while damped Newton BPU keeps discrete energy non-increasing on $100\%$ of fields (Figure~\ref{fig:theory_verify}(d) and Appendix Table~S1).

\subsection{High-Contrast Anisotropic Darcy--Reaction and Computational Efficiency}
\label{sec:exp_b4_eff}

\begin{table}[tbp]
  \centering
  \caption{Benchmark~B4 (2D Darcy--reaction, $2\%$ noisy sensors, 5 seeds; modes per Section~\ref{sec:exp_setup}): (a) main ID/OOD performance; (b) $8\times 8 \to 4\times 4$ sensor sweep. Best metric with mean coverage $\ge 90\%$ is bold.}
  \label{tab:b4_engineering}
  \footnotesize
  \setlength{\tabcolsep}{3pt}
  \renewcommand{\arraystretch}{1.02}
  \par\vspace{4pt}
  \par{\raggedright\textbf{(a) B4 ID and compound OOD performance ($6\times 6$ sensors)}\par\vspace{2pt}}
  \begin{tabularx}{\textwidth}{@{}>{\raggedright\arraybackslash}Xccccc@{}}
    \toprule
    \relax & \multicolumn{2}{c}{ID ($6\times 6$ clean)} & \multicolumn{3}{c}{Compound OOD ($6\times 6$, $2\%$ noisy)} \\
    \cmidrule(lr){2-3} \cmidrule(lr){4-6}
    Method & Cov (\%) & Wink $\downarrow$ & Cov (\%) & Wink $\downarrow$ & Rel.\ $L^2$ (\%) $\downarrow$ \\
    \midrule
    \multicolumn{6}{@{}l@{}}{\textit{Uncalibrated baseline}} \\
    \relax Deep Ensemble ($5\times$) & $33.2 \pm 3.0$ & $0.079 \pm 0.005$ & $0.1 \pm 0.2$ & $1.838 \pm 0.449$ & $52.59 \pm 7.72$ \\
    \midrule
    \multicolumn{6}{@{}l@{}}{\textit{Conformalized Bayesian and ensemble operators}} \\
    \relax Conformal Ens.\ ($5\times$) & $91.6 \pm 3.9$ & $0.094 \pm 0.006$ & $9.0 \pm 7.6$ & $1.032 \pm 0.241$ & $52.59 \pm 7.72$ \\
    \relax Weighted Conf.\ Ens.\ ($5\times$) & $91.6 \pm 3.7$ & $0.095 \pm 0.006$ & $9.4 \pm 8.1$ & $1.025 \pm 0.234$ & $52.59 \pm 7.72$ \\
    \relax Rand.-Prior DeepONet + CP~\cite{yang2022randomized} & $91.6 \pm 2.6$ & $0.094 \pm 0.005$ & $16.9 \pm 11.9$ & $0.871 \pm 0.108$ & $48.13 \pm 5.67$ \\
    \relax B-DeepONet + CP~\cite{lin2023bdeeponet} & $90.0 \pm 2.9$ & $0.197 \pm 0.010$ & $66.9 \pm 25.8$ & $0.804 \pm 0.062$ & $37.90 \pm 9.27$ \\
    \relax Laplace-DeepONet + CP~\cite{magnani2025linearization} & $89.1 \pm 4.5$ & $0.101 \pm 0.007$ & $3.6 \pm 6.3$ & $1.339 \pm 0.318$ & $55.40 \pm 8.11$ \\
    \midrule
    \multicolumn{6}{@{}l@{}}{\textit{Conformalized quantile and raw-residual operators}} \\
    \relax UQNO (FNO)~\cite{ma2024uqno} & $88.1 \pm 5.4$ & $0.313 \pm 0.039$ & $1.4 \pm 1.9$ & $0.771 \pm 0.061$ & $24.62 \pm 1.65$ \\
    \relax Weighted UQNO (FNO) & $89.4 \pm 4.9$ & $0.314 \pm 0.040$ & $1.4 \pm 1.9$ & $0.769 \pm 0.061$ & $24.62 \pm 1.65$ \\
    \relax Conf.-DeepONet~\cite{moya2025conformalized} & $88.8 \pm 2.7$ & $0.396 \pm 0.012$ & $0.1 \pm 0.2$ & $0.914 \pm 0.059$ & $25.84 \pm 0.94$ \\
    \relax Weighted CQR-DeepONet & $88.6 \pm 2.2$ & $0.394 \pm 0.011$ & $0.2 \pm 0.3$ & $0.912 \pm 0.059$ & $25.84 \pm 0.94$ \\
    \relax Conformalized-KAN~\cite{mollaali2025kan} & $88.5 \pm 5.7$ & $0.402 \pm 0.027$ & $3.4 \pm 2.6$ & $1.228 \pm 0.176$ & $41.60 \pm 4.94$ \\
    \relax PI-CP (Raw) & $88.0 \pm 3.4$ & $0.129 \pm 0.007$ & $0.0 \pm 0.0$ & $2.839 \pm 0.524$ & $55.40 \pm 8.11$ \\
    \midrule
    \multicolumn{6}{@{}l@{}}{\textit{Proposed methods}} \\
    PR-Conformal-FNO & $90.1 \pm 2.3$ & $0.099 \pm 0.006$ & $71.2 \pm 8.0$ & $0.292 \pm 0.016$ & $9.91 \pm 0.69$ \\
    PR-Conformal-DeepONet & $90.6 \pm 2.1$ & $\mathbf{0.077} \pm 0.002$ & $95.7 \pm 1.7$ & $0.374 \pm 0.024$ & $12.11 \pm 1.67$ \\
    PR-Conformal + TT-BPU & $90.0 \pm 1.2$ & $0.079 \pm 0.003$ & $97.3 \pm 1.5$ & $\mathbf{0.342} \pm 0.027$ & $\mathbf{4.41} \pm 0.06$ \\
    \bottomrule
  \end{tabularx}
  \par\vspace{5pt}
  \par{\raggedright\textbf{(b) B4 OOD sensor-sparsity degradation sweep ($2\%$ noisy sensors)}\par\vspace{2pt}}
  \begin{tabularx}{\textwidth}{@{}>{\raggedright\arraybackslash}Xcccccc@{}}
    \toprule
    \relax & \multicolumn{2}{c}{$8\times 8$ sensors} & \multicolumn{2}{c}{$6\times 6$ sensors} & \multicolumn{2}{c}{$4\times 4$ sensors} \\
    \cmidrule(lr){2-3} \cmidrule(lr){4-5} \cmidrule(lr){6-7}
    Method & Cov (\%) & Wink $\downarrow$ & Cov (\%) & Wink $\downarrow$ & Cov (\%) & Wink $\downarrow$ \\
    \midrule
    Conf.-DeepONet~\cite{moya2025conformalized} & $1.1 \pm 1.7$ & $0.921 \pm 0.145$ & $0.1 \pm 0.2$ & $0.914 \pm 0.059$ & $0.6 \pm 0.7$ & $0.880 \pm 0.081$ \\
    UQNO (FNO)~\cite{ma2024uqno} & $0.0 \pm 0.0$ & $0.997 \pm 0.206$ & $1.4 \pm 1.9$ & $0.771 \pm 0.061$ & $1.1 \pm 2.0$ & $0.894 \pm 0.100$ \\
    PR-Conformal-DeepONet & $96.8 \pm 1.7$ & $0.416 \pm 0.027$ & $95.7 \pm 1.7$ & $0.374 \pm 0.024$ & $99.2 \pm 0.7$ & $0.468 \pm 0.033$ \\
    PR-Conformal + TT-BPU & $97.5 \pm 1.1$ & $\mathbf{0.348} \pm 0.023$ & $97.3 \pm 1.5$ & $\mathbf{0.342} \pm 0.027$ & $94.0 \pm 3.3$ & $\mathbf{0.426} \pm 0.017$ \\
    \bottomrule
  \end{tabularx}
\end{table}

\begin{table}[tbp]
  \centering
  \caption{End-to-end single-CPU runtimes for training, the $1{,}300$-field B1 suite, and $100$-field inference vs.\ reference finite-difference (FD), finite-volume (FV), and $200\times$ Monte Carlo (MC) solves (5 seeds; modes per Section~\ref{sec:exp_setup}).}
  \label{tab:efficiency}
  \footnotesize
  \setlength{\tabcolsep}{3pt}
  \renewcommand{\arraystretch}{1.02}
  \par\vspace{4pt}
  \par{\raggedright\textbf{(a) End-to-end training and evaluation on the $1{,}300$-field B1 suite}\par\vspace{2pt}}
  \begin{tabularx}{\textwidth}{@{}>{\raggedright\arraybackslash}Xccccc@{}}
    \toprule
    Method & Train & Passes & Overhead & Total (s) $\downarrow$ & Breakdown \\
    \midrule
    \multicolumn{6}{@{}l@{}}{\textit{Uncalibrated baselines}} \\
    Monte Carlo Dropout ($50\times$) & 1 & 50 & None & 16.02 & 1 run + $50\times$ \\
    Deep Ensemble ($5\times$) & 5 & 5 & None & 37.63 & 5 runs + suite \\
    EKI-DeepONet~\cite{pensoneault2025eki} & 1 + EKI & 30 & $\mathcal{O}(J^3)$ & 12.52 & post + suite \\
    \midrule
    \multicolumn{6}{@{}l@{}}{\textit{Conformalized baselines}} \\
    Rand.-Prior DeepONet + CP~\cite{yang2022randomized} & 5 & 5 & Prior + Split $q$ & 53.30 & 5 runs + suite \\
    B-DeepONet + CP~\cite{lin2023bdeeponet} & 2 & 16 & MCMC + Split $q$ & 20.23 & reSGLD + suite \\
    $\alpha$-VI DeepONet + CP~\cite{lone2026alphavi} & 1 & 30 & Variational MC & 10.30 & 1 run + $30\times$ \\
    UQNO (FNO)~\cite{ma2024uqno} & 1 & 1 & Residual quant. & 19.44 & 1 run + suite \\
    Conf.-KAN~\cite{mollaali2025kan} & 1 & 1 & Split quantile & 4.49 & 1 run + suite \\
    Conf.-DeepONet~\cite{moya2025conformalized} & 1 & 1 & Split quantile & 3.44 & 1 run + suite \\
    \midrule
    \multicolumn{6}{@{}l@{}}{\textit{Proposed methods}} \\
    PR-Conformal-FNO & 1 & 1 & $\mathcal{O}(M\log M)$ & 28.70 & 1 FNO + suite \\
    PR-Conformal-DeepONet & 1 & 1 & $\mathcal{O}(M\log M)$ & 16.05 & 10.79 + 0.405/100 \\
    PR-Conformal + TT-BPU & 1 & 1 & $\mathcal{O}(M\log M + r^3)$ & 21.31 & 10.79 + 0.809/100 \\
    \bottomrule
  \end{tabularx}
  \par\vspace{5pt}
  \par{\raggedright\textbf{(b) Per-$100$-field inference vs.\ reference numerical solvers}\par\vspace{2pt}}
  \begin{tabularx}{\textwidth}{@{}>{\raggedright\arraybackslash}Xccc@{}}
    \toprule
    Method / Solver & Regime & Complexity / Type & Time / 100 (s) $\downarrow$ \\
    \midrule
    PR-Conformal-DeepONet & 1D B1 & $\mathcal{O}(M\log M)$ & $0.405$ \\
    PR-Conformal + TT-BPU & 1D B1 & $\mathcal{O}(M\log M + r^3)$ & $0.809$ \\
    PR-Conformal-DeepONet & 2D B4 ($20{\times}20$) & $\mathcal{O}(M\log M)$ & $0.429$ \\
    PR-Conformal + TT-BPU & 2D B4 ($20{\times}20$) & $+5\times\mathcal{O}(r^3)$ & $0.364$ \\
    \midrule
    Ref.\ 1D FD ($M=128$, lin.) & 1D linear & Exact tridiagonal & $0.006$ ($0.005$ mom.) \\
    Ref.\ 1D FD ($M=128$, cub.) & 1D cubic & Exact tridiagonal & $0.090$ ($0.051$ mom.) \\
    Ref.\ 2D FV ($20{\times}20$, B4) & 2D moment PDEs & Sparse direct & $1.17$ ($0.564$ mom.) \\
    Ref.\ 2D FV ($20{\times}20$, B4) & 2D $200\times$ MC & $200\times$ sparse direct & $234.1$ \\
    \bottomrule
  \end{tabularx}
\end{table}

\begin{figure}[tbp]
  \centering
  \includegraphics[width=\textwidth]{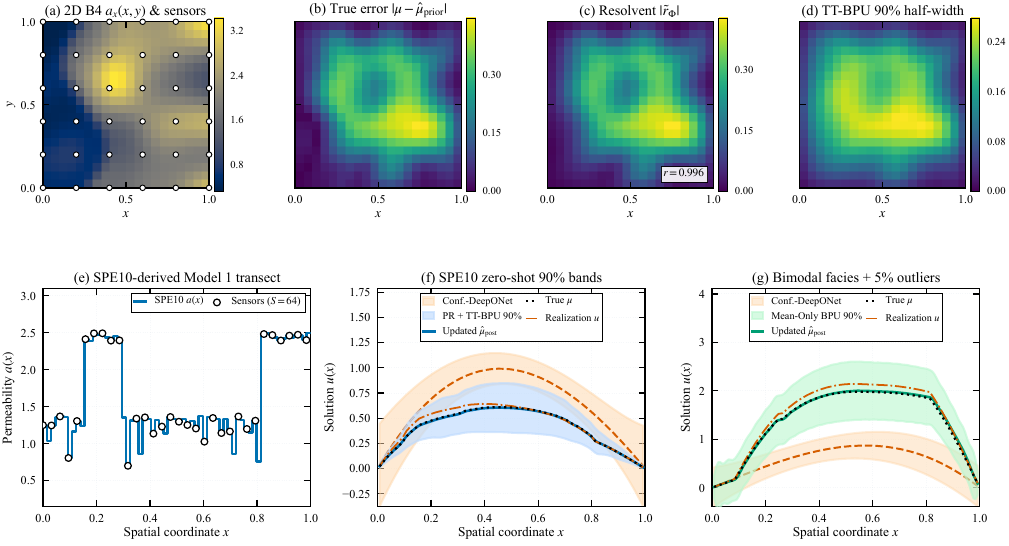}
  \caption{Representative spatial validation on 2D Darcy--reaction (B4) and geological media. (a)--(d) B4 permeability ($6\times 6$ noisy sensors), prior error, DST resolvent, and TT-BPU half-width. (e)--(g) Geological transect, zero-shot $90\%$ bands, and bimodal facies ($5\%$ outliers).}
  \label{fig:2d_spe10}
\end{figure}

In a more demanding two-dimensional engineering regime, Table~\ref{tab:b4_engineering} evaluates Benchmark~B4 under anisotropic channels, cubic reaction, Laplace forcing, and noisy sparse sensors. In this regime, data-driven, raw-residual, and ensemble baselines fall near zero coverage, while FNO stays below $90\%$ because global convolutions spread local sensor noise. By contrast, DeepONet sensors isolate macro-scale permeability and keep PR-Conformal and joint BPU above $90\%$ down to $4\times 4$ grids (five-seed Table~\ref{tab:b4_engineering}(b); $20$-seed at $6\times 6$, Table~\ref{tab:twenty_seed_ci}). Both configurations reduce mean error roughly threefold, with label-free resolvents matching the 2D spatial error pattern (Figure~\ref{fig:2d_spe10}(a)--(d)). A fixed floor $\beta_{\mathrm{alias}} = 0.25$ provides conservative OOD protection at the cost of wider intervals, whereas the adaptive floor $\beta_{\mathrm{alias}}^{\mathrm{adap}}(a)$ remains negligible in distribution and activates under coarse shift (Appendix~S2.3).

Alongside accuracy and coverage, Table~\ref{tab:efficiency} benchmarks end-to-end runtime across surrogates and exact solvers. For Joint-BPU (PR-Conformal~+~TT-BPU), Table~\ref{tab:efficiency}(b) reports the complete per-field pipeline cost (forward pass, LLLA, resolvents, and gated Galerkin updates), remaining within a few milliseconds per field across both 1D and 2D regimes. Combining single-pass LLLA with three-step DST refinement, PR-Conformal-DeepONet trains and evaluates faster than UQNO, MCMC, deep ensembles, and its FNO counterpart, while incurring modest resolvent overhead compared with lightweight data-driven conformal wrappers. On 2D Benchmark~B4, PR-Conformal and Newton BPU run more than $500\times$ and $600\times$ faster than $200$-sample Monte Carlo, respectively, and remain faster than sparse direct moment-PDE solving across tested grid sizes (Table~\ref{tab:efficiency} and Appendix~S2.3).

\subsection{Operating-Limit Diagnostics, Closure Screening, and Parabolic Extension}
\label{sec:stress_suite}

\begin{table}[tbp]
  \centering
  \caption{Operating-limit verification suite (target $90\%$, 5 seeds; modes per Section~\ref{sec:exp_setup}): (a) rotated anisotropy; (b) closure screening (G/L: Gaussian/Laplace; CE: certainty-equivalent; Act.: activation rate; Ung./Gat.: ungated/gated); (c) parabolic extension; (d) sensor aliasing. Best metrics (mean coverage $\ge 90\%$) in (a), (c) are bold.}
  \label{tab:stress_suite}
  \footnotesize
  \setlength{\tabcolsep}{3pt}
  \renewcommand{\arraystretch}{1.03}
  \par\vspace{4pt}
  \par{\raggedright\textbf{(a) 2D spatially rotated tensor B4-Rot ($\mathbf{A}_{xy}\neq 0$, $6\times 6$ sensors)}\par\vspace{2pt}}
  \begin{tabularx}{\textwidth}{@{}>{\raggedright\arraybackslash}Xccc@{}}
    \toprule
    Method & Cov (\%) & Wink $\downarrow$ & Rel.\ $L^2$ (\%) $\downarrow$ \\
    \midrule
    Conf.-DeepONet & $0.0 \pm 0.0$ & $1.080 \pm 0.118$ & $31.14 \pm 2.22$ \\
    UQNO (FNO) & $0.1 \pm 0.2$ & $0.834 \pm 0.089$ & $27.60 \pm 1.35$ \\
    PR-Conformal-DeepONet & $96.1 \pm 2.1$ & $0.342 \pm 0.016$ & $11.93 \pm 1.13$ \\
    PR-Conformal + TT-BPU & $96.1 \pm 2.0$ & $\mathbf{0.316} \pm 0.029$ & $\mathbf{4.50} \pm 0.11$ \\
    \bottomrule
  \end{tabularx}
  \par\vspace{5pt}
  \par{\raggedright\textbf{(b) 1D closure screening ($\chi_{\mathrm{clos}}^{\mathrm{field}} / \chi_{\mathrm{clos,tan}}^{\mathrm{true}} / \widehat{\chi}_{\mathrm{clos}}^{\mathrm{scr}}$, Lemma~\ref{lem:closure_attenuation})}\par\vspace{2pt}}
  \begin{tabularx}{\textwidth}{@{}>{\raggedright\arraybackslash}Xcccc@{}}
    \toprule
    Regime & $\chi_{\mathrm{clos}}^{\mathrm{field}} / \chi_{\mathrm{clos,tan}}^{\mathrm{true}} / \widehat{\chi}_{\mathrm{clos}}^{\mathrm{scr}}$ & Act.: CE$\to$Ung./Gat.\ & Gat.\ Cov (\%) & Gat.\ Wink $\downarrow$ \\
    \midrule
    $c=0.5, \sigma=0.3$ (G) & $0.005$ / $0.005$ / $0.008$ & $100\%$: $0.32\to 0.32/0.32$ & $89.8 \pm 3.0$ & $0.282 \pm 0.009$ \\
    $c=2.0, \sigma=0.6$ (L) & $0.048$ / $0.045$ / $0.277$ & $94\%$: $0.77\to 0.26/0.30$ & $91.2 \pm 4.9$ & $0.523 \pm 0.042$ \\
    $c=5.0, \sigma=0.6$ (L) & $0.072$ / $0.066$ / $1.13$ & $74\%$: $0.98\to 0.22/0.48$ & $90.0 \pm 4.8$ & $0.424 \pm 0.039$ \\
    $c=5.0, \sigma=1.0$ (L) & $0.213$ / $0.174$ / $6.49$ & $16\%$: $2.87\to 0.43/2.63$ & $90.2 \pm 4.8$ & $0.735 \pm 0.081$ \\
    $c=20, \sigma=1.8, a_{\min}=0.05$ & $3.35$ / $1.88$ / $1.7{\times}10^{14}$ & $0\%$: $10.75\to 2.23/10.75$ & $83.8 \pm 4.5$ & $1.015 \pm 0.161$ \\
    \bottomrule
  \end{tabularx}
  \par\vspace{5pt}
  \par{\raggedright\textbf{(c) 1D transient parabolic SPDE}\par\vspace{2pt}}
  \begin{tabularx}{\textwidth}{@{}>{\raggedright\arraybackslash}Xcc@{}}
    \toprule
    Method & Cov (\%) & Wink $\downarrow$ \\
    \midrule
    CQR-Aleatoric & $99.2 \pm 0.7$ & $1.095 \pm 0.076$ \\
    PI-CP (Raw) & $61.5 \pm 3.2$ & $0.492 \pm 0.021$ \\
    PR-Causal (Mean-Only) & $87.7 \pm 3.6$ & $0.408 \pm 0.020$ \\
    PR-Conformal (Full Causal) & $90.3 \pm 2.5$ & $\mathbf{0.344} \pm 0.012$ \\
    \midrule
    Theorem~\ref{thm:parabolic_equiv} Ratio ($\le 1$) & $100.0\%$ valid & max $0.186$ \\
    \bottomrule
  \end{tabularx}
  \par\vspace{5pt}
  \par{\raggedright\textbf{(d) Sparse-sensor aliasing breakdown ($S=16$) and partial restoration ($S=32, 48$)}\par\vspace{2pt}}
  \begin{tabularx}{\textwidth}{@{}>{\raggedright\arraybackslash}Xccccc@{}}
    \toprule
    OOD Permeability / Sensor Regime & $\widehat{\delta}_a$ & $\lVert a - \tilde{a} \rVert_{L^\infty}$ & Rel.\ $L^2$ (\%) $\downarrow$ & OOD Cov (\%) & OOD Wink $\downarrow$ \\
    \midrule
    \multicolumn{6}{@{}l@{}}{\textit{Aliasing breakdown ($S=16$ sensors)}} \\
    Standard rough OOD ($S=16$ uniform) & $0.698$ & $0.283$ & $2.64$ & $75.9 \pm 6.4$ & $0.265$ \\
    Hidden channel ($x_{\mathrm{mid}}=7.5/15$) & $0.698$ & $1.031$ & $2.59$ & $77.5 \pm 3.2$ & $0.268$ \\
    Micro-roughness ($\ell_{\mathrm{sub}}=0.025, S=16$) & $0.881$ & $1.016$ & $6.45$ & $26.4 \pm 3.1$ & $0.407$ \\
    Nullspace wave ($\sin 15\pi x, S=16$) & $0.698$ & $0.979$ & $21.82$ & $0.0 \pm 0.0$ & $2.007$ \\
    Nullspace + jittered sensors ($S=16$) & $0.986$ & $1.486$ & $22.41$ & $0.0 \pm 0.0$ & $2.130$ \\
    \midrule
    \multicolumn{6}{@{}l@{}}{\textit{Partial restoration with denser sensors}} \\
    Nullspace wave ($\sin 15\pi x$) at $S=32$ & $0.780$ & $0.249$ & $6.02$ & $58.9 \pm 6.5$ & $0.398$ \\
    Nullspace wave ($\sin 15\pi x$) at $S=48$ & $0.315$ & $0.130$ & $2.99$ & $80.7 \pm 3.5$ & $0.289$ \\
    \bottomrule
  \end{tabularx}
\end{table}

\begin{figure}[tb]
  \centering
  \includegraphics[width=\textwidth]{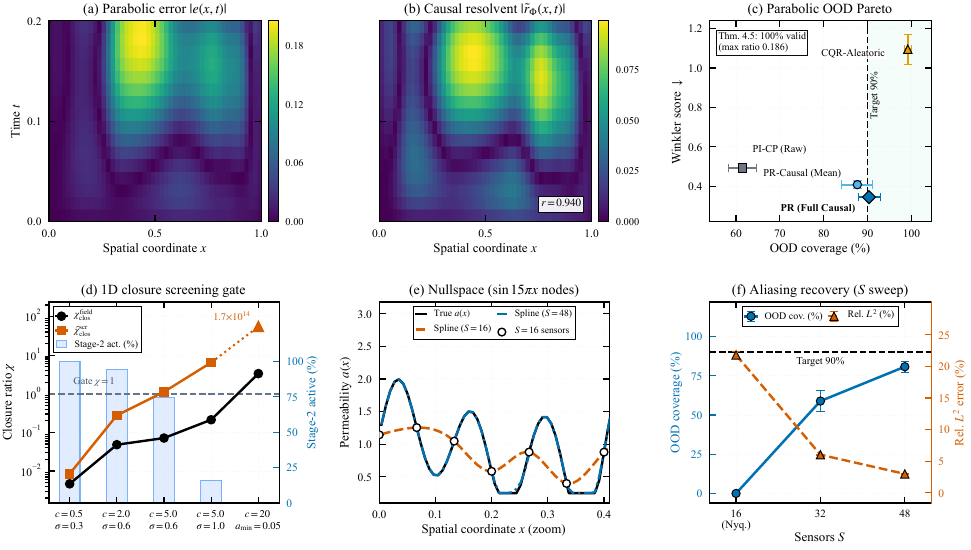}
  \caption{Operating-limit diagnostics. (a)--(c) Transient parabolic OOD error, causal resolvent (Theorem~\ref{thm:parabolic_equiv}), and coverage--Winkler-score front. (d) Closure ratio $\chi_{\mathrm{clos}}^{\mathrm{field}}$ vs.\ gate $\widehat{\chi}_{\mathrm{clos}}^{\mathrm{scr}}$ across $\chi=1$. (e)--(f) Nullspace blind spot ($\sin 15\pi x$) at $S=16$ vs.\ $S=48$ and recovery.}
  \label{fig:operating_limits}
\end{figure}

To map the boundaries of reliable deployment, Table~\ref{tab:stress_suite} examines structural extensions, nonlinear intensity, and sparse sensing. Before evaluating those operating limits, we verify in Appendix Table~S2(a) that Block-KFAC LLLA~\eqref{eq:llla_var} matches unfactored Gauss--Newton and full-KFAC on Benchmark~B1. Across structural extensions, rotated off-diagonal tensors ($\mathbf{A}_{xy} \neq 0$) preserve calibration under contractive $\bar{a}_0^\star = 2.05$ (Panel~(a) and Appendix Table~S2(b)), while on transient parabolic flows all test cases satisfy Theorem~\ref{thm:parabolic_equiv}, restoring nominal OOD coverage and sharpening bands relative to mean-only and raw-residual baselines (Panel~(c) and Figure~\ref{fig:operating_limits}(a)--(c)).

Turning to nonlinear stability, Panel~(b), Figure~\ref{fig:operating_limits}(d), and five-seed 2D discrete Sobolev--Green checks test closure safety as stiffness grows. In 1D, second-order closure improves accuracy whenever $\chi_{\mathrm{clos}}^{\mathrm{field}} < 1$. The screening gate $\widehat{\chi}_{\mathrm{clos}}^{\mathrm{scr}}(a)$ bounds exact and $c \ge 2$ Monte Carlo ratios on every test field and deactivates smoothly under strong nonlinearity. In 2D, the discrete Green's gate preserves $100\%$ safety across all tested fields, reverting conservatively on coarse noisy B4 while activating on well-resolved cubic fields (Appendix~S2.2).

Next, Panel~(d) and Figure~\ref{fig:operating_limits}(e)--(f) isolate sensor sparsity and subgrid aliasing limits. When a high-frequency sub-Nyquist permeability wave ($\sin 15\pi x$) oscillates between sensor locations and vanishes at all $S=16$ sensor nodes, spline reconstruction misses the unobserved oscillation and OOD coverage drops to zero. Increasing sensor density to $S=32$ and $S=48$ progressively resolves the wave and improves coverage, although coverage still remains below the nominal target at $S=48$ (Table~\ref{tab:stress_suite}(d)).

Turning to metadata sensitivity, forcing-misspecification sweeps on Benchmark~B1 probe robustness to imperfect test-time forcing (Appendix~S2.3). Under moderate amplitude error ($\pm 25\%$), mode truncation, $+10\%$ source bias, or spectral-tail tuning, PR-Conformal maintains calibration more reliably than Conformalized-\allowbreak DeepONet. With a fixed unobserved $\hat{\sigma}_{\mathrm{noise}}$, it still retains near-$90\%$ coverage under correlation shifts. However, an unobserved $3\times$ jump in forcing amplitude causes every method to under-cover, because static permeability sensors carry no forcing-amplitude information.

To isolate pure forcing-shape shifts (Definition~\ref{def:shift}(iii)) without metadata error, we evaluate a separate five-seed isolated forcing-shape (FS) shift protocol, B2-FS (Table~\ref{tab:b2_fs}). This controlled forcing-shape experiment is distinct from the compound B2 OOD benchmark reported in Tables~\ref{tab:main_coverage}(b) and~\ref{tab:twenty_seed_ci}. Holding permeability and noise amplitude fixed at ID values across $400$ test fields per seed, B2-FS shifts independent symmetric weights $\zeta_k$ from Gaussian ID ($\kappa_4 = 3$) to the unit-variance Laplace boundary ($\kappa_4 = 6$ and $\kappa_6 = 90$). Both PR-Conformal and Joint-BPU preserve calibration at the Laplace boundary without triggering nonlinear closure, delivering substantially sharper bands than raw-residual physics-informed conformal prediction (PI-CP) and Conformalized-\allowbreak DeepONet (Table~\ref{tab:b2_fs}).

Finally, we test independent symmetric Student-$t_5$ weights standardized to zero mean and unit variance via $\zeta_k \sim \sqrt{3/5}\,t_5$ ($\kappa_4 = 9$ and $\kappa_6 = \infty$). This Student-$t_5$ experiment is an empirical stress test outside the sixth-moment assumptions of Lemma~\ref{lem:closure_attenuation}, rather than an extension of its theoretical closure guarantee. Even under these heavy tails, both PR-Conformal and Joint-BPU remain well calibrated with tight intervals (Table~\ref{tab:b2_fs}), because elliptic smoothing across forcing modes moderates pointwise extremes at ID amplitudes.

\begin{table}[tbp]
  \centering
  \caption{B2-FS: Isolated forcing-shape shift on five-seed B2 ($400$ fields/seed, fixed ID $\ell$ and $\sigma_{\mathrm{noise}}$; separate from compound B2 OOD; standardized Student-$t_5$ outside Lemma~\ref{lem:closure_attenuation}). Best Winkler score with mean coverage $\ge 90\%$ is bold.}
  \label{tab:b2_fs}
  \footnotesize
  \setlength{\tabcolsep}{4pt}
  \renewcommand{\arraystretch}{1.05}
  \par\vspace{3pt}
  \begin{tabularx}{\textwidth}{@{}>{\raggedright\arraybackslash}Xcccccc@{}}
    \toprule
    \relax & \multicolumn{2}{c}{Gaussian ID ($\kappa_4=3$)} & \multicolumn{2}{c}{Laplace boundary ($\kappa_4=6$)} & \multicolumn{2}{c}{Student-$t_5$ stress ($\kappa_4=9$)} \\
    \cmidrule(lr){2-3} \cmidrule(lr){4-5} \cmidrule(lr){6-7}
    Method & Cov (\%) & Wink $\downarrow$ & Cov (\%) & Wink $\downarrow$ & Cov (\%) & Wink $\downarrow$ \\
    \midrule
    Conf.-DeepONet & $89.2 \pm 3.6$ & $0.445 \pm 0.029$ & $89.3 \pm 1.9$ & $0.450 \pm 0.027$ & $89.1 \pm 2.7$ & $0.451 \pm 0.032$ \\
    PI-CP (Raw) & $91.0 \pm 2.7$ & $0.350 \pm 0.009$ & $91.1 \pm 1.1$ & $0.357 \pm 0.012$ & $91.2 \pm 1.2$ & $0.357 \pm 0.012$ \\
    PR-Conformal & $91.9 \pm 2.3$ & $0.158 \pm 0.004$ & $91.9 \pm 1.4$ & $0.176 \pm 0.009$ & $92.8 \pm 2.4$ & $0.171 \pm 0.011$ \\
    Joint-BPU & $92.2 \pm 2.7$ & $\mathbf{0.150} \pm 0.005$ & $92.2 \pm 1.4$ & $\mathbf{0.168} \pm 0.010$ & $93.2 \pm 2.3$ & $\mathbf{0.163} \pm 0.012$ \\
    \bottomrule
  \end{tabularx}
\end{table}

\subsection{Discontinuous Facies Adaptation and Geological Permeability Validation}
\label{sec:spe10_bpu}

\begin{table}[tbp]
  \centering
  \caption{Zero-shot geological transfer and discontinuous adaptation (target $90\%$; modes per Section~\ref{sec:exp_setup}; Full Joint TT-BPU = Joint-BPU, Mean-Only BPU = Mean-BPU, Guarded TT-BPU = Guarded-BPU): (a) 20-seed SPE10 transects and layers ($[0.25, 2.50]$); (b1)--(b2) 5-seed bimodal facies with outliers and B3 guarding. The lowest calibrated Winkler score (mean coverage $\ge 90\%$) and (a) Rel.\ $L^2$ error are bold.}
  \label{tab:spe10_bpu}
  \footnotesize
  \setlength{\tabcolsep}{3pt}
  \renewcommand{\arraystretch}{1.03}
  \par\vspace{4pt}
  \par{\raggedright\textbf{(a) SPE10-derived Model~1 geological OOD benchmark (simulated 1D SPDEs; 20 seeds, $S=64$, $[0.25, 2.50]$)}\par\vspace{2pt}}
  \begin{tabularx}{\textwidth}{@{}>{\raggedright\arraybackslash}Xcccc@{}}
    \toprule
    Method & Rel.\ $L^2$ (\%) $\downarrow$ & Cov (\%) & $95\%$ Cluster CI & Wink $\downarrow$ \\
    \midrule
    \multicolumn{5}{@{}l@{}}{\textit{20-Layer Stratified Transects ($N=160$, $3{,}200$ evals)}} \\
    Conf.-DeepONet~\cite{moya2025conformalized} & $108.66 \pm 10.05$ & $0.1 \pm 0.4$ & $[0.0, 0.5]\%$ & $4.785 \pm 0.473$ \\
    PI-CP (Raw Residual) & $128.19 \pm 16.48$ & $1.4 \pm 1.3$ & $[0.3, 2.9]\%$ & $3.073 \pm 0.609$ \\
    PR-Conformal-DeepONet & $13.66 \pm 1.65$ & $100.0 \pm 0.1$ & $[99.8, 100.0]\%$ & $0.659 \pm 0.084$ \\
    PR-Conformal + TT-BPU & $\mathbf{0.80} \pm 0.01$ & $94.2 \pm 1.9$ & $[91.6, 96.3]\%$ & $\mathbf{0.263} \pm 0.011$ \\
    \midrule
    \multicolumn{5}{@{}l@{}}{\textit{Non-Overlapping Full Layers ($N=20$, $400$ evals)}} \\
    Conf.-DeepONet~\cite{moya2025conformalized} & $108.32 \pm 10.29$ & $0.2 \pm 1.1$ & $[0.0, 1.5]\%$ & $4.641 \pm 0.436$ \\
    PI-CP (Raw Residual) & $128.77 \pm 16.16$ & $2.0 \pm 3.7$ & $[0.0, 5.2]\%$ & $2.975 \pm 0.591$ \\
    PR-Conformal-DeepONet & $12.98 \pm 1.55$ & $100.0 \pm 0.0$ & $[100.0, 100.0]\%$ & $0.700 \pm 0.092$ \\
    PR-Conformal + TT-BPU & $\mathbf{1.70} \pm 0.01$ & $92.7 \pm 4.3$ & $[84.5, 98.0]\%$ & $\mathbf{0.271} \pm 0.050$ \\
    \bottomrule
  \end{tabularx}
  \par\vspace{5pt}
  \par{\raggedright\textbf{(b1) TT-BPU mechanism decomposition (5 seeds)}\par\vspace{2pt}}
  \begin{tabularx}{\textwidth}{@{}>{\raggedright\arraybackslash}Xcccc@{}}
    \toprule
    Adaptation Variant & Rel.\ $L^2$ (\%) $\downarrow$ & LLLA / Epi Ratio & Cov (\%) & Wink $\downarrow$ \\
    \midrule
    \multicolumn{5}{@{}l@{}}{\textit{2D Benchmark B3 OOD ($8\times 8$ sensors)}} \\
    PR-Conformal (No BPU, SR) & $0.45 \pm 0.01$ & $1.000$ / $0.938$ & $92.3 \pm 1.2$ & $0.062 \pm 0.003$ \\
    Cov-Only BPU (shrink $\Sigma_b$) & $1.98 \pm 0.08$ & $0.071$ / $0.118$ & $91.0 \pm 2.3$ & $0.068 \pm 0.003$ \\
    Mean-Only BPU ($\hat{\mu}, \rtilde$) & $0.38 \pm 0.01$ & $1.000$ / $0.996$ & $95.1 \pm 2.1$ & $0.091 \pm 0.006$ \\
    Full Joint TT-BPU & $0.38 \pm 0.01$ & $0.071$ / $0.074$ & $90.0 \pm 2.1$ & $\mathbf{0.058} \pm 0.003$ \\
    Unscaled Guarded TT-BPU & $0.38 \pm 0.01$ & $0.227$ / $0.228$ & $91.4 \pm 1.3$ & $0.080 \pm 0.006$ \\
    Scale-Matched Guarded TT-BPU & $0.38 \pm 0.01$ & $0.227$ / $0.228$ & $91.2 \pm 1.0$ & $0.070 \pm 0.002$ \\
    \midrule
    \multicolumn{5}{@{}l@{}}{\textit{1D Bimodal Facies + $5\%$ Outliers ($S=64$)}} \\
    PR-Conformal (No BPU, SR) & $11.65 \pm 0.32$ & $1.0000$ / $0.954$ & $98.1 \pm 1.3$ & $1.220 \pm 0.051$ \\
    Cov-Only BPU (shrink $\Sigma_b$) & $35.03 \pm 0.96$ & $0.0056$ / $0.287$ & $94.2 \pm 1.4$ & $1.507 \pm 0.036$ \\
    Mean-Only BPU ($\hat{\mu}, \rtilde$) & $2.89 \pm 0.07$ & $1.0000$ / $0.950$ & $98.9 \pm 0.9$ & $\mathbf{1.106} \pm 0.074$ \\
    Full Joint TT-BPU & $2.89 \pm 0.07$ & $0.0056$ / $0.022$ & $86.6 \pm 5.7$ & $0.583 \pm 0.049$ \\
    Unscaled Guarded TT-BPU & $2.89 \pm 0.07$ & $1.0000$ / $0.956$ & $100.0 \pm 0.0$ & $1.771 \pm 0.275$ \\
    Scale-Matched Guarded TT-BPU & $2.89 \pm 0.07$ & $1.0000$ / $0.956$ & $99.9 \pm 0.2$ & $1.550 \pm 0.197$ \\
    \bottomrule
  \end{tabularx}
  \par\vspace{5pt}
  \par{\raggedright\textbf{(b2) 1D bimodal facies sensor-outlier sweep (Cov \% / Wink (Rel.\ $L^2$))}\par\vspace{2pt}}
  \begin{tabularx}{\textwidth}{@{}>{\raggedright\arraybackslash}Xcccc@{}}
    \toprule
    \relax & \multicolumn{2}{c}{$0\%$ Outliers (clean jumps)} & \multicolumn{2}{c}{$2\%$ Outliers} \\
    \cmidrule(lr){2-3} \cmidrule(lr){4-5}
    Adaptation Variant & Cov (\%) & Wink $\downarrow$ (Rel.\ $L^2$) & Cov (\%) & Wink $\downarrow$ (Rel.\ $L^2$) \\
    \midrule
    PR-Conformal (No BPU, SR) & $97.8 \pm 1.8$ & $1.182$ ($11.6\%$) & $97.9 \pm 1.6$ & $1.198$ ($11.7\%$) \\
    Cov-Only BPU (shrink $\Sigma_b$) & $93.6 \pm 1.3$ & $1.478$ ($34.7\%$) & $93.4 \pm 1.2$ & $1.490$ ($34.8\%$) \\
    Mean-Only BPU ($\hat{\mu}, \rtilde$) & $98.8 \pm 1.3$ & $\mathbf{1.069}$ ($2.6\%$) & $98.9 \pm 1.1$ & $\mathbf{1.085}$ ($2.7\%$) \\
    Full Joint TT-BPU & $87.5 \pm 4.7$ & $0.582$ ($2.6\%$) & $86.6 \pm 4.7$ & $0.581$ ($2.7\%$) \\
    Unscaled Guarded TT-BPU & $100.0 \pm 0.0$ & $1.705$ ($2.6\%$) & $100.0 \pm 0.0$ & $1.734$ ($2.7\%$) \\
    Scale-Matched Guarded TT-BPU & $99.9 \pm 0.2$ & $1.493$ ($2.6\%$) & $99.9 \pm 0.2$ & $1.518$ ($2.7\%$) \\
    \midrule
    \relax & \multicolumn{2}{c}{$5\%$ Outliers} & \multicolumn{2}{c}{$10\%$ Outliers} \\
    \cmidrule(lr){2-3} \cmidrule(lr){4-5}
    Adaptation Variant & Cov (\%) & Wink $\downarrow$ (Rel.\ $L^2$) & Cov (\%) & Wink $\downarrow$ (Rel.\ $L^2$) \\
    \midrule
    PR-Conformal (No BPU, SR) & $98.1 \pm 1.3$ & $1.220$ ($11.6\%$) & $98.1 \pm 1.3$ & $1.260$ ($11.6\%$) \\
    Cov-Only BPU (shrink $\Sigma_b$) & $94.2 \pm 1.4$ & $1.507$ ($35.0\%$) & $94.1 \pm 1.7$ & $1.547$ ($35.5\%$) \\
    Mean-Only BPU ($\hat{\mu}, \rtilde$) & $98.9 \pm 0.9$ & $\mathbf{1.106}$ ($2.9\%$) & $99.0 \pm 1.0$ & $\mathbf{1.137}$ ($3.2\%$) \\
    Full Joint TT-BPU & $86.6 \pm 5.7$ & $0.583$ ($2.9\%$) & $84.6 \pm 3.2$ & $0.589$ ($3.2\%$) \\
    Unscaled Guarded TT-BPU & $100.0 \pm 0.0$ & $1.771$ ($2.9\%$) & $100.0 \pm 0.0$ & $1.833$ ($3.2\%$) \\
    Scale-Matched Guarded TT-BPU & $99.9 \pm 0.2$ & $1.550$ ($2.9\%$) & $100.0 \pm 0.0$ & $1.604$ ($3.2\%$) \\
    \bottomrule
  \end{tabularx}
\end{table}

Building on these diagnostics, Table~\ref{tab:spe10_bpu}(b1)--(b2) and Figure~\ref{fig:2d_spe10}(g) test adaptation on sharp piecewise-constant bimodal jumps (outside the smooth Kar\-hu\-nen--Lo\`eve training family) with up to $10\%$ sensor outliers. Because discontinuous jumps violate the smooth covariance structure assumed by joint updates, standard joint BPU over-contracts epistemic scales and dips below nominal coverage (Table~\ref{tab:spe10_bpu}(b1)--(b2)). This behavior shows that mean adaptation and posterior covariance contraction should be decoupled under abrupt structural shifts. Holding prior uncertainty fixed resolves this sensitivity: mean-only BPU substantially lowers mean error while restoring full calibration and achieving the sharpest calibrated bands. Tuning the guard multiplier $\kappa_{\mathrm{guard}}$ on $\calD_{\mathrm{tune}}$ likewise removes guarded over-inflation on B3 and bimodal jumps without OOD solution labels (Appendix~S2.3).

To test zero-shot transfer on realistic subsurface media, Table~\ref{tab:spe10_bpu}(a) and Figure~\ref{fig:2d_spe10}(e)--(f) evaluate $20$-seed Society of Petroleum Engineers Tenth Comparative Solution Project (SPE10) Model~1 transects and non-overlapping full layers~\cite{christie2001spe10} using simulated 1D SPDEs. Across the $20$ random seeds, the $160$ stratified transects and $20$ full layers remain fixed while each seed trains an independent ID surrogate and draws independent forcing and noise realizations. In Table~\ref{tab:spe10_bpu}(a), $95\%$ confidence intervals use a two-stage seed-and-layer cluster bootstrap ($4{,}000$ replicates resampling $20$ seeds and $20$ geological layers as intact clusters; Appendix~S2.3). We first map SPE10 log-permeabilities to $[0.25, 2.50]$ to isolate non-stationary geological geometry. In this setting, Conformalized-\allowbreak DeepONet and raw-residual wrappers suffer severe coverage collapse, whereas PR-Conformal and joint BPU maintain full calibration. Expanding the contrast fivefold to $50\times$ on $[0.10, 5.00]$ without retraining leaves those baselines severely under-covered, while PR-Conformal, mean-only BPU, and joint BPU preserve reliable coverage with over an order-of-magnitude improvement in Winkler score (Table~\ref{tab:spe10_bpu}(a) and Appendix~S2.3).

\section{Discussion and Physical Limitations}
\label{sec:discussion}

Building on the empirical findings in Section~\ref{sec:experiments}, this section connects each theoretical guarantee to its experimental counterpart (Table~\ref{tab:validation_map}), summarizes accuracy--speed trade-offs across deployment modes, distinguishes four guarantee families, and clarifies physical operating limits.

\begin{table}[tbp]
  \centering
  \caption{Theory-to-experiment correspondence and numerical evidence.}
  \label{tab:validation_map}
  \footnotesize
  \setlength{\tabcolsep}{4pt}
  \renewcommand{\arraystretch}{0.99}
  \par\vspace{2pt}
  \begin{tabularx}{\textwidth}{@{}>{\raggedright\arraybackslash}p{0.29\textwidth}>{\raggedright\arraybackslash}p{0.25\textwidth}>{\raggedright\arraybackslash}X@{}}
    \toprule
    Theoretical claim & Empirical evidence & Observed numerical evidence \\
    \midrule
    Raw $k^2$ spectral amplification (Lemma~\ref{lem:spectral_amp}) & Testbed~0, Figure~\ref{fig:theory_verify}(a) & $>10^3\times$ raw residual growth versus $\ell^{-2}$ \\
    \addlinespace[1pt]
    Elliptic resolvent equivalence (Theorem~\ref{thm:elliptic_equiv}) & Testbed~0, Table~\ref{tab:oracle_dual} & Bounded ratio spread and $\rho_s = 0.980$ error tracking \\
    \addlinespace[1pt]
    Spline observability \& aliasing (Proposition~\ref{prop:perturb}) & B4, Table~\ref{tab:stress_suite}(d), Figure~\ref{fig:operating_limits}(e)--(f) & Coverage drops to $0.0\%$ under $S=16$ nullspace aliasing and partially recovers to $80.7\%$ at $S=48$ (still below nominal $90\%$) \\
    \addlinespace[1pt]
    Nonlinear moment closure \& gate (Lemma~\ref{lem:closure_attenuation}) & B2/B4, Figure~\ref{fig:theory_verify}(c), Figure~\ref{fig:operating_limits}(d) & Lower MC bias; safe deactivation across $\chi = 1$ \\
    \addlinespace[1pt]
    Parabolic causal stability (Theorem~\ref{thm:parabolic_equiv}) & Table~\ref{tab:stress_suite}(c), Figure~\ref{fig:operating_limits}(a)--(c) & $90.3\%$ transient OOD coverage with causal tracking \\
    \addlinespace[1pt]
    Finite-width ESS floor (Theorem~\ref{thm:coverage}(i)) & Table~\ref{tab:ablation}(a), ESS ablation & Theorem guarantees finite widths for all five modes; B1 ablation numerically verifies the ESS floor on the reported configurations \\
    \addlinespace[1pt]
    Unweighted exchangeable validity (Theorem~\ref{thm:coverage}(ii-a)) & Table~\ref{tab:ablation}(a), unweighted ablation ($h \to \infty$) & Approximately nominal ID coverage ($89.9 \pm 2.4\%$) in the five-seed unweighted ablation; similarity-weighted ID splits appear in Tables~\ref{tab:main_coverage}, \ref{tab:twenty_seed_ci}, and~\ref{tab:b2_fs} \\
    \addlinespace[1pt]
    Distribution-shift coverage bounds (Theorem~\ref{thm:coverage}(ii-b)) & Tables~\ref{tab:main_coverage}, \ref{tab:twenty_seed_ci}, \ref{tab:ablation}(b1), \ref{tab:b2_fs}--\ref{tab:spe10_bpu} & Near-nominal or conservative DeepONet coverage (B3 Joint-BPU $89.4\%$, B4 $95$--$97\%$); TV~\eqref{eq:tv_bound} covers all five modes, while feature bound~\eqref{eq:holder_cov} covers Theorem~\ref{thm:coverage} prior-LLLA and ungated linear Joint-BPU (excluding Guarded-BPU) \\
    \addlinespace[1pt]
    Monotone Newton BPU descent (Corollary~\ref{cor:nl_ttbpu}) & Figure~\ref{fig:theory_verify}(d), Appendix Table~S1 & Non-increasing discrete energy on $100\%$ of test fields \\
    \addlinespace[1pt]
    Discontinuous variance collapse (Section~\ref{sec:ttbpu_sub}) & Table~\ref{tab:spe10_bpu}(b1)--(b2) & Joint-BPU drops to $86.6\%$ versus $98.9\%$ for Mean-BPU \\
    \bottomrule
  \end{tabularx}
\end{table}

\subsection{Deployment Pareto Frontier and Operator Transferability}
\label{sec:disc_pareto}

Using a single trained DeepONet, PR-Conformal and the decoupled BPU variants trace a practical trade-off between accuracy and runtime. Under smooth shifts, joint BPU yields the narrowest calibrated bands (Tables~\ref{tab:main_coverage} and~\ref{tab:b4_engineering}). When runtime efficiency or outlier robustness is prioritized, PR-Conformal is preferable because it leaves the prior epistemic spread intact. On coarse grids such as B4, replacing fixed subgrid floors $\beta_{\mathrm{alias}}$ with adaptive floors prevents unnecessary interval widening. Under discontinuous jumps or corrupted sensors, mean-only BPU achieves the lowest calibrated Winkler scores, while $\calD_{\mathrm{tune}}$ scale-matching avoids guarded over-inflation without OOD solution labels (Table~\ref{tab:spe10_bpu}). More broadly, the contrast between joint and mean-only updates on bimodal facies (Table~\ref{tab:spe10_bpu}) points to a central deployment principle: more aggressive Bayesian adaptation does not automatically improve reliability under discontinuous structural shifts.

Beyond DeepONet configurations, our moment training, sine resolvents, SR refinement, and ESS calibration operate solely on predicted fields. They therefore transfer directly to FNOs on clean grids and to resolution-independent DeepONets~\cite{bahmani2025res,moya2025conformalized}. On noisy sparse sensors, however, FNOs spread local corruption globally and lack the branch--trunk subspace required for LLLA and Galerkin updates.

\subsection{Guarantee Hierarchy and Physical Operating Limits}
\label{sec:disc_limits}

To place these architectural trade-offs within a clear theoretical scope, our guarantees span four distinct families, summarized in Table~\ref{tab:guarantee_hierarchy}. First, PDE and operator bounds establish two-sided elliptic energy-norm equivalence, nonlinear attenuation, causal parabolic decay, and spline-reconstruction error decompositions (Theorem~\ref{thm:elliptic_equiv}, Lemma~\ref{lem:closure_attenuation}, Theorem~\ref{thm:parabolic_equiv}, Proposition~\ref{prop:perturb}). Second, algorithmic guarantees establish covariance contraction and monotone energy descent for BPU-enabled modes (Theorem~\ref{thm:ttbpu}, Corollary~\ref{cor:nl_ttbpu}) and normalized-bias stability across all five deployment modes (Proposition~\ref{prop:bias_bound}). Third, statistical conformal guarantees establish finite widths and TV shift bounds across all five modes, unweighted exchangeable validity, and feature-drift bound~\eqref{eq:holder_cov} for prior-LLLA modes and ungated linear Joint-BPU excluding Guarded-BPU (Theorem~\ref{thm:coverage}). Fourth, runtime diagnostics (closure screening~\eqref{eq:chi_scr}, indicator $\widehat{\delta}_a$, floor $\beta_{\mathrm{alias}}$, and guard~\eqref{eq:bpu_guard}) serve as practical protections rather than online certificates for unobserved curvature, sensor noise, or forcing misspecification.

\begin{table}[htbp]
  \centering
  \caption{Summary of PDE/operator, algorithmic, statistical, and diagnostic guarantees.}
  \label{tab:guarantee_hierarchy}
  \footnotesize
  \setlength{\tabcolsep}{4pt}
  \renewcommand{\arraystretch}{1.00}
  \par\vspace{2pt}
  \begin{tabularx}{\textwidth}{@{}>{\raggedright\arraybackslash}p{0.20\textwidth}>{\raggedright\arraybackslash}p{0.34\textwidth}>{\raggedright\arraybackslash}X@{}}
    \toprule
    Guarantee family & Results established & Key conditions and scope \\
    \midrule
    PDE and operator & Two-sided elliptic energy-norm equivalence, spline reconstruction error, nonlinear closure, parabolic decay & Uniform ellipticity with $\bar{a}_0 > 0$ (Theorem~\ref{thm:elliptic_equiv}), midpoint $\bar{a}_0^\star$ (Corollary~\ref{cor:fast_dst}), and $\bar{a}_0 > a_{\max}/2$ (Theorem~\ref{thm:parabolic_equiv}); spline observability and closure bounds \\
    \addlinespace[1.2pt]
    Algorithmic adaptation & Linear/nonlinear BPU contraction and monotone descent; normalized-bias stability & Theorem~\ref{thm:ttbpu} and Corollary~\ref{cor:nl_ttbpu} apply to BPU-enabled modes under elliptic/convex steps; Proposition~\ref{prop:bias_bound} spans all five modes \\
    \addlinespace[1.2pt]
    Statistical conformal & Finite width, exchangeable validity (unweighted), TV shift bound~\eqref{eq:tv_bound}, feature-drift bound~\eqref{eq:holder_cov} & ESS floor $m_{\mathrm{eff}} \ge n_{\min}$ and TV~\eqref{eq:tv_bound} span five modes; exchangeable validity requires unweighted calibration; finite-sample guarantees hold for the evaluated measure $\mu_{\mathrm{sp}}$ ($\mu_M$ on deployed grids; continuum limit via Lemma~\ref{lem:mesh_conv}); bound~\eqref{eq:holder_cov} holds for prior-LLLA modes and ungated linear Joint-BPU (excluding Guarded-BPU) \\
    \addlinespace[1.2pt]
    Runtime diagnostics & Closure gate $\widehat{\chi}_{\mathrm{clos}}^{\mathrm{scr}}$, aliasing floor $\beta_{\mathrm{alias}}$, variance-collapse guard & Verified regimes with $\kappa_4 \le 6$, $\kappa_6 \le 90$; practical protection, not an online certificate for unobserved errors \\
    \bottomrule
  \end{tabularx}
\end{table}

Within this scope, four physical limitations govern practical deployment. First, Theorem~\ref{thm:elliptic_equiv} relies on elliptic smoothing and does not cover convection-dominated or shock-forming flows~\cite{krishnapriyan2021failure}. Second, test-time dispersion and Galerkin updates require known forcing metadata $(f, \{\phi_k\}_{k=1}^{K_f}, \sigma_{\mathrm{noise}})$ under amplitude shifts, and closure~\eqref{eq:nl_closure} applies only when $\chi_{\mathrm{clos}}^{\mathrm{true}}(a) < 1$. Third, fixed sensors cannot detect sub-Nyquist nullspace waves online; heavy tails beyond $\kappa_4 \le 6$ and $\kappa_6 \le 90$ exceed the Lemma~\ref{lem:closure_attenuation} closure guarantees under strong forcing, even when elliptic smoothing retains coverage at ID amplitudes. Fourth, DST requires rectangular grids and our SPE10 tests~\cite{christie2001spe10} use simulated 1D SPDEs on $[0.25, 2.50]$ and $[0.10, 5.00]$, leaving unstructured meshes and unclipped 3D contrasts for future work.

\section{Conclusion}
\label{sec:conclusion}

We have presented a resolvent-preconditioned conformal prediction framework for DeepONet surrogates of stochastic partial differential equations under distribution shift. By preconditioning label-free differential residuals with a reference Poisson resolvent and combining moment-decoupled dispersion, single-pass Laplace variance, effective-sample-size-floored calibration, and optional Galerkin updates, the framework delivers finite-width functional bands without out-of-distribution solution labels. Conceptually, this connects classical a posteriori PDE error estimation with distribution-free statistical inference: reliable calibration under physical shift requires measuring residuals in the governing energy norm rather than in raw differential norms.

In practice, separating irreducible physical randomness from reducible approximation error helps practitioners distinguish regimes requiring denser sensing or test-time adaptation from those governed by intrinsic forcing variability, avoiding repeated high-fidelity Monte Carlo solves. Our operating-limit analysis also highlights a broader lesson for scientific machine learning: physics-aware calibration and Bayesian adaptation are complementary rather than interchangeable, and overly aggressive posterior contraction can undermine reliability under discontinuous shifts or unobserved subgrid variability. Extending resolvent-preconditioned uncertainty quantification beyond structured-grid elliptic and parabolic regimes to convection-dominated flows, unstructured meshes, and partially observed forcing processes offers a natural direction for future research.

\section*{Acknowledgments and Funding}
Guang Lin acknowledges the support of the DARPA MATHBAC program under grant number HR0011-26-3-E152; the National Science Foundation (DMS-2533878, DMS-2053746, DMS-2134209, ECCS-2328241, CBET-2347401, and OAC-2311848); the U.S. Department of Energy (DOE) Office of Science Advanced Scientific Computing Research program (DE-SC0023161) and Fusion Energy Sciences program (DE-SC0024583); and the SciDAC LEADS Institute.

\section*{Author Contributions}
Huy Hoang Le (\mbox{\orcid{0009-0009-2138-5468}\,\href{https://orcid.org/0009-0009-2138-5468}{0009-0009-2138-5468}}): Conceptualization, Methodology, Software, Formal analysis, Validation, Investigation, Visualization, Writing -- original draft, Writing -- review \& editing. Kim-Anh Nguyen (\mbox{\orcid{0000-0002-0976-1987}\,\href{https://orcid.org/0000-0002-0976-1987}{0000-0002-0976-1987}}): Conceptualization, Methodology, Formal analysis, Validation, Investigation, Supervision, Project administration, Writing -- review \& editing. Guang Lin (\mbox{\orcid{0000-0003-3408-847X}\,\href{https://orcid.org/0000-0003-3408-847X}{0000-0003-3408-847X}}): Conceptualization, Methodology, Supervision, Funding acquisition, Resources, Writing -- review \& editing.

\section*{Data and Code Availability}
The source code, configuration files, and benchmark data~\cite{christie2001spe10} supporting this study are openly available at \url{https://github.com/HuyHoangLe0201/PR-Conformal-DeepONet}.

\bibliographystyle{unsrt}
{\let\origthebib\thebibliography
\renewcommand{\thebibliography}[1]{\origthebib{#1}\setlength{\itemsep}{2pt}\setlength{\parsep}{0pt}}
\small
\bibliography{references}}

\clearpage
\appendix
\setcounter{section}{0}
\setcounter{subsection}{0}
\setcounter{equation}{0}
\setcounter{table}{0}
\setcounter{figure}{0}
\renewcommand{\thesection}{S\arabic{section}}
\renewcommand{\thesubsection}{S\arabic{section}.\arabic{subsection}}
\renewcommand{\theequation}{S\arabic{equation}}
\renewcommand{\thetable}{S\arabic{table}}
\renewcommand{\thefigure}{S\arabic{figure}}
\renewcommand{\theHsection}{S\arabic{section}}
\renewcommand{\theHequation}{S\arabic{equation}}
\renewcommand{\theHtable}{S\arabic{table}}
\renewcommand{\theHfigure}{S\arabic{figure}}

\begin{center}
  {\Large\bfseries Appendix / Supplementary Material\par}
  \vspace{0.4em}
  {\small Complete mathematical proofs, benchmark specifications, and supplementary diagnostic tables.\par}
\end{center}
\vspace{0.6em}

\section{Complete Mathematical Proofs}
\label{app:proofs}

This section provides complete proofs for the resolvent error bounds (Section~S1.1), moment-decoupled architecture and Galerkin updates (Section~S1.2), and non-exchangeable conformal coverage guarantees (Section~S1.3).

\subsection{Proofs of Resolvent Error Bounds}
\label{app:proofs_resolvent}

\begin{proof}[Proof of Lemma~\ref{lem:closure_attenuation}]
For (i), set $w(\omega) := u(\omega) - \bar{\mu} \in H^1_0(\Omega)$, solving $\calL_{\mathbf{A}} w + c\bigl((\bar{\mu} + w)^3 - \bar{\mu}^3\bigr) = \xi(\omega)$. By $\bigl((a + b)^3 - a^3\bigr)b = b^2[(b + \frac{3}{2}a)^2 + \frac{3}{4}a^2] \ge 0$, testing against $w(\omega)$ drops the cubic term, giving $a_{\min}\lVert w(\omega) \rVert_{H^1_0(\Omega)}^2 \allowbreak \le \lVert \xi(\omega) \rVert_{L^2(\Omega)}\allowbreak\lVert w(\omega) \rVert_{L^2(\Omega)}$. Combining the Poincar\'e inequality $\lambda_1(\Omega)\lVert w(\omega) \rVert_{L^2}^2 \le \lVert w(\omega) \rVert_{H^1_0}^2$ with $\sigma_u^2(x; a) \le \E_\omega[w(x; \omega)^2 \mid a]$ and $\E[\zeta_j\zeta_k] = \delta_{jk}$ yields
\begin{equation*}
\begin{aligned}
  \lVert w(\omega) \rVert_{L^2} &\le \frac{\lVert \xi(\omega) \rVert_{L^2}}{\lambda_1(\Omega)\,a_{\min}},
  \qquad
  \lVert w(\omega) \rVert_{H^1_0} \le \frac{\lVert \xi(\omega) \rVert_{L^2}}{\sqrt{\lambda_1(\Omega)}\,a_{\min}},
  \\ \int_\Omega \sigma_u^2 \, dx &\le \frac{\sigma_{\mathrm{noise}}^2}{\lambda_1(\Omega)^2 a_{\min}^2}\sum_{k=1}^{K_f}\lVert \phi_k \rVert_{L^2}^2,
\end{aligned}
\end{equation*}
while on $\Omega=(0,1)$ the embedding $|w(x;\omega)| \le \frac{1}{2}\lVert w(\omega)\rVert_{H^1_0(0,1)}$ adds $\lVert \sigma_u^2 \rVert_{L^\infty(0,1)} \le \sigma_{\mathrm{noise}}^2 [4\pi^2 a_{\min}^2]^{-1}\allowbreak \sum_{k=1}^{K_f}\lVert \phi_k \rVert_{L^2}^2$. Subtracting $(\calL_{\mathbf{A}} + 3c\bar{\mu}^2)w_{\mathrm{tan}} = \xi(\omega)$ gives
\begin{equation*}
  \calL_{\mathbf{A}}(w - w_{\mathrm{tan}}) + c\bigl((\bar{\mu} + w)^3 - (\bar{\mu} + w_{\mathrm{tan}})^3\bigr) = -c\bigl(3\bar{\mu}w_{\mathrm{tan}}^2 + w_{\mathrm{tan}}^3\bigr).
\end{equation*}
Testing against $w - w_{\mathrm{tan}} \in H^1_0(\Omega)$ yields the pathwise bound in~(i).

As a formal leading-order perturbative scaling remark (not needed for the rigorous non-asymptotic proofs of parts~(i)--(iii) above), expanding $w = w_{\mathrm{tan}} + w_2 + r_w$ via $(\calL_{\mathbf{A}} + 3c\bar{\mu}^2)w_2 = -3c\bar{\mu}w_{\mathrm{tan}}^2$ leaves $\E[w_{\mathrm{tan}}^3 \mid a] = 0$, whereas $\delta u = w_{\mathrm{tan}} + (w_2 - \E[w_2]) + \dots$ yields
\begin{equation*}
  \E[(\delta u)^3 \mid a] = 3\,\E\bigl[w_{\mathrm{tan}}^2(w_2 - \E[w_2]) \mid a\bigr] + \mathcal{O}(c^2\sigma_{\mathrm{tan}}^5) = \mathcal{O}\left(\frac{\kappa_4 c\lVert \bar{\mu} \rVert_{L^\infty} \lVert \sigma_{\mathrm{tan}}^2 \rVert_{L^\infty}^2}{\lambda_1(\Omega)\,a_{\min}}\right).
\end{equation*}
In this small-$\chi_{\mathrm{clos}}^{\mathrm{true}}(a)$ perturbative regime, this formal scaling keeps $-c\E[(\delta u)^3 \mid a]$ at $\mathcal{O}(\kappa_4 \chi_{\mathrm{clos}}^{\mathrm{true}}(a)^2)$ without providing a non-asymptotic remainder bound for $r_w$.

For (ii), subtracting $\calL_{\mathbf{A}}\bar{\mu} + c\bar{\mu}^3 = f$ from $\calL_{\mathbf{A}}\mu + c\mu^3 + 3c\mu\sigma_u^2 + c\E_\omega[(\delta u)^3 \mid a] = f$ yields
\begin{equation*}
  \calL_{\mathbf{A}}\delta\mu_{\mathrm{clos}} + c(\mu^3 - \bar{\mu}^3) + 3c\sigma_u^2 \delta\mu_{\mathrm{clos}} = -3c\bar{\mu}\sigma_u^2 - c\,\E_\omega[(\delta u)^3 \mid a].
\end{equation*}
Testing against $\delta\mu_{\mathrm{clos}} \in H^1_0(\Omega)$ preserves positive monotonicity $c(\mu^3 - \bar{\mu}^3)\delta\mu_{\mathrm{clos}} \ge 0$ and $3c\sigma_u^2\delta\mu_{\mathrm{clos}}^2 \ge 0$, yielding
\begin{equation*}
  a_{\min}\lVert \delta\mu_{\mathrm{clos}} \rVert_{H^1_0}^2 \le \frac{3c\lVert \bar{\mu}\sigma_u^2 \rVert_{L^2} + c\lVert \E_\omega[(\delta u)^3 \mid a] \rVert_{L^2}}{\sqrt{\lambda_1(\Omega)}} \lVert \delta\mu_{\mathrm{clos}} \rVert_{H^1_0},
\end{equation*}
which gives the first inequality of~\eqref{eq:chi_clos_bound}. Testing $-3c\sigma_u^2\delta\mu_{\mathrm{clos}}$ against unit $v \in H^1_0(\Omega)$ via the Poincar\'e inequality gives
\begin{equation*}
  |\langle 3c\sigma_u^2\delta\mu_{\mathrm{clos}}, v \rangle| \le 3c\lVert \sigma_u^2 \rVert_{L^\infty}\lambda_1(\Omega)^{-1} \lVert \delta\mu_{\mathrm{clos}} \rVert_{H^1_0} = \chi_{\mathrm{clos}}^{\mathrm{true}}(a)\,a_{\min}\lVert \delta\mu_{\mathrm{clos}} \rVert_{H^1_0},
\end{equation*}
establishing~\eqref{eq:chi_clos_bound}.

Finally, for (iii), $\E[\zeta_j] = \E[\zeta_j^3] = 0$ and independence remove odd products in $w_{\mathrm{tan}}^2 = \sigma_{\mathrm{noise}}^2 \sum_{j,k}\zeta_j\zeta_k m_j m_k$, giving moment identities
\begin{equation*}
\begin{aligned}
  \E_\omega[w_{\mathrm{tan}}^4] &= 3\sigma_{\mathrm{tan}}^4 + \sum_{k=1}^{K_f}(\E[\zeta_k^4] - 3)\sigma_{\mathrm{noise}}^4 m_k^4, \\
  \E_\omega[w_{\mathrm{tan}}^6] &= 15\sigma_{\mathrm{tan}}^6 + 15\sum_{k=1}^{K_f}(\E[\zeta_k^4] - 3)\sigma_{\mathrm{noise}}^4 m_k^4(\sigma_{\mathrm{tan}}^2 - \sigma_{\mathrm{noise}}^2 m_k^2) + \sum_{k=1}^{K_f}(\E[\zeta_k^6] - 15)\sigma_{\mathrm{noise}}^6 m_k^6.
\end{aligned}
\end{equation*}
Because summand weights $\sigma_{\mathrm{tan}}^2 - \sigma_{\mathrm{noise}}^2 m_k^2$ and $\sigma_{\mathrm{noise}}^6 m_k^6$ are nonnegative, setting $\E[\zeta_k^4] \le \kappa_4$ and $\E[\zeta_k^6] \le \kappa_6$ with $A_f := \sigma_{\mathrm{tan}}^2\sigma_{\mathrm{noise}}^4\sum_{k=1}^{K_f}m_k^4$ and $B_f := \sigma_{\mathrm{noise}}^6\sum_{k=1}^{K_f}m_k^6$ yields the $(\kappa_4, \kappa_6)$ bounds. Next, testing $\calL_{\mathbf{A}} d + c\bigl((\bar{\mu}+w)^3 - (\bar{\mu}+w_{\mathrm{tan}})^3\bigr) = r_{\mathrm{cub}}(\omega)$ against $d := w - w_{\mathrm{tan}} \in H^1_0(\Omega)$ drops the nonnegative cubic term and gives
\begin{equation*}
  a_{\min}\lVert d \rVert_{H^1_0}^2 \le \langle r_{\mathrm{cub}}, d \rangle = \bar{a}_0\langle \calL_0^{-1} r_{\mathrm{cub}}, d \rangle_{H^1_0} \le \bar{a}_0\lVert \calL_0^{-1} r_{\mathrm{cub}} \rVert_{H^1_0}\lVert d \rVert_{H^1_0}.
\end{equation*} Because $\sigma_u(x)$ minimizes $(\E[(w(x) - c_0)^2 \mid a])^{1/2}$ over $c_0 \in \R$ and $\sigma_{\mathrm{tan}}(x) = (\E[w_{\mathrm{tan}}(x)^2 \mid a])^{1/2}$, Minkowski's reverse triangle inequality yields
\begin{equation*}
\begin{aligned}
  \lVert \sigma_u - \sigma_{\mathrm{tan}} \rVert_{L^2(\Omega)} &\le \bigl(\E[\lVert d \rVert_{L^2(\Omega)}^2 \mid a]\bigr)^{1/2} \le \frac{1}{\sqrt{\lambda_1(\Omega)}}\bigl(\E[\lVert d \rVert_{H^1_0(\Omega)}^2 \mid a]\bigr)^{1/2} \le \Delta\sigma_{\mathrm{nl},L^2}(a), \\
  |\sigma_u(x) - \sigma_{\mathrm{tan}}(x)| &\le \bigl(\E[d(x)^2 \mid a]\bigr)^{1/2} \le \frac{1}{2}\bigl(\E[\lVert d \rVert_{H^1_0(0,1)}^2 \mid a]\bigr)^{1/2} \le \Delta\sigma_{\mathrm{nl}}(a),
\end{aligned}
\end{equation*}
via the Poincar\'e inequality for general $d \ge 1$ and Corollary~\ref{cor:fast_dst}(i) on $\Omega = (0,1)$ with $\lambda_1(0,1) = \pi^2$.
\end{proof}

\begin{proof}[Proof of Lemma~\ref{lem:spectral_amp}]
Direct differentiation gives $r_{\Phi,\mu}(x) = -a_0 e_k''(x) = \allowbreak a_0 (k\pi)^2 e_k(x)$, whereas $\lVert e_k' \rVert_{L^2(\Omega)} = \allowbreak k\pi \lVert e_k \rVert_{L^2(\Omega)}$. Taking ratios establishes~\eqref{eq:spectral_amp}. Dividing out $\calL_0$ cancels $k^2$, so $\lVert \rtilde \rVert_{H^1_0(\Omega)} = \allowbreak \bar{a}_0^{-1}\lVert r_{\Phi,\mu} \rVert_{H^{-1}(\Omega)}$ removes $\mathcal{O}(k^2)$ and $\mathcal{O}(k)$ amplification across $\ell_{\mathrm{OOD}} \ll \ell_{\mathrm{ID}}$.
\end{proof}

\begin{proof}[Proof of Theorem~\ref{thm:elliptic_equiv}]
Since $e = \hat{\mu} - \mu \in H^1_0(\Omega)$ and~\eqref{eq:resolvent_def} satisfies $\calL_0 \rtilde = \calL_{\mathbf{A}} e$ in $H^{-1}(\Omega)$, the weak Lax--Milgram identity~\cite{ainsworth2000book,verfurth2013book} holds for every $v \in H^1_0(\Omega)$:
\begin{equation}
  \int_\Omega \bar{a}_0 \nabla \rtilde \cdot \nabla v \, dx = \int_\Omega (\mathbf{A}(x) \nabla e) \cdot \nabla v \, dx.
  \label{eq:weak_equiv}
\end{equation}
Setting $v = \rtilde$ in~\eqref{eq:weak_equiv} with $|\mathbf{A}(x)\nabla e| \le a_{\max}|\nabla e|$, and testing $v = e$ with $\nabla e^\top \mathbf{A}(x)\nabla e \ge a_{\min}|\nabla e|^2$, yields
\begin{equation*}
  \bar{a}_0 \lVert \rtilde \rVert_{H^1_0}^2 \le a_{\max} \lVert e \rVert_{H^1_0} \lVert \rtilde \rVert_{H^1_0},
  \qquad
  a_{\min} \lVert e \rVert_{H^1_0}^2 \le \bar{a}_0 \lVert \rtilde \rVert_{H^1_0} \lVert e \rVert_{H^1_0},
\end{equation*}
establishing the upper and lower bounds in~\eqref{eq:thm1a}.
\end{proof}

\begin{proof}[Proof of Corollary~\ref{cor:fast_dst}]
For (i), on $v \in H^1_0(0,1)$, Cauchy--Schwarz yields $v(x)^2/x + v(x)^2/(1-x) \le \int_0^x (v')^2 \, ds + \int_x^1 (v')^2 \, ds = \lVert v \rVert_{H^1_0}^2$, giving $|v(x)| \le \sqrt{x(1-x)} \lVert v \rVert_{H^1_0} \le \frac{1}{2}\lVert v \rVert_{H^1_0(0,1)}$ and part~(i) via~\eqref{eq:thm1a}.

For (ii), diagonalizing the three-point Dirichlet Laplacian in the sine basis establishes discrete inversion in $\mathcal{O}(M\log M)$ time.

For (iii), Theorem~\ref{thm:elliptic_equiv} yields the symmetric operator identity
\begin{equation*}
  \bigl\langle (I - \calL_0^{-1}\calL_{\mathbf{A}})v, v \bigr\rangle_{H^1_0(\Omega)} = \int_\Omega \nabla v^\top \Bigl(I_d - \frac{\mathbf{A}(x)}{\bar{a}_0^\star}\Bigr)\nabla v \, dx,
\end{equation*}
so symmetry of $\mathbf{A}(x)$ yields $\lVert I - \calL_0^{-1}\calL_{\mathbf{A}} \rVert_{H^1_0 \to H^1_0} \le \sup_{x \in \Omega} \lVert I_d - \mathbf{A}(x)/\bar{a}_0^\star \rVert_2 \le \kappa < 1$, giving~\eqref{eq:banach_tight} via $e - \rtilde^{(K)} = (I - \calL_0^{-1}\calL_{\mathbf{A}})^K e$ in $\mathcal{O}(KM\log M)$ time.
\end{proof}

\begin{proof}[Proof of Proposition~\ref{prop:perturb}]
For (i), substituting $f = \calL_{\mathbf{A}} \mu + c\mu^3 + \rho_{\mathrm{clos}}$ into $\calL_0 \tilde{r}_{\Phi,\tilde{\mathbf{A}}} = \calL_{\tilde{\mathbf{A}}}\hat{\mu} + c\hat{\mu}^3 - f$ gives
\begin{equation*}
  \calL_{\mathbf{A}} e + c(\hat{\mu}^3 - \mu^3) = \calL_0 \tilde{r}_{\Phi,\tilde{\mathbf{A}}} + \bigl(\calL_{\mathbf{A}} - \calL_{\tilde{\mathbf{A}}}\bigr)\hat{\mu} + \rho_{\mathrm{clos}}.
\end{equation*}
Testing against $e \in H^1_0(\Omega)$ uses $|((\mathbf{A}-\tilde{\mathbf{A}})\nabla \hat{\mu}) \cdot \nabla e| \le \lVert \mathbf{A} - \tilde{\mathbf{A}} \rVert_2 |\nabla \hat{\mu}| |\nabla e|$ and $c(\hat{\mu}^3 - \mu^3)e \ge 0$ ($c \ge 0$), yielding
\begin{equation*}
  a_{\min}\lVert e \rVert_{H^1_0}^2 \le \bigl(\bar{a}_0\lVert \tilde{r}_{\Phi,\tilde{\mathbf{A}}} \rVert_{H^1_0} + \lVert \mathbf{A} - \tilde{\mathbf{A}} \rVert_{L^\infty}\lVert \hat{\mu} \rVert_{H^1_0} + \lVert \rho_{\mathrm{clos}} \rVert_{H^{-1}}\bigr)\lVert e \rVert_{H^1_0},
\end{equation*}
which implies~\eqref{eq:perturb_bound}.

For (ii), spline error splits into $C_{\mathrm{spl}} h_{\mathrm{sens}}^2 M_2 + C_{\mathrm{stab}}\delta_{\mathrm{sens}}$; enforcing $\Delta_{\mathrm{sens}} \le \varepsilon_{\mathrm{obs}} a_{\min}$ bounds sensor mismatch by $\varepsilon_{\mathrm{obs}}\lVert \hat{\mu} \rVert_{H^1_0(\Omega)}$.
\end{proof}

\begin{proof}[Proof of Theorem~\ref{thm:parabolic_equiv}]
Differentiating~\eqref{eq:causal_resolvent} gives $\partial_t \rtilde + \calL_0 \rtilde = r_{\Phi,\mu} = \partial_t e + \calL_{\mathbf{A}} e$, so $\partial_t \tilde{e} + \calL_0 \tilde{e} = (\calL_0 - \calL_{\mathbf{A}})(\tilde{e} + \rtilde)$. Testing against $\tilde{e} \in H^1_0(\Omega)$ with $\lVert \calL_0 - \calL_{\mathbf{A}} \rVert_{H^1_0 \to H^{-1}} \le \sup_{x \in \Omega} \lVert \bar{a}_0 I_d - \mathbf{A}(x) \rVert_2 \le \delta$ yields
\begin{equation*}
  \frac{1}{2}\frac{d}{dt}\lVert \tilde{e} \rVert_{L^2}^2 + \bar{a}_0 \lVert \tilde{e} \rVert_{H^1_0}^2 \le \delta \lVert \tilde{e} \rVert_{H^1_0}^2 + \delta \lVert \rtilde \rVert_{H^1_0} \lVert \tilde{e} \rVert_{H^1_0}.
\end{equation*}
With $\eta_0 = \bar{a}_0 - \delta > 0$, Young's inequality yields
\begin{equation*}
  \delta \lVert \rtilde \rVert_{H^1_0} \lVert \tilde{e} \rVert_{H^1_0} \le \frac{\eta_0}{2} \lVert \tilde{e} \rVert_{H^1_0}^2 + \frac{\delta^2}{2\eta_0}\lVert \rtilde \rVert_{H^1_0}^2.
\end{equation*}
Doubling and integrating on $[0, t]$ from $\tilde{e}(\cdot, 0) = 0$ gives~\eqref{eq:parabolic_bound}. Finally, decomposing $e = \rtilde + \tilde{e}$ gives
\begin{align*}
  \lVert e(\cdot, t) \rVert_{L^2(\Omega)} &\le \lVert \rtilde(\cdot, t) \rVert_{L^2(\Omega)} + \frac{\delta}{\sqrt{\eta_0}} \biggl(\int_0^t \lVert \rtilde(\cdot, s) \rVert_{H^1_0}^2 \, ds\biggr)^{1/2}, \\
  \biggl(\int_0^t \lVert e(\cdot, s) \rVert_{H^1_0}^2 \, ds\biggr)^{1/2} &\le \Bigl(1 + \frac{\delta}{\eta_0}\Bigr) \biggl(\int_0^t \lVert \rtilde(\cdot, s) \rVert_{H^1_0}^2 \, ds\biggr)^{1/2}. \qedhere
\end{align*}
\end{proof}

\subsection{Proofs of Disentangled Architecture and Adaptation}
\label{app:proofs_arch}

\begin{proof}[Proof of Lemma~\ref{lem:ce_target}]
For (i), conditional variance orthogonality splits $\E[\lVert v - u \rVert_{L^2_h}^2 \mid a] = \lVert v - \mu(a) \rVert_{L^2_h}^2 + \E[\lVert u - \mu(a) \rVert_{L^2_h}^2 \mid a]$, where only the first term depends on $v$. Comparing $J_{\mathrm{mean}}(v^\star) \le J_{\mathrm{mean}}(\bar{\mu}_{\tilde{\mathbf{A}}})$ with $\mathcal{R}(\bar{\mu}_{\tilde{\mathbf{A}}}) = 0$ cancels conditional variance, bounding $\lVert \mathcal{R}(v^\star) \rVert_{L^2_h}$ in~\eqref{eq:ce_dom} and $\lVert v^\star - \mu(a) \rVert_{L^2_h} \le \lVert \mu(a) - \bar{\mu}_{\tilde{\mathbf{A}}} \rVert_{L^2_h}$. The triangle inequality yields $\lVert \delta v \rVert_{L^2_h} \le 2\lVert \mu(a) - \bar{\mu}_{\tilde{\mathbf{A}}} \rVert_{L^2_h}$.

In (ii), with adjoint $\calT^\star$, expanding $\mathcal{R}(\bar{\mu}_{\tilde{\mathbf{A}}} + \delta v) = \calT\delta v + \eta_{\mathrm{nl}}(\delta v)$ with Jacobian $D\mathcal{R}(v^\star) = \calT + \Delta\calT(\delta v)$ defines
\begin{equation*}
\begin{aligned}
  \eta_{\mathrm{nl}}(\delta v) &:= c\calL_0^{-1}\bigl(3\bar{\mu}_{\tilde{\mathbf{A}}}\delta v^2 + \delta v^3\bigr),
  \qquad
  \Delta\calT(\delta v)w := 3c\calL_0^{-1}\bigl[(2\bar{\mu}_{\tilde{\mathbf{A}}}\delta v + \delta v^2)w\bigr], \\
  \mathbf{r}_{\mathrm{nl}}(\delta v) &:= \calT^\star\eta_{\mathrm{nl}}(\delta v) + \Delta\calT(\delta v)^\star\bigl(\calT\delta v + \eta_{\mathrm{nl}}(\delta v)\bigr).
\end{aligned}
\end{equation*}
First-order optimality $\nabla_v J_{\mathrm{mean}}(v^\star) = 0$ yields
\begin{equation*}
  (w_{\mathrm{data}} I_M + w_{\mathrm{pde}}\calT^\star\calT)\delta v = w_{\mathrm{data}}\bigl(\mu(a) - \bar{\mu}_{\tilde{\mathbf{A}}}\bigr) - w_{\mathrm{pde}}\mathbf{r}_{\mathrm{nl}}(\delta v).
\end{equation*}
Combining $\lVert \delta v \rVert_{L^2_h} \le \allowbreak 2\lVert \mu(a) - \bar{\mu}_{\tilde{\mathbf{A}}} \rVert_{L^2_h}$ and $\max_m|w_m| \le \allowbreak h_{\mathrm{grid}}^{-d/2}\lVert w \rVert_{L^2_h}$ bounds $\lVert \eta_{\mathrm{nl}}(\delta v) \rVert_{L^2_h}$ and $\lVert \Delta\calT(\delta v) \rVert_{L^2_h \to L^2_h}$, yielding $\lVert \mathbf{r}_{\mathrm{nl}}(\delta v) \rVert_{L^2_h} \le \allowbreak L_{\mathrm{cub}}\lVert \delta v \rVert_{L^2_h}^2$. On any fixed mesh $h_{\mathrm{grid}} > 0$, the Lipschitz constant $L_{\mathrm{cub}}$ scales as $\mathcal{O}(c\,h_{\mathrm{grid}}^{-d/2}\allowbreak\lVert \calL_0^{-1} \rVert_{L^2_h}\allowbreak\lVert\calT\rVert_{L^2_h}\allowbreak\lVert\bar{\mu}_{\tilde{\mathbf{A}}}\rVert_\infty)$ at leading quadratic order plus inverse-grid terms up to $\mathcal{O}(c^2 h_{\mathrm{grid}}^{-2d}\allowbreak\lVert \calL_0^{-1} \rVert_{L^2_h}^2 \allowbreak\lVert \mu(a) - \bar{\mu}_{\tilde{\mathbf{A}}} \rVert_{L^2_h}^3)$, shrinking $(2C_{\mathrm{nl}})^{-1}$ as $h_{\mathrm{grid}} \to 0$ unless $\lVert \delta v \rVert_{L^\infty}$ is bounded.

Inverting the symmetric system using
\begin{equation*}
  w_{\mathrm{data}} I_M + w_{\mathrm{pde}}\calT^\star\calT \succeq \bigl(w_{\mathrm{data}} + w_{\mathrm{pde}}\sigma_{\min}(\calT)^2\bigr) I_M,
  \qquad
  C_{\mathrm{nl}} := \frac{L_{\mathrm{cub}}}{(w_{\mathrm{data}}/w_{\mathrm{pde}}) + \sigma_{\min}(\calT)^2}
\end{equation*}
gives~\eqref{eq:ce_local}, and $\lVert \delta v \rVert_{L^2_h} \le (2 C_{\mathrm{nl}})^{-1}$ finishes the proof.
\end{proof}

\begin{proof}[Proof of Theorem~\ref{thm:ttbpu}]
Because $\sigma_{\mathrm{phys}}^{-2}\mathbf{K}_a \succeq 0$, posterior precision satisfies $\Sigma_{b,\mathrm{post}}^{-1} \succeq \Sigma_b^{-1} \succ 0$, implying $\Sigma_{b,\mathrm{post}} \preceq \Sigma_b$ via inversion antitonicity. Setting $\nabla_{\mathbf{b}} J(\mathbf{b}) = 0$ gives~\eqref{eq:ttbpu} with $\Sigma_{b,\mathrm{post}}^{-1} \succ 0$, ensuring uniqueness. Multiplying $J(\bar{\mathbf{b}}_\mu) - J(\mathbf{b}_{\mathrm{post}}) = \frac{1}{2}\lVert \mathbf{b}_{\mathrm{post}} - \bar{\mathbf{b}}_\mu \rVert_{\Sigma_{b,\mathrm{post}}^{-1}}^2 \ge 0$ by $\sigma_{\mathrm{phys}}^2 > 0$ yields~\eqref{eq:lin_contr}, strictly decreasing for $\mathbf{b}_{\mathrm{post}} \neq \bar{\mathbf{b}}_\mu$.
\end{proof}

\begin{proof}[Proof of Corollary~\ref{cor:nl_ttbpu}]
Differentiating $\mathcal{E}_{a,c}$ twice yields $\mathbf{K}_a + 3c\,\mathbf{T}^\top \mathrm{diag}(u_{\mathbf{b}}^2 + s^2)\mathbf{T}h_{\mathrm{grid}}^d \succeq \mathbf{K}_a \succeq 0$ for all $\mathbf{b} \in \R^r$ since $c > 0$ with $u_{\mathbf{b}}^2 + s^2 \ge 0$ and $h_{\mathrm{grid}}^d > 0$. Thus $\mathbf{H}_{\mathrm{nl}}(\mathbf{b}; s^2) \succeq \Sigma_b^{-1} \succ 0$ on $\R^r$, giving strict convexity, unique $\mathbf{b}_{\mathrm{post}}^\star$, and $\Sigma_{b,\mathrm{post}}^{\mathrm{nl}}(\mathbf{b}^{(t)}) \preceq \Sigma_b$ at all $\mathbf{b}^{(t)}$.

Stage~1 ($s^2 \equiv 0$) starts at $\mathbf{b}^{(1,0)} = \bar{\mathbf{b}}_\mu$ with $J_{\mathrm{nl}}(\mathbf{b}^{(1,t)}; 0) \le J_{\mathrm{nl}}(\bar{\mathbf{b}}_\mu; 0)$. Fixing $s^2 = \hat{\sigma}_{\mathrm{ale,post}}^2$ independently in Stage~2, anchor~\eqref{eq:stage2_anchor} enforces $J_{\mathrm{nl}}(\mathbf{b}^{(2,0)}; s^2) \le J_{\mathrm{nl}}(\bar{\mathbf{b}}_\mu; s^2)$. Backtracking (freezing after $12$ halvings) maintains $J_{\mathrm{nl}}(\mathbf{b}^{(2,t)}; s^2) \le J_{\mathrm{nl}}(\bar{\mathbf{b}}_\mu; s^2) = \sigma_{\mathrm{phys}}^{-2}\mathcal{E}_{a,c}(\bar{\mathbf{b}}_\mu; s^2)$, giving~\eqref{eq:nl_contr} at every finite $t$.
\end{proof}

\subsection{Proofs of Conformal Calibration and Shift Coverage}
\label{app:proofs_conformal}

\begin{proof}[Proof of Proposition~\ref{prop:ceiling}]
For fixed $\calD_{\mathrm{cal}}$, any finite $(1-\alpha)$-quantile obeys $\hat{q}_{1-\alpha}(a_{\mathrm{test}}) \le q_{\max} := \max_{1 \le i \le n} S_{\mathrm{DD}}^{(\gamma)}(a_i, u_i)$. Since $0 < \hat{\sigma}_{\mathrm{DD}}(\cdot; a_{\mathrm{test}}) \le M_\sigma$ almost everywhere, the monotonicity of $\Quantile_{1-\gamma,\mu_\Omega}$ gives $S_{\mathrm{DD}}^{(\gamma)}(a_{\mathrm{test}}, u_{\mathrm{test}}) \ge \Quantile_{1-\gamma,\mu_\Omega}(|u_{\mathrm{test}} - \hat{\mu}|)/M_\sigma > q_{\max}$ on the exceedance event, capping $(1-\gamma)$-domain coverage at $1 - \delta_{\mathrm{OOD}} < 1 - \alpha$.
\end{proof}

\begin{proof}[Proof of Lemma~\ref{lem:mesh_conv}]
Uniform continuity of $W_i := |u_i - \hat{\mu}(\cdot; a_i)| / \allowbreak \sigtot(\cdot; a_i)$ on compact $\overline{\Omega}$ guarantees weak convergence of grid measures $\mu_M := \allowbreak M^{-1}\sum_{m=1}^M \delta_{x_m}$ to $\mu_\Omega$. Pushforward laws of $W_i$ inherit this limit because $\int_{\overline{\Omega}} g \, d\mu_M \to \int_{\overline{\Omega}} g \, d\mu_\Omega$ for every $g \in C^0(\overline{\Omega})$. Empirical $M$-node quantiles bracket level $1 - \gamma \pm M^{-1}$ and converge to $\Quantile_{1-\gamma,\mu_\Omega}(W_i)$ at continuity points.
\end{proof}

\begin{proof}[Proof of Proposition~\ref{prop:bias_bound}]
For both $d \in \{1, 2\}$, the denominator~\eqref{eq:stotal} with optional guard multiplier $\kappa_{\mathrm{eff}}(a) \in \{\kappa_{\mathrm{guard}}, 1\}$ gives $\sigtot(x; a) \ge \allowbreak \kappa_{\mathrm{eff}}(a)\sqrt{\hat{\gamma}_2 c_H \psi_{\partial\Omega}(x)}\,\allowbreak\lVert \rtilde(\cdot; a) \rVert_{H^1_0(\Omega)}$.

In~(i) on $\Omega=(0,1)$, if $\lVert \rtilde \rVert_{H^1_0} = 0$ under $c = 0$ and $\tilde{\mathbf{A}} = \mathbf{A}$, then $\rtilde^{\mathrm{raw}} \equiv 0$ implies $e \equiv 0$ and $b \equiv 0$. Otherwise $\sqrt{\psi_{\partial\Omega}(x)} = \sqrt{x(1-x)}$ cancels $|e(x)| \le \sqrt{x(1-x)}\lVert e \rVert_{H^1_0(0,1)}$ from Corollary~\ref{cor:fast_dst}(i), leaving $|b(x; a)| \le \allowbreak [\kappa_{\mathrm{eff}}(a)\sqrt{\hat{\gamma}_2 c_H}]^{-1}\allowbreak\bigl(\lVert e \rVert_{H^1_0}/\lVert \rtilde \rVert_{H^1_0}\bigr)$. Bounding $\lVert e \rVert_{H^1_0}$ via Theorem~\ref{thm:elliptic_equiv}, contractive $K$-step Corollary~\ref{cor:fast_dst}(iii), or $K=1$ Proposition~\ref{prop:perturb}(i) divides directly by $\lVert \rtilde \rVert_{H^1_0}$ and yields part~(i) without indeterminate products.

In~(ii) on $\Omega=(0,1)^2$, define $d_x := \min(x,1-x)$ along with $d_y := \min(y,1-y)$ and $d_\partial(x,y) := \min(d_x, d_y)$. Because $d_\partial^{-2} \le d_x^{-2} + d_y^{-2}$ and 1D Hardy's inequality gives $\int_0^1 v^2 d_s^{-2}\,ds \le 4\int_0^1 (\partial_s v)^2\,ds$ for $v \in H^1_0(0,1)$, Fubini's theorem yields $\lVert e / d_\partial \rVert_{L^2(\Omega)} \le 2\lVert e \rVert_{H^1_0(\Omega)}$. Since $x(1-x) \ge \frac{1}{2} d_\partial$ and $y(1-y) \ge \frac{1}{2} d_\partial$ give $\psi_{\partial\Omega}(x,y) \ge \frac{c_{\mathrm{2D}}}{4}d_\partial(x,y)^2$, Markov's inequality yields
\begin{equation*}
  \Quantile_{1-\gamma,\mu_\Omega}\left(\frac{|e|}{\sqrt{\psi_{\partial\Omega}}}\right) \le \gamma^{-1/2}\left\lVert \frac{e}{\sqrt{\psi_{\partial\Omega}}} \right\rVert_{L^2(\Omega)} \le 4(c_{\mathrm{2D}}\gamma)^{-1/2}\lVert e \rVert_{H^1_0(\Omega)},
\end{equation*}
establishing part~(ii) across all five deployment modes (PR and the four adaptation modes).
\end{proof}

\begin{proof}[Proof of Proposition~\ref{prop:score_drift}]
With $\delta_\infty := \lVert g_1 - g_2 \rVert_{L^\infty(\Omega)}$, bound $\mu_{\mathrm{sp}}(\{g_2 \le q\}) \ge 1 - \gamma$ implies $\mu_{\mathrm{sp}}(\{g_1 \le q + \delta_\infty\}) \ge 1 - \gamma$ for both $\mu_{\mathrm{sp}} = \mu_M$ and $\mu_{\mathrm{sp}} = \mu_\Omega$. Taking infima gives $|\Quantile_{1-\gamma,\mu_{\mathrm{sp}}}(g_1) - \allowbreak \Quantile_{1-\gamma,\mu_{\mathrm{sp}}}(g_2)| \le \lVert g_1 - g_2 \rVert_{L^\infty(\Omega)}$, which applied to $W_a$ and $W_{a'}$ in~\eqref{eq:pivotal_field} yields
\begin{equation*}
\begin{aligned}
  |S_{\mathrm{sp}}^{(\gamma)}(a, u) - S_{\mathrm{sp}}^{(\gamma)}(a', u')| &\le \lVert \vartheta_{\mathrm{ale}}(a) Z_a + b(a) - \vartheta_{\mathrm{ale}}(a') Z_{a'} - b(a') \rVert_{L^\infty(\Omega)} \\
  &\le \lVert \vartheta_{\mathrm{ale}}(a) - \vartheta_{\mathrm{ale}}(a') \rVert_{L^\infty} \lVert Z_a \rVert_{L^\infty} + \lVert b(a) - b(a') \rVert_{L^\infty} \\
  &\quad + \lVert \vartheta_{\mathrm{ale}}(a') \rVert_{L^\infty} \lVert Z_a - Z_{a'} \rVert_{L^\infty}.
\end{aligned}
\end{equation*}
Taking expectations over an optimal $L^\infty$ coupling $\pi$ of $(Z_a, Z_{a'})$ gives~\eqref{eq:w1_drift}.

To bridge $W_1$ to total variation, set $\phi_\varepsilon(t) := (2\varepsilon)^{-1}\mathbf{1}_{[-\varepsilon,\varepsilon]}(t)$ for $\varepsilon > 0$. Because $(f_X - f_{X'}) * \phi_\varepsilon(t) = (2\varepsilon)^{-1}\bigl[(F_X - F_{X'})(t+\varepsilon) - (F_X - F_{X'})(t-\varepsilon)\bigr]$, Fubini's theorem yields
\begin{equation*}
  \lVert f - f * \phi_\varepsilon \rVert_{L^1(\R)} \le \frac{\varepsilon}{2}\lVert f \rVert_{\mathrm{TV}},
  \qquad
  \lVert (f_X - f_{X'}) * \phi_\varepsilon \rVert_{L^1(\R)} \le \varepsilon^{-1} W_1(P_X, P_{X'}).
\end{equation*}
Choosing $\varepsilon = \sqrt{W_1(P_X, P_{X'})/V_f}$ (trivial if $W_1 = 0$) in $2\, d_{\mathrm{TV}}(P_X, P_{X'}) \le \varepsilon V_f + \varepsilon^{-1} W_1(P_X, P_{X'})$ gives~\eqref{eq:tv_w1_bridge}.

For (ii), differentiating $g(\eta) := (1 + \hat{\gamma}_2 e^{2\eta})^{-1/2}$ with $t := \sqrt{\hat{\gamma}_2}e^\eta > 0$ gives $|g'(\eta)| = t^2(1+t^2)^{-3/2} \le \frac{2}{3\sqrt{3}}$, while $|\eta(a) - \eta(a')| \le (\sigma_\eta / \sqrt{1.8})\, d_\xi(a, a')$. By Assumption~\ref{assump:profile}(a), $|\log u - \log v| \ge |u - v|/R_{\max}$ on $[\varepsilon_r, R_{\max}]$. Setting $\mathbf{u}(a) := \Sigma_h^{-1/2}\Delta\boldsymbol{\phi}(a)$ and $\tau_{\max} := \max_{x \in \overline{\Omega}} [\boldsymbol{\tau}(x)^\top \Sigma_{\mathrm{out}}\boldsymbol{\tau}(x)]^{1/2}$ in~\eqref{eq:llla_var} with $1$-Lipschitz $s(\mathbf{u}) := (1 + \lVert\mathbf{u}\rVert_2^2)^{1/2}$ yields
\begin{equation*}
\begin{aligned}
  |\bar{\vartheta}_{\mathrm{res}}(a) - \bar{\vartheta}_{\mathrm{res}}(a')| &\le \frac{2\sigma_\eta}{3\sqrt{3}\sqrt{1.8}}\, d_\xi(a, a'), \\
  \bigl|\lVert \rtilde(a) \rVert_{H^1_0} - \lVert \rtilde(a') \rVert_{H^1_0}\bigr| &\le \frac{R_{\max}\sigma_r}{\sqrt{0.4}}\, d_\xi(a, a'), \\
  \lVert \sigllla(\cdot; a) - \sigllla(\cdot; a') \rVert_{L^\infty(\Omega)} &\le L_{\mathrm{LLLA}}\, d_\xi(a, a').
\end{aligned}
\end{equation*}
Here $L_{\mathrm{LLLA}} := \tau_{\max} N^{-1/2} \sigma_z\sqrt{d_r/0.3}\, \lVert\Sigma_h^{-1/2}\rVert_2$ is the explicit constant.

Under ungated linear Joint-BPU at $\tau_{\mathrm{adapt}} = 0$ and $c = 0$ without guard~\eqref{eq:bpu_guard}, the sensor slice $a_{\mathrm{sens}}$ in $\boldsymbol{\phi}(a)$ makes $\mathbf{K}_a$ and $\mathbf{P}(a) := \Sigma_b(a)^{-1} + \sigma_{\mathrm{phys}}^{-2}\mathbf{K}_a$ Lipschitz in $d_\xi(a, a')$ over $\lVert \hat{\mathbf{z}}(a) \rVert_2 \le B_z$ with uniform spectral bounds $\lambda_{\min}^{\mathbf{P}} I_r \preceq \mathbf{P}(a) \preceq (\lambda_{\min}^{\Sigma})^{-1} I_r$, where $\lambda_{\min}^{\Sigma} := \inf_{\lVert \hat{\mathbf{z}}(a) \rVert_2 \le B_z} \lambda_{\min}(\Sigma_{b,\mathrm{post}}(a)) > 0$. Setting $D := \Sigma_{b,\mathrm{post}}(a)^{1/2} - \Sigma_{b,\mathrm{post}}(a')^{1/2}$ with extreme unit eigenvector $v$ ($D v = \mu v$ with $|\mu| = \lVert D \rVert_2$) and testing $\Sigma_1 - \Sigma_2 = \Sigma_1^{1/2} D + D \Sigma_2^{1/2}$ gives
\begin{equation*}
  \lVert D \rVert_2 \le \frac{\lVert \Sigma_{b,\mathrm{post}}(a) - \Sigma_{b,\mathrm{post}}(a') \rVert_2}{2\sqrt{\lambda_{\min}^{\Sigma}}} \le \frac{\lVert \mathbf{P}(a) - \mathbf{P}(a') \rVert_2}{2\sqrt{\lambda_{\min}^{\Sigma}}\,(\lambda_{\min}^{\mathbf{P}})^2},
\end{equation*}
so $a \mapsto \lVert \Sigma_{b,\mathrm{post}}(a)^{1/2}\boldsymbol{\tau}(\cdot) \rVert_2$ is uniformly Lipschitz on $\overline{\Omega}$ in $d_\xi(a, a')$; threshold switches ($\tau_{\mathrm{adapt}} > 0$, guard~\eqref{eq:bpu_guard}, or gated Stage~2) enter $\varepsilon_{W,\mathrm{piv}}(a, a')$. Combining these bounds with~\eqref{eq:assump_profile} and~\eqref{eq:w1_drift} yields~\eqref{eq:w1_dxi_bridge}, while~\eqref{eq:ess_weights} gives~\eqref{eq:feat_local}.
\end{proof}

\begin{proof}[Proof of Theorem~\ref{thm:coverage}]
Fix $\mu_{\mathrm{sp}} \in \{\mu_M, \mu_\Omega\}$ with score $S_{k,\mathrm{sp}}^{(\gamma)}$ ($\mu_{\mathrm{sp}} = \mu_M$ on deployed grids matching~\eqref{eq:emp_cov}; Lemma~\ref{lem:mesh_conv} gives the asymptotic limit $S_{i,M}^{(\gamma)} \to S_i^{(\gamma)}$, not a finite-$M$ continuum bound). Since $(\hat{\gamma}_1, \allowbreak \hat{\gamma}_2, \allowbreak \hat{h})$, $\tau_{\mathrm{adapt}}$, and feature scales depend only on $(\calD_{\mathrm{train}}, \calD_{\mathrm{tune}})$, conditioning fixes scores and weights over i.i.d.\ $(a_i, u_i)_{i=1}^n \allowbreak \sim \calP_{\mathrm{src}}$ with $\Delta_{\mathrm{tune}} = 0$.

For~(i), the weights $w_i^{(\lambda^\star)} \ge 0$ sum to one, so $\sum_i (w_i^{(\lambda^\star)})^2 \le \max_j w_j^{(\lambda^\star)}$ implies $\mathrm{ESS}_{\mathrm{Kish}}(w^{(\lambda^\star)}) \ge m_{\mathrm{eff}}(A) \ge n_{\min}$, and $\tilde{w}_{\mathrm{test}}(A) = (m_{\mathrm{eff}}(A) + 1)^{-1} < \alpha$.

For~(ii-a), split exchangeability given $(\calD_{\mathrm{train}}, \calD_{\mathrm{tune}})$ yields finite-sample marginal validity ($\ge 1 - \alpha$) under $\mu_{\mathrm{sp}}$ without requiring $d_{\mathrm{TV}}(P_{X_i}, P_{X_{\mathrm{test}}}) = 0$.

For~(ii-b), conditioning on $A = ((X_1, Q_{\zeta,1}), \dots, (X_n, Q_{\zeta,n}), (X_{\mathrm{test}}, Q_{\zeta,\mathrm{test}}))$ fixes observable weights $w_i^{\mathrm{cal}}(A)$ and laws $P_{X_k} := \Law(S_{k,\mathrm{sp}}^{(\gamma)} \mid X_k, Q_{\zeta,k})$, so Theorem~2 of~\cite{barber2023beyond} and product subadditivity yield~\eqref{eq:tv_bound}. Setting $\Delta_i := V_f\bigl(L_{W,\xi} \allowbreak d_\xi(a_i, a_{\mathrm{test}}) + \allowbreak \varepsilon_{W,\mathrm{piv}}(a_i, a_{\mathrm{test}})\bigr) \ge 0$ gives
\begin{equation*}
  d_{\mathrm{TV}}\Bigl(\bigotimes_{k=1}^{n+1} P_{X_k},\, \Bigl(\bigotimes_{k=1}^{n+1} P_{X_k}\Bigr)^i\Bigr) \le 2\, d_{\mathrm{TV}}(P_{X_i}, P_{X_{\mathrm{test}}}),
  \qquad
  \sum_{i=1}^n \tilde{w}_i(A)\sqrt{\Delta_i} \le \biggl(\sum_{i=1}^n \tilde{w}_i(A)\Delta_i\biggr)^{1/2},
\end{equation*}
by concavity of $\sqrt{\cdot}$. Combining~\eqref{eq:tv_w1_bridge} and~\eqref{eq:w1_dxi_bridge} with Jensen's inequality over $\E_A$ establishes~\eqref{eq:holder_cov}.
\end{proof}

\section{Benchmark Specifications and Implementation Details}
\label{app:impl}

This section documents the shared hyperparameters (Section~S2.1), discrete closure-screening stencils (Section~S2.2), and physical data generators and diagnostic protocols (Section~S2.3).

\subsection{Architecture, Adaptation, and Calibration Hyperparameters}
\label{app:hyperparams}

This subsection summarizes the architecture, training, and calibration hyperparameters used across all experiments. The dual-head output~\eqref{eq:dual_head} sets $\varepsilon_\sigma = 10^{-8}$ over boundary modes ($4x(1-x)$ in 1D; $16x(1-x)\allowbreak y(1-y)$ in 2D), along with $28$ 1D sine modes $\sin(k\pi x)/\allowbreak \sqrt{k}$ and $36$ 2D modes $\sin(k_x \pi x)\allowbreak \sin(k_y \pi y)/\allowbreak \sqrt{k_x^2 + k_y^2}$. Training loss~\eqref{eq:train_loss} uses $w_{\mathrm{data}} = 0.05$ with $w_{\mathrm{pde}} = 10.0$ and $\bar{a}_0 = 1$ in $L^2_h$. For branch curvature, LLLA~\eqref{eq:llla_var} fixes ridges at $10^{-2}$ (hidden) and $10^{-4}$ (sensors), prior $\tau_0 = 1$, and $\sigma_{\mathrm{obs}} = 0.015$. Tail scoring sums modes $5$ through $16$ of $\log a_{\mathrm{sens}}$ (or trailing 2D modes), while refinement runs $J_{\mathrm{SR}} = 3$ steps with $\beta_{\mathrm{SR}} = 0.48$ and $K = 3$ DST sweeps (scaling non-BPU 2D $\sigllla$ by $0.25$).

For test-time adaptation, BPU sets $\beta_{\mathrm{alias}} = 0.07$ in 1D and $\{0.20, 0.25\}$ on $8\times 8$ and $6\times 6$ 2D grids ($1.25\,h_{\mathrm{sens}}$ on B4). Galerkin BPU runs $3+2$ Newton steps with $\sigma_{\mathrm{phys}} = 0.010$ and $\eta_{\mathrm{init}} = 0.8$ using anchor~\eqref{eq:stage2_anchor}, Armijo halving ($c_1 = 10^{-4}$), and a $12$-step freeze $\mathbf{b}^{(t+1)} \leftarrow \mathbf{b}^{(t)}$. On Benchmarks~B2 and~B4, zero backtracks occur (Table~\ref{tab:supp_mono}). To test line search on stiff cubic fields, we evaluate $c = 150$ on $a \in [0.05, 0.25]$ under $f = 250\sin(\pi x)$ across $5 \times 200$ fields: unguarded steps fail on $99.8\%$ of cases, whereas Armijo reaches $100.0\%$ descent with $1.17$ backtracks per field.

The shrinkage guard~\eqref{eq:bpu_guard} fixes $(\tau_{\mathrm{coarse}}, \tau_{\mathrm{shrink}}) = (0.75, 0.35)$. In~\eqref{eq:stotal}, the boundary-weighted term sets $c_H = 0.012$ with $\varepsilon_0 = 10^{-6}$ and $\psi_{\partial\Omega}(x) = x(1-x)$ in 1D ($0.8x(1-x)y(1-y)$ in 2D). Disjoint tuning~\eqref{eq:tune_obj} searches $\Lambda := \{0.08, 0.15, 0.30\} \allowbreak \times \{0.55, 0.70, 0.85\} \allowbreak \times \{0.8, 1.2, 1.8\}$ at $\lambda_{\mathrm{cov}} = 500$ with $\tau_{\mathrm{tol}} = 0.005$ and floor $0.55\,n_{\min}$.

Kernel features evaluate $\eta(a)$ with additive floor $\varepsilon_\eta = 10^{-8}$ and clamp $r$ at $\varepsilon_r = 10^{-12}$. The spatial-mean Winkler score is computed as
\begin{equation*}
  \widehat{\mathrm{Wink}}_\alpha := \frac{1}{n_{\mathrm{test}}M}\sum_{j=1}^{n_{\mathrm{test}}}\sum_{m=1}^M \Bigl[(U_{j,m}-L_{j,m}) + \frac{2}{\alpha}\bigl((L_{j,m}-u_{j,m})_+ + (u_{j,m}-U_{j,m})_+\bigr)\Bigr],
\end{equation*}
and the Gaussian CRPS uses predictive variance $\sigale^2 + \allowbreak \tilde{r}_{\Phi,\sigma}^2 + \allowbreak \sigllla^2 + \allowbreak \rtilde^2 + \allowbreak \varepsilon_0^2$. On $M$-node grids, empirical evaluations use linear quantile interpolation at rank $1+(1-\gamma)(M-1)$ rather than step inversion $\lceil(1-\gamma)M\rceil$ in~\eqref{eq:func_score}: at $M=400$ ($\gamma=0.05$), $s_{(380)}+0.05(s_{(381)}-s_{(380)})\ge s_{(380)}=Q_{0.95,\mu_{400}}$ preserves $\ge 95\%$ coverage, while at $M=128$ ($121.65$ vs.\ $122$) and $M=48$ ($45.65$ vs.\ $46$) differences stay within $M^{-1}$ (Lemma~\ref{lem:mesh_conv}).

For purely epistemic OOD detection, we equally weight log-norms $\log \lVert \sigllla \rVert_{L^2(\Omega)}$ and $\log \lVert \rtilde \rVert_{H^1_0(\Omega)}$ standardized using $\calD_{\mathrm{cal}}$ statistics. This score reaches $0.891$ AUROC, compared with $0.864$ for $L^2$ raw residuals, $0.858$ for Deep Ensemble, and $0.705$ for EKI-DeepONet. Adding standardized $\log\mathrm{tail}$ in an equalized $50/50$ hybrid raises AUROC to $0.945 \pm 0.007$, versus $0.939 \pm 0.008$ for raw residuals, $0.938 \pm 0.010$ for Deep Ensemble, and $0.930 \pm 0.011$ for EKI-DeepONet. Optional $(2.5, 0.5, 0.5)$ monitoring reaches $0.950$ AUROC.

\subsection{Discrete Closure-Screening Stencils and Numerical Decompositions}
\label{app:closure_stencils}

To complement the continuous screening bounds in Section~\ref{sec:closure_scr}, we record the discrete operators on $M$-node grids ($h_{\mathrm{grid}} = (M+1)^{-1}$ and $v_0 = v_{M+1} = 0$), where screening~\eqref{eq:chi_scr}--\eqref{eq:chi_margins} sets
\begin{equation*}
\begin{aligned}
  (\calL_{\tilde{a},h}v)_m &= -h_{\mathrm{grid}}^{-2}\bigl[\tilde{a}_{m+1/2}(v_{m+1}-v_m) - \tilde{a}_{m-1/2}(v_m - v_{m-1})\bigr], \\
  \lVert v \rVert_{H^1_0} &= \biggl(\sum_{e=1}^{M+1}\frac{(v_e - v_{e-1})^2}{h_{\mathrm{grid}}}\biggr)^{1/2},
  \qquad
  \lVert v \rVert_{L^2} = \biggl(\sum_{m=1}^M h_{\mathrm{grid}} v_m^2\biggr)^{1/2}.
\end{aligned}
\end{equation*}
Discrete DST-I eigenvalues $(4\bar{a}_0/h_{\mathrm{grid}}^2)\allowbreak\sin^2(k\pi h_{\mathrm{grid}}/2)$ supply exact 1D discrete Poincar\'e root $\lambda_{1,h}^{1/2} = (2/h_{\mathrm{grid}})\allowbreak\sin(\pi h_{\mathrm{grid}}/2)$. In 2D ($\lambda_{1,2\mathrm{D},h}^{1/2} = \sqrt{2\lambda_{1,h}}$), exact discrete Green's constant $C_{\infty,2\mathrm{D}}(h_{\mathrm{grid}})$ tracks peak nodal basis energy across interior indices $(i, j)$ via sum $S_{i,j}$:
\begin{equation*}
  S_{i,j} := 4 \sum_{k_x,k_y=1}^{M_{\mathrm{1D}}} \frac{\sin^2(k_x\pi i h_{\mathrm{grid}})\sin^2(k_y\pi j h_{\mathrm{grid}})}{\lambda_{k_x,h} + \lambda_{k_y,h}},
  \qquad
  C_{\infty,2\mathrm{D}}(h_{\mathrm{grid}}) := \max_{1 \le i,j \le M_{\mathrm{1D}}} S_{i,j}^{1/2}.
\end{equation*}
Evaluating this constant gives $0.8018$ at $M_{\mathrm{1D}}=20$ and $0.9074$ at $M_{\mathrm{1D}}=64$, establishing fixed-mesh $\ell^\infty$ safety with logarithmic scaling $\mathcal{O}(\sqrt{|\log h_{\mathrm{grid}}|})$ as $h_{\mathrm{grid}}\to 0$. This logarithmic growth is the sharp critical-dimension Sobolev rate for rough $L^\infty(\Omega)$ permeability where $H^2$ regularity fails. It rises mildly to $0.9657$ at $M_{\mathrm{1D}}=128$ and $1.0209$ at $M_{\mathrm{1D}}=256$, while Lemma~\ref{lem:closure_attenuation}(iii) retains mesh-free $L^2(\Omega)$ control.

We next report the numerical decomposition at $M=96$ and $S=64$ across five-seed Laplace OOD runs (Table~\ref{tab:stress_suite}(b)). At $c=2.0$ with $0.40 \le \sigma_{\mathrm{noise}} \le 0.80$, Stage-1 dispersion $\lVert \sigale \rVert_{L^\infty} = 0.1591$ rises to $\lVert \hat{\sigma}_{\mathrm{ale}}^+ \rVert_{L^\infty} = 0.1753$ and $\widehat{\chi}_{\mathrm{clos,tan}}^+ = 0.055$. Adding $\lVert \widehat{\Delta\sigma}_{\mathrm{nl}} \rVert_{L^\infty} = 0.1452$ and $\widehat{\Delta\sigma}_{\mathrm{alias}} = 0.0126$ produces $\lVert \hat{\sigma}_{\mathrm{ale}}^{\mathrm{scr}} \rVert_{L^\infty} = 0.3331$ over $\tilde{a}_{\min}^{\mathrm{scr}} = 0.3746$ (versus raw $\tilde{a}_{\min} = 0.3951$), giving $\widehat{\chi}_{\mathrm{clos}}^{\mathrm{scr}} = 0.277$ with a $94\%$ activation rate. At $c=5.0$ with $0.85 \le \sigma_{\mathrm{noise}} \le 1.15$, peak $\lVert \hat{\sigma}_{\mathrm{ale}}^+ \rVert_{L^\infty} = 0.2420$ (from $0.2041$) results in $\widehat{\chi}_{\mathrm{clos,tan}}^+ = 0.259$. Including $\lVert \widehat{\Delta\sigma}_{\mathrm{nl}} \rVert_{L^\infty} = 0.6761$ and $\widehat{\Delta\sigma}_{\mathrm{alias}} = 0.0167$ then yields $\lVert \hat{\sigma}_{\mathrm{ale}}^{\mathrm{scr}} \rVert_{L^\infty} = 0.9348$ and $\widehat{\chi}_{\mathrm{clos}}^{\mathrm{scr}} = 6.49$, reducing the activation rate to $16\%$.

\subsection{Physical Generators, Discretization Checks, and Geological Validation Protocol}
\label{app:generators}

Finally, we specify the physical permeability generators, discretization checks, baseline conditioning protocols, and geological validation splits used throughout Section~\ref{sec:experiments}. In 1D, Testbed~0 spans $M \in \{32, \dots, 512\}$ nodes on $a \in [0.25, 2.50]$ at $\bar{a}_0 = 1.0$ and $\ell \in [0.06, 0.60]$. Benchmarks~B1 ($c = 0$, Gaussian $\kappa_4 = 3$) and~B2 ($c = 2$, Laplace $\kappa_4 = 6$) clip $16$-mode log-permeability to $[0.25, 2.50]$ at $\bar{a}_0 = 1.375$ on $M = 128$ nodes with $S = 64$ and $K = 3$. Both use source $f(x) = 10\sin(\pi x) + 6\sin(3\pi x)$ and $K_f = 8$ modes $\phi_k(x) = 3.5\,k^{-3/4}\sin(k\pi x)$ over splits $(256, 120, 200, 200)$. Correlation lengths shift across $\ell: [0.30, 0.60] \to [0.08, 0.20]$ and noise shifts across $[0.10, 0.30] \to [0.40, 0.80]$, with B2/B4 errors measured against $\bar{\mu}$.

In 2D on $(0, 1)^2$, Benchmarks~B3 ($c = 0$) and~B4 ($c = 1.5$) use $20\times 20$ grids ($M = 400$) over splits $(192, \allowbreak 96, \allowbreak 160, \allowbreak 160)$ and $\ell: [0.35, 0.60] \to [0.10, 0.22]$. Both use forcing $f(x, y) = \allowbreak 15\sin(\pi x)\sin(\pi y) + \allowbreak 8\sin(2\pi x)\sin(3\pi y)$ and $K_f = 6$ modes $\phi_{m_x,m_y}(x, y) = 4.5(m_x^2 + m_y^2)^{-3/4} \allowbreak \sin(m_x\pi x) \allowbreak \sin(m_y\pi y)$. B3 pairs $8\times 8$ sensors on $a \in [0.25, 2.50]$ at $\bar{a}_0 = 1.375$ under noise $[0.10, 0.30] \to [0.40, 0.80]$. B4 sets $\mathbf{A} = \mathrm{diag}(a_x, 0.5 a_x)$ on $a_x \in [0.20, 4.00]$ under noise $[0.10, 0.25] \to [0.35, 0.65]$, with $2\%$ noisy $6\times 6 \to 4\times 4$ sensors at $\bar{a}_0^\star = 2.05$ ($\kappa \approx 0.951$).

Dyadic convergence compares $M = 127$ against $M = 1023$ in 1D ($0.009\%$ error) and $20\times 20$ against $62\times 62$ in 2D ($0.25\%$ error). At $64\times 64$ 2D resolution, vectorized evaluation processes $100$ fields in $5.43$~s (PR-Conformal) and $3.50$~s (Newton BPU), compared with $8.34$~s for sparse direct moment solving. Both variants remain faster at $128\times 128$, taking $21.8$~s and $21.3$~s versus $39.4$~s.

For structural stress tests, Table~\ref{tab:stress_suite}(a) B4-Rot rotates tensor axes by $\theta(x,y) = \frac{\pi}{4}\sin(2\pi x)\cos(2\pi y)$ into $\mathbf{A} = \mathbf{R}(\theta)\mathrm{diag}(a_1, 0.5 a_1)\mathbf{R}(\theta)^\top$ (off-diagonal $A_{xy} = 0.25 a_1 \sin 2\theta$) on an $882$-triangle $\mathbb{P}_1$ mesh over $20\times 20$ interior nodes with B4 splits/noise. Table~\ref{tab:stress_suite}(c) runs 1D parabolic diffusion over $T = 0.20$ ($N_t = 16$, $\Delta t = 0.0125$, $M = 48$, $S = 32$, $K_f = 6$, $u(\cdot,0) = 0$) with $f(x,t) = \sin(4\pi t)[8\sin(\pi x) + 4\sin(3\pi x)] + 6\sin(\pi x)$, $\phi_k(x,t) = \phi_k(x)e^{-2t}$, $a = \mathrm{clip}(\exp(0.85 g), 0.25, 2.50)$, $\ell: [0.30, 0.60] \to [0.08, 0.20]$, and $\sigma_{\mathrm{noise}}: [0.10, 0.30] \to [0.30, 0.60]$, pairing Crank--Nicolson with a Pad\'e$(1,1)$ DST filter over splits $(128, 80, 140, 120)$.

For subgrid aliasing, Table~\ref{tab:stress_suite}(d) adds $+0.85\allowbreak\sin(15\pi x)$ clipped to $[0.25, 2.50]$ across $S \in \{16, 32, 48\}$. It includes an inter-sensor bump $\times\exp[0.90\allowbreak\operatorname{sech}^2(\allowbreak(x-0.5)/\allowbreak 0.008)]$, subgrid modes $k = 17\dots 28$ at $\ell_{\mathrm{sub}} = 0.025$, interior sensor jitter $\mathrm{Unif}[-0.32/15, 0.32/15]$, and splits $(256, 120, 200, 160)$. Bimodal facies draw seven sorted interface locations in $\mathrm{Unif}[0.08, 0.92]$ to form eight alternating blocks spanning $\mathrm{Unif}[0.32, 0.50]$ and $\mathrm{Unif}[1.65, 2.30]$. Noise amplitude follows $\sigma_{\mathrm{noise}} \sim \mathrm{Unif}[0.25, 0.55]$, and outliers apply Bernoulli$(p_{\mathrm{out}})$ sensor multipliers $\{0.65, 1.35\}$ clipped to $[0.25, 2.50]$.

Across all twenty-one baselines, test-time $\sigma_{\mathrm{noise}}$ enters identically. Fifteen moment-head baselines feed $a_{\mathrm{sens}} - 1$ to branch layers and multiply unit dispersion by $\sigma_{\mathrm{noise}}$ under loss~\eqref{eq:train_loss}. They span dropout ($p=0.10$ over $50$ passes), five-run ensembles, $30$-member eight-step EKI, five-net randomized priors ($0.35$ scale), $30$-draw $\alpha=0.5$ VI, $16$-sample two-chain reSGLD, last-layer Block-KFAC Laplace, and PR-Conformal-FNO. Six quantile or residual baselines concatenate $\sigma_{\mathrm{noise}}$ directly into network inputs. CQR-DeepONet and Physics-Informed CQR pass $[a_{\mathrm{sens}}, \sigma_{\mathrm{noise}}]$ under $\alpha/2$ and $1-\alpha/2$ pinball loss (with $[a_{\mathrm{sens}}-1, \sigma_{\mathrm{noise}}]$ at width $48$ and $48$ modes for KAN). UQNO passes three-channel 1D grids $[a_{\mathrm{interp}}-1, \sigma_{\mathrm{noise}}, x]$ (four-channel in 2D with $y$) with two-stage residual quantiles. Covariate-weighted baselines apply Gaussian radial-basis weights over standardized $[a_{\mathrm{sens}}-1, \sigma_{\mathrm{noise}}]$, while conformal calibration computes $(1-\gamma, 1-\alpha)$ quantiles of $|u - \hat{\mu}| / \hat{\sigma}_{\mathrm{base}}$.

DeepONets use rank $r = 64$, two $96$-unit $\tanh$ layers, batch size $64$, and AdamW cosine decay ($4\times 10^{-3}$ over $220$/$180$ epochs in 1D/2D; Quantile $10^{-3}$). Five-seed tables (Tables~\ref{tab:main_coverage}, \ref{tab:disentangle}--\ref{tab:b2_fs}, and Table~\ref{tab:spe10_bpu}(b1)--(b2)) and $20$-seed validations ($400$ 1D and $320$ 2D fields per seed, single-CPU) use independent random seeds at $(\alpha, \gamma) = (0.10, 0.05)$. On bimodal facies at $S=64$ over $160$ fields per seed, Table~\ref{tab:spe10_bpu}(b1)--(b2) evaluates independent clean and outlier-perturbed draws per seed.

SPE10 tests~\cite{christie2001spe10} fix $160$ stratified transects ($8$/layer across $20$ layers; offsets $s_0 \in \{0, 12, 24, 36\}$, forward/reversed) and $20$ full layers from $K_{\mathrm{SPE}}$ at $S = 64$ and $M = 128$ under B1 forcing across $20$ independent random seeds. Each seed draws independent ID splits $(256, 120, 200)$, trains a fresh surrogate and calibrator (zero SPE10 ID fields), and samples independent $\sigma_{\mathrm{noise}} \sim \mathrm{Unif}[0.25, 0.55]$ and Gaussian weights $\zeta_k$ (independent draws for transects and full layers). Log-permeabilities $\log_{10}(\max(K_{\mathrm{SPE}}, 10^{-4}))$ map to $[0.25, 2.50]$ and $[0.10, 5.00]$ ($50\times$ contrast, contractive $\bar{a}_0 = 2.65$, $K=5$). Table~\ref{tab:spe10_bpu}(a) CIs use a $4{,}000$-replicate two-stage bootstrap resampling $20$ seeds and $20$ intact geological layers.

On Benchmark~B4 (Table~\ref{tab:b4_engineering}), $\beta_{\mathrm{2D}}=0.10$ yields $93.6\%$ coverage (Winkler score $0.253$; Table~\ref{tab:ablation}(b2)). Adaptive $\beta_{\mathrm{alias}}^{\mathrm{adap}}(a)$ stays at $\bar{\beta}_{\mathrm{adap}} = 0.0069 \pm 0.0017$ ID ($89.8\%$ coverage, Winkler score $0.080$) and rises to $0.2418 \pm 0.0014$ under coarse shift ($97.3\%$ coverage, Winkler score $0.353$). On bimodal facies, unscaled guard~\eqref{eq:bpu_guard} gives Winkler scores of $1.705$--$1.833$ ($91.4\%$ coverage on B3), while frozen $\calD_{\mathrm{tune}}$ multipliers $\kappa_{\mathrm{guard}}$ ($0.682$ on B3, $0.881$ on bimodal facies) lower guarded Winkler scores to $0.070$ on B3 and $1.493$--$1.604$ on bimodal facies.

On five-seed B1 compound OOD sweeps, rescaling $\hat{\sigma}_{\mathrm{noise}}/\sigma_{\mathrm{noise}} \in \{0.75, \allowbreak 0.90, \allowbreak 1.00, \allowbreak 1.10, \allowbreak 1.25\}$ shifts PR-Conformal coverage across $\{78.8\%, \allowbreak 85.9\%, \allowbreak 90.9\%, \allowbreak 93.7\%, \allowbreak 96.3\%\}$ and Joint-BPU across $\{78.5\%, \allowbreak 87.5\%, \allowbreak 91.6\%, \allowbreak 95.0\%, \allowbreak 97.8\%\}$. Under unobserved constant $\hat{\sigma}_{\mathrm{noise}} \equiv 0.20$, B1 OOD-Corr holds $89.8\%$ coverage (Winkler score $0.269$) for PR-Conformal and $90.0\%$ ($0.239$) for Joint-BPU, versus $77.9\%$ ($0.612$) for Conformalized-\allowbreak DeepONet. Truncating to four modes preserves $91.2\%$ coverage (Winkler score $0.674$) for PR-Conformal and $91.6\%$ ($0.655$) for Joint-BPU. Source misspecification of $+10\%$ keeps $90.3\%$ coverage and $87.8\%$ under Joint-BPU, while spectral-tail tuning matches $\ell$-split tuning ($90.3\%$ vs.\ $90.4\%$ ID; $91.0\%$ vs.\ $90.9\%$ OOD).

On five-seed $50\times$-contrast SPE10 ($[0.10, \allowbreak 5.00]$), Con\-for\-mal\-ized-DeepONet incurs $322.8\%$ error ($0.0\%$ coverage, Winkler score $9.159$) and raw-residual conformal incurs $537.8\%$ error ($5.6\%$ coverage, $9.863$), whereas PR-Conformal holds $17.0\%$ error ($100.0\%$ coverage, $1.216$), Mean-BPU reduces error to $1.23\%$ ($100.0\%$ coverage, $1.032$), and Joint-BPU achieves $98.2\%$ coverage ($0.357$).

Twenty-seed $95\%$ CIs (across $20$ random seeds) across B1--B4 appear in Table~\ref{tab:twenty_seed_ci}. Table~\ref{tab:stress_suite}(b) minimum non-negativity margins are $+0.00003$ ($\widehat{\chi}_{\mathrm{clos,tan}}^+$), $+0.00013$ ($\widehat{\chi}_{\mathrm{clos}}^{\mathrm{scr}}$ over $\chi_{\mathrm{clos,tan}}^{\mathrm{true}}$), and $+0.00616$ for $c \ge 2$ versus $99.2\%$ ($-0.0002$ MC scatter) at $c=0.5$ across $\chi_{\mathrm{clos}}^{\mathrm{true}} \in \{0.007, 0.072, 0.107, 0.314, 10.90\}$. In Table~\ref{tab:oracle_dual}(c), $32\times 32$ 2D oracle checks ($50$ fields/regime, $2{,}000$-replicate CIs) test $a \in [0.5, 2.0]$ ($a_y/a_x=1.0$, $\ell=0.25$), $[0.25, 2.50]$ ($a_y/a_x=0.25$, $\ell=0.20$), and $[0.20, 4.00]$ ($a_y/a_x=0.50$, $\ell=0.12$) at $\bar{a}_0^\star \in \{1.25, 1.375, 2.05\}$. Protocol~B2-FS (Table~\ref{tab:b2_fs}) fixes ID $\ell \in [0.3, 0.6]$ and $\sigma_{\mathrm{noise}} \in [0.1, 0.3]$ ($400$ fields/seed) under Gaussian ($\kappa_4=3$), Laplace ($\kappa_4=6$), and $\sqrt{3/5}\,t_5$ ($\kappa_4=9$, $\kappa_6=\infty$) weights.

\FloatBarrier
\section{Additional Numerical Verification Tables}
\label{app:supp_tables}

Table~\ref{tab:supp_mono} reports step-by-step objective, gradient norm, and physical energy reductions for the two-stage nonlinear Galerkin update (Corollary~\ref{cor:nl_ttbpu}). Table~\ref{tab:supp_diag} validates Block-KFAC LLLA~\eqref{eq:llla_var} against full-KFAC and exact unfactored GGN posteriors on Benchmark~B1 (Panel~(a)), and compares non-contractive versus contractive reference permeabilities $\bar{a}_0$ on Benchmark~B4 (Panel~(b)).

\begin{table}[htbp]
  \centering
  \caption{Nonlinear and closure-augmented TT-BPU monotonicity (Stage~1: $s^2\equiv 0$; Stage~2: $s^2=\hat{\sigma}_{\mathrm{ale,post}}^2$; Corollary~\ref{cor:nl_ttbpu}, 5 random seeds; Bmk.: benchmark; St.: stage; Clos.: closure; Bef./Aft.: before/after; Mono.: monotonicity).}
  \label{tab:supp_mono}
  \footnotesize
  \setlength{\tabcolsep}{3pt}
  \medmuskip=1.0mu\relax
  \renewcommand{\arraystretch}{1.04}
  \par\vspace{2pt}
  \begin{tabularx}{\textwidth}{@{}>{\raggedright\arraybackslash}Xlccccc@{}}
    \toprule
    Bmk. & Stage & $J_{\mathrm{nl}}$ Bef. & $J_{\mathrm{nl}}$ Aft. & Mono. $\uparrow$ & $\lVert\nabla_{\mathbf{b}} J_{\mathrm{nl}}\rVert_2$ ($\mathrm{Bef.}\to\mathrm{Aft.}$) & $\Delta\mathcal{E}_{a,c}$ \\
    \midrule
    B2 ID & St.\ 1 (CE, 3 steps) & $-24{,}547.8$ & $-25{,}691.0$ & $100.0\%$ & $37{,}228.5 \to 297.6$ & $-0.11611$ \\
    B2 ID & St.\ 2 (Clos., $+2$ steps) & $-25{,}661.9$ & $-25{,}662.0$ & $100.0\%$ & $308.5 \to 12.3$ & $-0.00002$ \\
    \midrule
    B2 OOD & St.\ 1 (CE, 3 steps) & $-23{,}024.0$ & $-26{,}733.7$ & $100.0\%$ & $76{,}375.4 \to 610.5$ & $-0.37233$ \\
    B2 OOD & St.\ 2 (Clos., $+2$ steps) & $-26{,}459.3$ & $-26{,}462.1$ & $100.0\%$ & $882.9 \to 35.5$ & $-0.00016$ \\
    \midrule
    B4 OOD & St.\ 1 (CE, 3 steps) & $-4{,}819.5$ & $-19{,}097.8$ & $100.0\%$ & $32{,}608.2 \to 312.6$ & $-1.42910$ \\
    B4 OOD & St.\ 2 (Clos., $+2$ steps) & $-19{,}070.7$ & $-19{,}072.4$ & $100.0\%$ & $345.2 \to 13.8$ & $-0.00020$ \\
    \bottomrule
  \end{tabularx}
\end{table}

\begin{table}[htbp]
  \centering
  \caption{Appendix LLLA posterior validation and B4 reference-permeability comparison (target $90\%$ at $1-\gamma=95\%$, 5 random seeds). The best value per column in Panel~(a) is bold.}
  \label{tab:supp_diag}
  \footnotesize
  \setlength{\tabcolsep}{3pt}
  \renewcommand{\arraystretch}{1.04}
  \par\vspace{2pt}
  \par{\raggedright\textbf{(a) Last-layer posterior validation on B1 ($\sigale + \sigllla$, no $\rtilde$)}\par\vspace{1pt}}
  \begin{tabularx}{\textwidth}{@{}>{\raggedright\arraybackslash}Xccccc@{}}
    \toprule
    Approximation & $\rho_s(\sigllla, \mathrm{err}) \uparrow$ & OOD AUROC $\uparrow$ & OOD Cov (\%) & OOD Wink $\downarrow$ & Eval (ms) $\downarrow$ \\
    \midrule
    Conjugate BLR (ridge) & $0.511 \pm 0.035$ & $0.896 \pm 0.013$ & $83.3 \pm 4.4$ & $1.015 \pm 0.102$ & $2.47$ \\
    Full-KFAC LLLA ($\Sigma_{\boldsymbol{\phi}}$) & $0.511 \pm 0.035$ & $0.896 \pm 0.013$ & $89.9 \pm 1.2$ & $0.781 \pm 0.021$ & $2.46$ \\
    Exact Unfactored GGN & $0.516 \pm 0.035$ & $0.899 \pm 0.013$ & $89.6 \pm 1.3$ & $0.773 \pm 0.020$ & $\mathbf{1.78}$ \\
    Block-KFAC LLLA~\eqref{eq:llla_var} & $\mathbf{0.517} \pm 0.035$ & $\mathbf{0.901} \pm 0.013$ & $89.5 \pm 0.6$ & $\mathbf{0.763} \pm 0.020$ & $1.91$ \\
    \bottomrule
  \end{tabularx}
  \par\vspace{3pt}
  \par{\raggedright\textbf{(b) B4 $\bar{a}_0$ comparison (PR-Conformal / +TT-BPU OOD)}\par\vspace{1pt}}
  \begin{tabularx}{\textwidth}{@{}>{\raggedright\arraybackslash}lcc>{\raggedright\arraybackslash}X@{}}
    \toprule
    Reference $\bar{a}_0$ & PR-Conformal (Cov / Wink) & +TT-BPU (Cov / Wink / $L^2$) & Guarantee \\
    \midrule
    $1.50$ (non-contr.) & $96.8\%$ / $0.368$ & $97.3\%$ / $0.347$ / $4.41\%$ & Theorem~\ref{thm:elliptic_equiv}~\eqref{eq:thm1a} ($\delta/\bar{a}_0=1.67$) \\
    $2.05$ ($>a_{\max}/2$) & $95.7\%$ / $0.374$ & $97.3\%$ / $0.342$ / $4.41\%$ & Corollary~\ref{cor:fast_dst}, Theorem~\ref{thm:parabolic_equiv} ($\kappa=0.951$) \\
    \bottomrule
  \end{tabularx}
\end{table}

\end{document}